%% file: main.tex
\pdfoutput=1
\documentclass[10pt]{article}
\usepackage{paperstyle}
\hypersetup{pdftitle={Removing Position Bias in Decision Models},
  pdfauthor={Delip Rao and Chris Callison-Burch}}

\title{Removing Position Bias in Decision Models}
\author{\paperauthor{Delip Rao}{delip@upenn.edu}\hspace{3.5em}%
  \paperauthor{Chris Callison-Burch}{ccb@upenn.edu}}

\begin{document}
\maketitle

\begin{abstract}
Decision models return a probability for each option in one forward pass, which makes them cheap judges and classifiers. On the 600 multiple-choice questions in the test split of the typed-decisions benchmark, cyclic shifts of the options changed about 10\% to 41\% of the answers of 4 of 5 deployed models. An accuracy measured at one ordering therefore need not hold at another, and removing the dependence by averaging over orderings takes dozens of passes per question. On attention-only transformers, scoring each option in its own masked branch of a shared prefix removes this dependence in one pass. In the hybrid model \texttt{Qwen3.5}, however, 3 of every 4 blocks are Gated DeltaNet (GDN) layers, whose recurrent state the attention mask does not reach. We introduce Rev, decision models fine-tuned from \texttt{Qwen3.5}. Rev places the options and questions of a request in one prefix trie but runs the GDN layers along each option's path from a fresh state, so in exact arithmetic no option's score depends on the others. We also ran Rev with the attention mask alone, an execution it was not trained under, and reordered only each question's own options. Counting the 400 multiple-choice questions that no other multiple-choice question precedes in the trie, the 4B model changed its answer on at least 189 and the 27B model on at least 126. That is about as often as matched-size models that read all options in one input, or more often. With isolated GDN state, each Rev model changed 1 of those 400 answers. For the 4B model, the trie needed about 7 times fewer forward FLOPs than one input per option. With a canonical packing order and one nondeterministic kernel replaced, both Rev models returned bit-identical bfloat16 probabilities under every ordering on B200 GPUs with one software stack. Option-order invariance by construction is thus practical on hybrid architectures if prefix sharing also isolates the recurrent state.
\end{abstract}

\input{sections/intro.tex}
\input{sections/related.tex}
\input{sections/setup.tex}

\input{sections/method.tex}
\input{sections/results-order.tex}
\input{sections/results-numerics.tex}
\input{sections/results-efficiency.tex}
\input{sections/prior-findings.tex}
\input{sections/discussion.tex}
\input{sections/conclusion.tex}

\unnumberedsection{ack}{Acknowledgments}
This material is based upon work supported by the Defense Advanced Research Projects Agency (DARPA) under the SciFy program (Agreement No.~HR00112520300), by the U.S. National Science Foundation under Cooperative Agreement No.~2433450 (NSF AI Institute for Human-AI Cooperation; NSF HAIC), and in part by the Office of the Director of National Intelligence (ODNI), Intelligence Advanced Research Projects Activity (IARPA), via 56000026C0019 (the BENGAL program). Any opinions, findings and conclusions or recommendations expressed in this material are those of the authors. They do not reflect the official policy or position of the Department of Defense or the U.S. Government, and do not necessarily reflect the views of the U.S. National Science Foundation, ODNI or IARPA.

\FloatBarrier
\unnumberedsection{ref}{\refname}
\renewcommand{\bibsection}{}
\begingroup\footnotesize\setlength{\bibsep}{2pt plus 1pt}\raggedright
\bibliographystyle{plainnat}
\bibliography{references}
\endgroup

\clearpage
\appendix
\input{sections/appendix.tex}
\end{document}

%% file: sections/intro.tex
\section{Introduction}
\label{sec:intro}

A \emph{decision model} returns a probability for each option of a question instead of generating text (Sec.~\ref{sec:task}). Applications use decision models as judges and classifiers because one forward pass gives the answer.\sidebox{In one comparison of rubric judges, LLM judges cost 16 to 357 times as much as decision models and took 5 to 350 times as long~\citep{rao_decision_2026}.} An application may list the options of a question in any order, and many decision models change their answer when only that order changes. This dependence of the answer on the order of the options is known as \emph{position bias}~\citep{shi_judging_2024,wang_eliminating_2024}, or order dependence, and we measure it by how many answers change when only the options are reordered. \citet{liu_reducing_2026} measured this dependence in 10 decision models and found it in most of them. In our own runs, the OpenAI Decision API\footnote{The OpenAI Decision API is backed by \texttt{gpt-6-luna}.} answered 69\% of its 4-option questions correctly when the correct option was listed first and 47\% when it was listed last, so a benchmark that fixes the order of the options reports an accuracy that an application listing them differently does not get. Correcting the answers afterwards is expensive. One correction averages a model's probabilities over the cyclic shifts of a question's options. For a model that reads all options in one input, this still left about 10\% of its answers dependent on the order the shifts started from. Only averaging over every ordering removed the dependence, and for a question with 5 options that means 120 passes instead of 1 (Sec.~\ref{sec:order-all}).

We measured 9 decision models under one protocol (Sec.~\ref{sec:order-deployed}). It cyclically shifts the options of each multiple-choice question, which this paper calls a Choice question (Sec.~\ref{sec:task}), and it covers the 600 Choice questions in the test split of the typed-decisions benchmark. Five of the 9 models are deployed models. The other 4 are the open model Kev and the model we introduce below, Rev, each at two sizes. Of the deployed models, 4 changed between about 10\% and 41\% of their answers. The fifth, \texttt{gemini-decision-1}, gave the same answer under every shift because its API sorts the option keys before the model reads them. Studies that kept the keys fixed and moved the content did find order effects in it (Sec.~\ref{sec:prior-findings}). Kev reads all options of a question in one input and was trained on shuffled option orders. At both of its sizes it changed about 20\% of its answers under the shifts and about 27\% over all orderings (Sec.~\ref{sec:order-all}).

On a transformer, each option can be scored in its own branch of a shared context, under an attention mask that keeps branches apart and with position indices that restart at the same value in every branch~\citep{ratner_parallel_2022,mcilroyyoung_order_2024,egressy_set_2025}. Concurrent work trains decision models in this way~\citep{amit_permutation_2026,teng_prism_2026}, among them the tree-attention model of \citet{liu_reducing_2026}. Every one of these models has attention as its only sequence mixer.

\screenlines{1}Several recent open models do not. In \texttt{Qwen3.5}~\citep{qwen35}, 3 of every 4 blocks replace attention with a Gated DeltaNet (GDN) layer~\citep{gateddeltanet}, which carries information along the sequence through a short causal convolution and a recurrent state. We call a stack that interleaves attention layers with recurrent layers a \emph{hybrid architecture}. Neither the convolution nor the recurrence consults the attention mask, as an issue report in the verl repository points out~\citep{verl_8299}. Sharing a context among options places their inputs in a prefix trie, a tree in which inputs that begin with the same tokens share one copy of those tokens. On a hybrid architecture, the attention mask with shared positions then no longer isolates options, because the GDN layers read the branches of the trie, laid out one after another, as one flat sequence (Figure~\ref{fig:mechanism}b, Sec.~\ref{sec:hybrid}). We refer to a trie isolated by the attention mask and shared positions alone as the \emph{mask-only construction}. It is the isolation that the tree attention of Liu et al.\ would provide if ported to \texttt{Qwen3.5} unchanged. Systems that train hybrid models on trees of trajectories, such as Tree Training~\citep{wang_tree_2026} and HARTS~\citep{meng_harts_2026}, hand each branch its parent's state instead, a design that assumes branches would otherwise leak into each other. How much this leak changes a decision model's answers had not been measured.

\paperfigure{mechanism}{\captitle{On a hybrid architecture, the attention mask with shared positions does not isolate options.} A toy trie with a shared prefix P and three sibling options A, B and C, drawn with the colours of Figure~\ref{fig:prefix}. (a) The trie is laid out depth-first in one flat sequence, and the position indices of every sibling continue from the end of P. (b) Under the mask-only construction, the GDN layers read the flat sequence. B's first convolution window covers the last 3 tokens of A, and B's recurrence starts from the state left after A, where a separate input would start from P's state. Only A, the option laid out first, starts from its parent's state. (c) Level-by-level forking starts each child's convolution from the last 3 tokens on its path, and its recurrence from the FP32 state at the last complete chunk boundary on its path, replaying the path's tokens since that boundary (hatched; length not to scale). (d) Path-GDN runs the GDN layers on one padded row per root-to-leaf path, each from a zero state, and recomputes the shared prefix on every path. Running the convolution per path or over the flat sequence, and the recurrence likewise, gives the four modes of Section~\ref{sec:leak}. With both per path this is the isolated mode of (d), and with both over the flat sequence it is the mask-only construction of (b).}{fig:mechanism}

We introduce Rev, a family of decision models fine-tuned from \texttt{Qwen3.5} hybrid models that is invariant to option order by construction. Rev scores each option in its own input with the standard multiple-choice head (Sec.~\ref{sec:head}), so in exact arithmetic reordering the options only permutes their probabilities. To avoid processing the shared context once per option, Rev adapts prefix-trie scoring to a hybrid architecture. All questions of a request share one trie, as in the encoder models Narrow Decision Models and Nullspan~\citep{antunes_narrow_2026,hm_nullspan_2026}, and attention runs on the trie with shared positions, under a mask that lets each token attend only to its own root-to-leaf path. The GDN layers run separately on each root-to-leaf path from a zero state, so each option gets exactly the GDN computation of its own input at the cost of recomputing shared tokens in the GDN layers (Figure~\ref{fig:mechanism}d, Sec.~\ref{sec:method}). We call this way of running the GDN layers \emph{path-GDN}, and Rev uses it in every experiment in which its GDN state is isolated. Rev was trained on the training split of the benchmark we measure on, so we do not attribute accuracy differences between Rev and other models to their architecture. We therefore compare model families mainly by how many answers change, a measure that does not depend on the labels.

Rev's trained weights let us measure the leak. We ran them under the mask-only construction, an execution they never saw in training. The 4B model then changed its answer under some reordering of a question's own options on 189 of the 400 Choice questions that no other Choice question preceded in the trie, and the 27B model on 126. These counts cover only the half of each question's orderings in which nothing packed before it changed, so they are lower bounds. With isolated GDN layers, each Rev model changed its answer on 1 of these questions. Under the mask-only construction they changed answers about as often as Kev or more often. To check that the leak does not come from Rev's training, we also ran the \emph{base model} of the smaller Rev model, that is, the checkpoint it was fine-tuned from, \texttt{Qwen3.5-4B}. It changed 361 answers under the mask-only construction and 6 with isolated GDN layers (Sec.~\ref{sec:leak}). Most of the leak came through the recurrence rather than the convolution. All three models favored the option laid out first, and reordering one question's options changed answers to other questions in the same trie. No model was trained under the mask-only construction, so these counts describe what the construction computes, and how far training under it would compensate remains open.

Invariance in exact arithmetic does not by itself give identical outputs in bfloat16 (bf16), the 16-bit floating-point format Rev runs in. Without further changes, the 4B Rev model changed 1 of its 600 answers over all orderings and the 27B model changed 3, each on a near-tie. Two changes to the implementation, a canonical packing order and a replacement for one nondeterministic kernel, made the outputs of both Rev models bit-identical under every option ordering we ran (Sec.~\ref{sec:results-numerics}).

Our contributions are the following.
\begin{itemize}
\item A measurement of option-order dependence across 9 decision models on the 600 Choice questions of one benchmark's test split, which shows that it is common among deployed models (Sec.~\ref{sec:order-deployed}).
\item A measurement of how far the mask-only construction leaks on a hybrid architecture, separated into the convolution and the recurrence, with its own preference for the first option and its spread to other questions of a request (Sec.~\ref{sec:leak}).
\item Rev, to our knowledge the first published trained decision model with a hybrid architecture that is invariant to option order by construction while the options and questions of a request share one prefix trie. Giving each option a separate input would also be invariant. The trie keeps that invariance while attention, the projections and the feed-forward networks process each shared token once, and for the 4B model it needs about 7 times fewer forward FLOPs than separate inputs on the typed-decisions test split. In timings on one B200 without the numerical fixes, the trie was 3.18 times as fast as separate inputs in device time on batched requests but only 1.35 times as fast end to end on a single request, since at that size device time hardly depended on how many tokens a call contained (Sec.~\ref{sec:efficiency}).
\item Bit-identical outputs under reordering. At 4B and 27B parameters, Rev returned exactly one probability distribution per question across all 20,000 requests of the split, which cover every ordering of every Choice question, in bf16 on B200 GPUs with one software stack (Sec.~\ref{sec:numerics-fixes}).
\end{itemize}

Section~\ref{sec:related} reviews related work and Section~\ref{sec:setup} defines the task, the head and the mask-only construction. Section~\ref{sec:method} describes how Rev isolates the GDN state in a trie. Section~\ref{sec:results-order} measures order dependence across decision models and the leak of the mask-only construction, Section~\ref{sec:results-numerics} traces the two sources of floating-point variation, and Section~\ref{sec:efficiency} counts the compute. Section~\ref{sec:prior-findings} sets the results beside prior findings, and Section~\ref{sec:discussion} discusses what they imply for applications of decision models and for prefix sharing on hybrid architectures, and states the limitations.

%% file: sections/related.tex
\section{Related Work}
\label{sec:related}

\paragraph{Position bias}
Language models that choose among listed options often change their choice when only the order of the options changes.
\citet{zheng_large_2023} measured this selection bias in 20 LLMs on 3 multiple-choice benchmarks and traced most of it to a preference for particular option-ID tokens such as ``A'' or ``C''.
\citet{pezeshkpour_large_2024} found that reordering the options changed accuracy by 13\% to 75\% across benchmarks, with the largest effects when the model was uncertain among its top 2 or 3 choices and those choices were placed first and last.
According to \citet{wei_unveiling_2024}, the tokens used to present the options mattered as well as their order.
In work released in August 2026, \citet{wang_llms_2026} found that all 10 frontier LLMs they used as ordinal classifiers were sensitive to the order of the labels and of the demonstrations, and that the aggregation and debiasing methods they tried did not reliably fix it.
LLM judges show the same bias when they compare two responses, and \citet{zheng_judging_2023} listed it among the biases of such judges.
With ChatGPT as the judge, \citet{wang_large_2024} found that Vicuna-13B beat ChatGPT on 66 of 80 queries in one order of the two responses.
Over 15 judges and more than 150,000 evaluations, \citet{shi_judging_2024} found that the strength of the bias varied with the judge and the task and was larger when the candidates were close in quality.
Outside option lists, \citet{liu_lost_2023} showed that models use information best at the beginning or end of a long context and worst in the middle.

Closest to this paper is the concurrent study of \citet{liu_reducing_2026}, released in November 2026 (Section~\ref{sec:prior-findings} compares our measurements with theirs).
The decision models they measured included Jev, a hosted decision model \citep{almeida2026jev}, the OpenAI Decision API, and Kev-4B \citep{kev_2026}, an open decision model built on Qwen3.5-4B-Base (Sec.~\ref{sec:models}).
Liu et al.\ call the share of questions answered correctly under every order the \emph{worst-case accuracy}.\footnote{For the OpenAI Decision API on intent classification, worst-case accuracy was lower than the accuracy averaged over orders by 2.2\% of that average with 4 options, and by 55.8\% with the 151 options of CLINC150.}

\paragraph{Mitigation without changing the architecture}
Most fixes correct the model's outputs, average over several orders, or train on reordered inputs.
Contextual calibration estimates the model's bias toward each label from a content-free input and fits an affine correction that makes that prediction uniform \citep{zhao_calibrate_2021}.
Batch calibration estimates the bias from the batch of test inputs instead \citep{zhou_batch_2023}.
The PriDe method of \citeauthor{zheng_large_2023} estimates a prior over option IDs by permuting the options of a small fraction of test questions and divides it out of the remaining predictions.
With the prior estimated on 5\% of the questions, it costs about 1.15 times a single pass on MMLU.
These corrections remove an average bias, so an individual answer can still depend on the order.
Averaging over a sample of orders removes the bias only in expectation, and averaging over every order needs one forward pass per order, $K!$ in all.
Balanced position calibration scores both orders of a pair \citep{wang_large_2024}, and permutation self-consistency aggregates the rankings from several shuffled lists \citep{tang_found_2023}.
\citet{guda_quantifying_2025} made majority voting over permutations cheaper by caching the key-value states of the shared question context.
Training on reordered inputs makes a model more robust without making it invariant.
JudgeLM swaps the two answers during training \citep{zhu_judgelm_2023}, RankVicuna shuffles the input documents and permutes the teacher's ranking to match \citep{pradeep_rankvicuna_2023}, PEARL trains against adversarial demonstration orders proposed by a learned permutation network \citep{chen_pearl_2025}, and PAPEFT adds an adapter trained to spread attention more evenly across the positions of the context \citep{zhang_position_2024}.
Liu et al.\ compared these kinds of mitigation under one controlled setup over 7 datasets, and Table~\ref{tab:mitigations} sets their results beside ours.

\paragraph{Invariance by construction}
A model whose computation for each option cannot see the other options, or their positions in the list, is invariant without any correction.
Sharing position indices across parallel segments goes back at least to Parallel Context Windows \citep[PCW;][]{ratner_parallel_2022}, which confines attention to each window of demonstrations and gives every window the same positions.
PCW was designed for longer contexts and reported lower variance across example orders, not invariance.
Set-Based Prompting \citep[SBP;][]{mcilroyyoung_order_2024} blocks attention between parallel sub-sequences such as answer options, resets their position indices to a common start, and proves that the output of a transformer then does not depend on their order.
SBP needs no training. \citet{brown_order_2025} later fine-tuned Llama-2 on prompts in the SBP format with a margin-based contrastive loss.
Set-LLM \citep{egressy_set_2025} adds a set attention mask and a set position encoding and fine-tunes the model under them with LoRA, also with a proof of invariance.
SBP, its fine-tuned variant and Set-LLM all generate the answer as text instead of returning a score for each option (Table~\ref{tab:invariant-models}).
InvariRank \citep{bito_one_2026} scores all candidates of a recommendation list in one pass with a segment mask and shared positions, trained with a pairwise loss.
Its reported Kendall~$\tau$ across permutations was 0.983 to 0.994, so its invariance is not exact.
In concurrent work released in October 2026, \citet{amit_permutation_2026} trained decision models on Gemma~3 1B and Qwen3 1.7B and 4B in which candidates cannot attend to each other and each candidate's position indices start at the same value.
In ablations, blocking attention between candidates accounted for most of the reduction in permutation sensitivity.
DICE-I \citep{liu_decision_2026}, a tree-masked recommender on Qwen3 released in the same month, also keeps candidates apart in attention.
The tree attention of \citet{liu_reducing_2026} lets each option attend only to the shared context and to its own tokens.
Trained on Qwen3-1.7B-Base, it matched the 67.9\% accuracy of their baseline that reads all options in one input, with no drop under reordering.
Jeva \citep{li_jeva_2026}, from October 2026, encodes the request and each option separately with a shared encoder and scores the options symmetrically, and Liu et al.\ described it as the only other order-invariant decision model they tested.
A 4B tree-attention model they trained from Qwen3-4B-Base outperformed Kev-4B and Jeva in both average and worst-case accuracy.
In their controlled comparison, separate option encoding reached 60.5\% accuracy against the baseline's 67.9\% and took about 3.14 times the training time per step.
Isolating options without training can cost a lot of accuracy.
In the comparison of \citet{yoon_rotor_2025} on MMLU with Llama-3.1-8B, averaged over orderings, the original model reached 65.5\% accuracy, PCW 56.1\% and SBP 31.6\%.\footnote{PINE \citep{wang_eliminating_2024} and RoToR \citep{yoon_rotor_2025} reassign positions instead of sharing them. PINE assigns positions by sorting documents on attention scores, and RoToR by a query-agnostic global order. Both make attention between documents bidirectional, so the documents still see each other.}

Scoring each option in its own input is older than these masks.
For SWAG, BERT \citep{devlin_bert_2018} encodes the context with each candidate ending as a separate sequence, and Hugging Face ships its multiple-choice head as AutoModelForMultipleChoice \citep{hf_multiple_choice}.
Rerankers such as LCE \citep{gao_rethink_2021} and RankT5 \citep{zhuang_rankt_2022} also score each candidate from its own input (Table~\ref{tab:invariant-models}).
Set-Encoder \citep{schlatt_set_2024} lets passages exchange information through a shared token and remains permutation-invariant.
Separate scoring is not always the more accurate choice.
\citet{robinson_leveraging_2023} found that listing the options together beat scoring each option separately as a cloze completion, for models that reliably bind an answer to its option symbol.
To score an option, monoT5 \citep{nogueira_document_2020} and Qwen3-Reranker \citep{li_qwen_2025} compare the logits of a ``yes''-like and a ``no''-like token, and Prism-1 \citep{teng_prism_2026} (October 2026) uses the same log-odds for decision models.
It was trained with LoRA on Qwen3-8B and Gemma~4 12B, on decision data that includes the typed-decisions benchmark \citep{typeddecisions2026}.
When the options were shuffled once, Prism-1 changed none of its answers.
A model trained on the same data with all options in one prompt changed 7.4\% of its answers with Qwen3-8B and 7.1\% with Gemma~4 12B, and its accuracy did not differ measurably from that of Prism-1 (McNemar $p \ge 0.13$).

\begin{sidetable}{\captitle{Models that are invariant to option order by construction or isolate options, with the evidence each reports.} \emph{Kept apart in} names the sequence mixers in which an option cannot see its siblings. \emph{Positions} says where an option's position indices come from: its own input, indices shared by the options of a question (restarting at a common value or continuing from the prefix, where the source says which), or another scheme. \emph{Common start} and \emph{From prefix} give every option the same indices and differ only in how the source describes them. \emph{Consecutive} means the options follow one another in one joint input. Each row reports its own setting, so the evidence is not comparable across rows. For qwen-rlcd the options of a question share one input, and invariance comes from listing them in sorted key order.}{tab:invariant-models}
\setlength{\tabcolsep}{3pt}
\begin{tabularx}{\linewidth}{@{}P{25mm}P{19mm}P{15mm}P{15mm}P{19mm}Y@{}}
\toprule
Model & Architecture, training & Kept apart in & Positions & Readout & Reported invariance \\
\midrule
BERT for SWAG \citep{devlin_bert_2018} & BERT, fine-tuned & All layers (own input) & Own input & [CLS] vector, softmax & Not stated \\
LCE, RankT5 \citep{gao_rethink_2021,zhuang_rankt_2022} & BERT, T5; trained & All layers (own input) & Own input & Score, softmax over a group & Not stated \\
monoT5, Qwen3-Reranker \citep{nogueira_document_2020,li_qwen_2025} & T5, Qwen3; trained & All layers (own input) & Own input & Yes/no log-odds & Not stated \\
SBP \citep{mcilroyyoung_order_2024} & Transformer, none & Attention & Common start & Generated text & Proof \\
\citet{brown_order_2025} & Llama-2, fine-tuned & Attention & Common start & Generated text & Invariant by construction in the SBP format \\
Set-LLM \citep{egressy_set_2025} & Transformer, LoRA & Attention & Set encoding & Generated text & Proof \\
InvariRank \citep{bito_one_2026} & Transformer, pairwise loss & Attention & Shared & Score per candidate & Kendall $\tau$ of 0.983 to 0.994 across permutations of recommendation lists \\
\citet{amit_permutation_2026} & Gemma~3, Qwen3; trained & Attention & Common start & Not stated & Reduced permutation sensitivity, mostly from blocking attention between candidates \\
DICE-I \citep{liu_decision_2026} & Qwen3, trained & Attention & From prefix & Linear head & Flip rate of 0 under reordering of candidates \\
Tree attention \citep{liu_reducing_2026} & Qwen3, trained & Attention & Common start & Cosine pointer from a token attending to all options & No accuracy drop under reordering on 7 datasets \\
Jeva \citep{li_jeva_2026} & Encoder, not stated & All layers (own input) & Own input & Not stated & Described as order-invariant by \citet{liu_reducing_2026} \\
Prism-1 \citep{teng_prism_2026} & Qwen3, Gemma~4; LoRA & Attention & Shared & Yes/no log-odds, softmax & No answer changed when the options were shuffled once \\
Narrow Decision Models \citep{antunes_narrow_2026} & Encoder, not stated & Attention & Logical & Not stated & Claimed by construction \\
Nullspan \citep{hm_nullspan_2026} & ModernBERT, not stated & Attention & Logical & Not stated & Logit drift below $10^{-7}$ under option permutation \\
qwen-rlcd \citep{qwen_rlcd} & Qwen3.5, none & None & Consec\-utive (joint input) & Not stated & Options sorted by key \\
Rev (this paper) & Qwen3.5, fine-tuned & Attention, GDN & From prefix & Yes/no log-odds, softmax & With both fixes, no answer changed over all $K!$ orderings of 600 Choice questions, and the outputs were bit-identical (Sec.~\ref{sec:numerics-fixes}) \\
\bottomrule
\end{tabularx}
\end{sidetable}

The questions of a request all ask about one state, the content to be judged (Sec.~\ref{sec:task}).
Two encoder models put several questions about one state into a single prefix trie.
Narrow Decision Models \citep{antunes_narrow_2026}, released in October 2026, serialize a state, its questions and their options as a trie and run a bidirectional encoder under a block mask with logical positions.
Nullspan \citep{hm_nullspan_2026}, from December 2026, does the same on ModernBERT-Large and reports logit drift below $10^{-7}$ under option permutation.
None of the option-isolating models above has a recurrent layer. Table~\ref{tab:invariant-models} compares their designs and reported invariance with Rev's.

\paragraph{Position bias in recurrent models}
Recurrent and state-space layers have position effects of their own.
\citet{wang_understanding_2025} showed in theory and experiments that state-space models have a strong recency bias.
\citet{airlangga_emergence_2025} found U-shaped recall in Mamba and traced the primacy to sparse long-memory channels and the recency to delta-modulated decay.
\citet{behera_mixing_2026}, in October 2026, moved one relevant document among 9 distractors.
Transformers used evidence at the beginning of the context better than the state-space models they tested, and both kinds of model favored evidence near the end.
A matched comparison of pure and hybrid Mamba models was directionally similar but statistically uncertain.
These studies move evidence within a long context.
Our experiments instead permute the options of a single question and measure how often decision models with a hybrid architecture change their answers and probabilities (Sec.~\ref{sec:results-order}).
When sibling options shared recurrent state, we found that a branch favored the option laid out first, not the end of the sequence that these studies found favored (Sec.~\ref{sec:leak}).

\paragraph{Trees on hybrid architectures}
To share a prefix between branches on a hybrid architecture such as Qwen3.5, the GDN convolution and recurrence of each branch must continue from the shared prefix alone, not from the state left by the branch processed before it (Figure~\ref{fig:mechanism}).
Tree Training \citep{wang_tree_2026}, first released in November 2025, serializes a tree of agent trajectories depth-first and hands each GDN node its parent's state.
Its support for hybrids was checked numerically on a 2-layer Qwen3.5 in FP32.
The first of the two ways we run GDN layers on a trie (Sec.~\ref{sec:method-executors}) follows this design.
Concurrently, HARTS \citep{meng_harts_2026} (August 2026) hands off state at chunk boundaries, on hybrid models with 7.9B and 124B parameters.
An issue report for verl, an open-source library for reinforcement-learning training of language models, opened in October 2026, proposes the same parent-to-branch handoff \citep{verl_8299}.
Table~\ref{tab:hybrid-trees} sets these designs beside our measurement of what a branch inherits from its siblings.

\begin{sidetable}{\captitle{Work on prefix trees over hybrid models, and what each shows about the state a branch inherits.} \emph{Purpose} is what the tree is used for. For the methods of speculative decoding the table gives the design only.}{tab:hybrid-trees}
\setlength{\tabcolsep}{4pt}
\begin{tabularx}{\linewidth}{@{}lP{17mm}YY@{}}
\toprule
Work & Purpose & Recurrent state at a branch & Evidence about the inherited state \\
\midrule
verl issue \citep{verl_8299} & Training & Handoff from the parent, proposed & Points out that the recurrent layers of \texttt{Qwen3.5} ignore the attention mask \\
Tree Training \citep{wang_tree_2026} & Training & Parent's recurrent state and last convolution outputs & Numerical check of the handoff on a 2-layer \texttt{Qwen3.5} in FP32 \\
HARTS \citep{meng_harts_2026} & Training & Handoff of Kimi Delta Attention state at chunk boundaries, with replay of the tokens between the fork and the preceding boundary & Logit differences on the 7.9B model comparable to the variation between baseline reruns. Without replay, outputs diverged after the first handoff \\
STree \citep{wu_stree_2025} & Speculative decoding & State-transition matrices accumulated along the tree, on Mamba2 hybrids & --- \\
Twig \citep{wang_twig_2026} & Speculative decoding & Recurrence factorized over a linear-attention tree in one kernel & --- \\
TreeWY \citep{ghantasala_treewy_2026} & Speculative decoding & Every node of a GDN draft tree on \texttt{Qwen3.5} from one triangular solve & --- \\
\citet{oda_trees_2026} & Speculative decoding & Rollback-free tree verification for GDN layers & --- \\
LumoTree \citep{ma_lumotree_2026} & Speculative decoding & Independent paths processed in parallel, with coordinated convolution gathering & --- \\
qwen-rlcd \citep{qwen_rlcd} & Decision scoring & Forked between questions & Zeroing the forked recurrent or convolution state moved the hidden state read at a branch by up to 6.3 or 3.1, on \texttt{Qwen3.5-0.8B-Base} in FP32 on CPU \\
This paper & Decision scoring & Isolated, or inherited from earlier siblings (Sec.~\ref{sec:leak}) & Inherited state changed 126 to 361 of 400 own-order answers across three models, against 1 to 6 when isolated, mostly through the recurrence \\
\bottomrule
\end{tabularx}
\end{sidetable}

Speculative decoding verifies trees of draft tokens, and several methods do so on hybrid models, among them Twig and TreeWY from August 2026 and LumoTree from September 2026 (Table~\ref{tab:hybrid-trees}).
Rev's path-GDN instead runs each GDN layer separately on every root-to-leaf path of the trie from zero padding and a zero state (Sec.~\ref{sec:method-executors}).
LumoTree's path-parallel layout makes it the closest of these to path-GDN.

The qwen-rlcd repository \citep{qwen_rlcd}, created in September 2026, applies state forking to decision scoring.
It runs Qwen3.5 models at 0.8B, 9B and 35B-A3B as decision models in Jev's format without further training and forks the convolution and recurrent state so that the questions of a request do not see each other.
Every branch still contains the question's whole option list, rendered in sorted key order, so its answers do not depend on the order in the request because the options are sorted, not because they are isolated.
Its negative controls, which zero the forked GDN state, show that a branch depends on that state (Table~\ref{tab:hybrid-trees}).
With the state forked correctly, a branch stayed within $4.8\times10^{-5}$ of separate inputs.
Kev \citep{kev_4b_2026,kev_27b_2026}, the baseline of our experiments, also runs each question as its own sequence after the state but lists all options of the question in one input (Sec.~\ref{sec:models}).

\notetext{Caching systems share prefixes across requests. RadixAttention \citep{zheng_sglang_2024}, Hydragen \citep{juravsky_hydragen_2024} and ChunkAttention \citep{ye_chunkattention_2024} do so for attention. Marconi \citep{pan_marconi_2024} caches the recurrent state of hybrid models, which can then serve only exact prefix matches, and SuffixReplay \citep{liu_just_2026} (September 2026) reconstructs the linear-attention state approximately by replaying a recent suffix.}

\paragraph{Floating-point determinism}
Floating-point addition is not associative, so the result of a reduction on a GPU depends on the order in which a kernel adds its partial sums.
\citet{shanmugavelu_impacts_2024} measured the run-to-run variability that atomic operations introduce into parallel reductions and examined PyTorch's deterministic options on GPUs.
For LLM evaluation, \citet{atil_non_2024} found accuracy to vary by up to 15\% across 10 runs of 5 LLMs configured to be deterministic.
\citet{yuan_understanding_2025} showed that changing the evaluation batch size, the number of GPUs or the GPU type changed greedy outputs in bf16, with accuracy differences of up to 9\% for DeepSeek-R1-Distill-Qwen-7B, and proposed computing in FP32 while storing 16-bit weights.
Horace He at Thinking Machines Lab \citep{he_defeating_2025} traced the nondeterminism of LLM inference servers mainly to kernels that are not batch-invariant, whose reduction order changes with the batch size, and made RMSNorm, matrix multiplication and attention batch-invariant.
Table~\ref{tab:numerics-prior} sets the two fixes Rev needed for bit-identical outputs against these findings.

The per-option head, the attention mask with shared positions, path-GDN, state forking, and a prefix trie that holds several questions about one state each have a precedent in the work above.
Rev combines them in one trained decision model that keeps options apart in the GDN layers as well as in attention and places all questions of a request in one trie.

%% file: sections/setup.tex
\section{Setup and the Mask-Only Construction}
\label{sec:setup}

Rev (rubric evaluator) scores every option of a typed question in its own input. This section defines the requests it answers and the head it scores options with, states why that head makes the answers independent of option order in exact arithmetic, and shows why sharing a prefix trie under an attention mask loses this property on a hybrid architecture. The two Rev models we study are described in Section~\ref{sec:models}.

\subsection{Typed decisions}
\label{sec:task}

A decision model receives a request with two parts. The first is the \emph{state} $s$, the content to be judged, such as an agent trace, a customer message or an invoice, given as text or JSON. The second is one or more \emph{typed questions} about that state. Question $j$ has instructions $I_j$, a type, and $K_j\ge 2$ \emph{options}, each with a key and a natural-language description $c_{jk}$. The model returns a probability distribution $p_j$ over the options of each question, and the type of the question fixes how an answer is read from that distribution. Rev uses the three question types of Jev and their names.

A \emph{Choice} question lists unordered named categories, and its answer is the most probable category together with the full distribution. A \emph{Noul} question is binary. Its two options are \texttt{true} and \texttt{false}, the request may give a description of each, and the answer is $p_j(\texttt{true})$. When a request gives only the instructions, Rev scores the fixed descriptions ``The answer to the question is yes.'' and ``The answer to the question is no.'' A \emph{Score} question has $K_j$ ordered levels, each with a description. With levels numbered from 0, its answer is the mean level $\sum_{k=0}^{K_j-1}k\,p_{jk}$. Table~\ref{tab:split} marks the types whose options an application may list in any order. An application may also list the questions of a request in any order, whatever their types.

We measure on the test split of the typed-decisions benchmark~\citep{typeddecisions2026}. It has 400 cases, 100 from each of 4 workflows (agent-trace observability, customer service, invoice processing and security incidents). Each case is a state with 5 questions, which gives the 2,000 questions in Table~\ref{tab:split}.

\begin{sidetable}{\captitle{Questions in the typed-decisions test split.} Noul questions without descriptions are scored with the fixed descriptions given in the text. \emph{Any order} says whether an application may list the options in any order. Reordering the Score levels changes the question, because their order defines the scale. \emph{Option text} is the text $a_{jk}$ that Rev renders into an option's input (Sec.~\ref{sec:head}).}{tab:split}
\begin{tabularx}{\linewidth}{@{}lr>{\raggedright\arraybackslash\hsize=.9\hsize}X>{\raggedright\arraybackslash\hsize=1.35\hsize}Xl>{\raggedright\arraybackslash\hsize=.75\hsize}X@{}}
\toprule
Type & Questions & Options per question & Option text & Any order & Answer returned \\
\midrule
Choice & 600 & 4 in 400 questions, 5 in 200 & Key and description, but no key that repeats the description or is only an identifier, such as a letter or a number & Yes & Most probable category and distribution \\
Noul & 600 & 2, with descriptions given in 400 questions and the fixed descriptions used in 200 & Description, or the fixed sentence & Yes & $p(\texttt{true})$ \\
Score & 800 & 4 levels in 700 questions, 5 in 100 & Level description & No & Mean level and level distribution \\
\midrule
All & 2,000 & & & & \\
\bottomrule
\end{tabularx}
\end{sidetable}

\subsection{One input per option}
\label{sec:head}

Rev scores options with the standard multiple-choice head~\citep{devlin_bert_2018,hf_multiple_choice}. Each option is rendered into its own input together with the state and the question's instructions, the decoder runs on that input, and the scores of a question's options are normalized with a softmax. The rendered text of an option, $a_{jk}$, depends on the type (Table~\ref{tab:split}). For option $k$ of question $j$,
\begin{equation}
  h_{jk}=f_\theta\bigl(\operatorname{render}(s,I_j,a_{jk})\bigr),
  \label{eq:path}
\end{equation}
where $f_\theta$ is the decoder with parameters $\theta$ and $h_{jk}$ is its final hidden state, after the last normalization, at the last input token. The rendered input is a chat-formatted prompt that asks for a Yes or No answer, and its last token is the position where a direct answer would begin (Figure~\ref{fig:rendered-input}). As in pointwise rerankers~\citep{nogueira_document_2020}, the raw score at that position is the log-odds of \texttt{Yes} against \texttt{No},
\begin{equation}
  z_{jk}=\left(E_{\mathtt{YES}}-E_{\mathtt{NO}}\right)^{\mathsf T}h_{jk},
  \label{eq:readout}
\end{equation}
where $E_{\mathtt{YES}}$ and $E_{\mathtt{NO}}$ are the embedding rows of the two answer tokens.\footnote{The rows come from the input embedding matrix, which \texttt{Qwen3.5-4B} ties to its output head. \texttt{Qwen3.5-27B} has a separate output head, which Rev never loads.} The head therefore adds no parameters, and fine-tuning updates these two rows along with the rest of the language model. The answer distribution and the training loss are
\begin{equation}
  p_{jk}=\frac{\exp(z_{jk})}{\sum_{m=1}^{K_j}\exp(z_{jm})},
  \qquad
  \mathcal L(\theta)=-\frac{1}{B}\sum_{j=1}^{B}\sum_{k=1}^{K_j}q_{jk}\log p_{jk},
  \label{eq:softmax-loss}
\end{equation}
where $B$ is the number of questions in a batch and $q_j$ is the target distribution. It is one-hot for a hard label, or the label distribution of the source dataset when that dataset provides one. Each question contributes once, however many options it has. Prism-1~\citep{teng_prism_2026} trains the same head on attention-only decoders, and its training data also include typed-decisions.

\paperfigure{rendered-input}{\captitle{The rendered input of one option.} The input of the Choice option \emph{Factual error} from the request of Figure~\ref{fig:prefix}. Chat-template tokens are shown as role labels, and the colours mark the same segments as in Figure~\ref{fig:prefix}: the opening shared by every input (dark blue), the question's instructions (purple) and the option's own text (gold). The template labels the option's text \emph{Criterion}. The key of this option repeats its description, so only the description is rendered. The raw score $z_{jk}$ of Equation~\ref{eq:readout} is read at the last token, which follows the closed reasoning block.}{fig:rendered-input}

\subsection{Invariance in exact arithmetic}
\label{sec:invariance}

\begin{proposition}
\label{prop:invariance}
Suppose each raw score $z_{jk}$ is a function of $(s,I_j,a_{jk})$ alone. If a request lists the options of a Choice or Noul question, or its questions, in a different order, then in exact arithmetic every option keeps its probability $p_{jk}$, and the set of most probable options is unchanged. The chosen answer can change only when two or more options tie exactly for the highest probability and the tie is broken by list position.
\end{proposition}

\begin{proof}
The reordered request yields the same set of inputs in Equation~\ref{eq:path}, so every option receives the same raw score. The softmax denominator in Equation~\ref{eq:softmax-loss} sums the same scores in another order, which in exact arithmetic gives the same value.
\end{proof}

SBP and Prism-1 state the same property for their constructions~\citep{mcilroyyoung_order_2024,teng_prism_2026}. To rely on the proposition, an implementation must make each raw score depend only on the state, the instructions and the option's text. Running every option as a separate input does this, but the decoder then processes the shared state and instructions $K_j$ times for a question with $K_j$ options. The proposition holds in exact arithmetic. In bf16, the rounding of a sum on a GPU can also depend on where tokens sit in memory and on the kernel that computes it, and Section~\ref{sec:results-numerics} measures what this does to Rev.

\subsection{Sharing the prefix on an attention-only decoder}
\label{sec:inherited}

The inputs of one request share long prefixes. Every input begins with the same system message and state, and the inputs of one question also share its instructions. In the prefix trie of a request, each node holds a run of tokens and points to its parent. Nodes branch at the first token where inputs differ, so the tokens along a root-to-leaf path are exactly one option's input. For execution the nodes are laid out depth-first in one flat sequence. Sibling options follow the order the request lists them in, or the order in which their first distinct token appears when several options share further tokens after the branch point.

On an attention-only decoder, an attention mask and shared position indices make this flat sequence compute the same scores as separate inputs. Under this trie mask, each token attends only to the tokens of its ancestors and to the earlier tokens of its own node, and position indices continue from the parent, so every branch starts at the position it would have had in its own input. Shared positions go back to Parallel Context Windows~\citep{ratner_parallel_2022}, and the mask with shared positions is the construction of SBP and of the tree attention of \citet{liu_reducing_2026}. Every other operation of a transformer decoder acts on one token at a time. On such a decoder the mask and the positions are therefore enough for the premise of Proposition~\ref{prop:invariance} to hold, and this is the mask-only construction of the introduction.

\subsection{Why a hybrid architecture differs}
\label{sec:hybrid}

\texttt{Qwen3.5}~\citep{qwen35} has a hybrid architecture. In each group of 4 decoder blocks, the first 3 replace attention with Gated DeltaNet (GDN)~\citep{gateddeltanet} and the fourth uses full attention. A GDN layer projects each token to a query $q_t$, a key $k_t$ and a value $v_t$, passes them through a causal depthwise convolution of width 4, and L2-normalizes the keys. It then updates a matrix-valued recurrent state $S_t$ and reads it with the query,
\begin{equation}
  S_t=S_{t-1}\,\alpha_t\left(I-\beta_t k_t k_t^{\mathsf T}\right)+\beta_t v_t k_t^{\mathsf T},
  \qquad
  o_t=S_t q_t,
  \label{eq:gdn}
\end{equation}
where the gate $\alpha_t\in(0,1)$ decays the old recurrent state and $\beta_t\in(0,1)$ sets the strength of the write. The convolution and the recurrence both read the flat sequence in order, and neither consults the attention mask.

An attention layer reads the keys and values of earlier tokens, which is the step that the trie mask of Section~\ref{sec:inherited} restricts. A GDN layer instead carries a fixed-size summary of every token up to and including the current one (Figure~\ref{fig:hybrid}).

\paperfigure{16-hybrid-context}{\captitle{\texttt{Qwen3.5} interleaves full attention with Gated DeltaNet (GDN).} Top, the hybrid architecture of \texttt{Rev-gen1-mini} (Sec.~\ref{sec:models}), 8 groups of 3 GDN blocks followed by 1 full-attention block, with separate weights in each of the 32 blocks. Every block also has a feed-forward network. (a) Attention at token $t$ combines its query with the keys and values of positions 1 through $t$. (b) A GDN layer decays and updates a matrix-valued recurrent state with the current token's key, value and gates (Equation~\ref{eq:gdn}).}{fig:hybrid}

Under the mask-only construction, take an option whose branch is laid out after a sibling (Figure~\ref{fig:mechanism}b). In the depth-first layout, the token just before the branch is the last token laid out for that sibling, not the last token of the parent. Tokens of earlier siblings therefore enter the branch's computation in two ways. First, the convolution at the first 3 tokens of the branch mixes in up to 3 final tokens of the preceding sibling in place of the parent's. This leak enters only at the branch boundary, but the recurrence and the later layers carry what it changes there through the rest of the branch. Second, the recurrence starts the branch from the recurrent state left after the parent and every sibling laid out before it, where a separate input would start from the parent's recurrent state. What the earlier siblings leave in $S_t$ still reaches the readout through the later GDN and attention layers.\footnote{Because the keys have unit norm, each factor $I-\beta_t k_t k_t^{\mathsf T}$ has spectral norm at most 1, so this residue shrinks at least by the product of the gates $\alpha_t$ over the tokens that follow.} The raw score of an option therefore depends on which siblings precede it, which the listed order of the options decides, and the premise of Proposition~\ref{prop:invariance} fails. Only the first-listed option starts directly from its parent's recurrent state. When several questions share one trie, the branches of a question likewise inherit the recurrent state of the questions laid out before it.

Section~\ref{sec:leak} measures how large these leaks are in Rev's weights and in \texttt{Qwen3.5-4B}, the base model of \texttt{Rev-gen1-mini}. Rev removes both by running the GDN layers of each root-to-leaf path in isolation (Sec.~\ref{sec:method}).

\subsection{Models}
\label{sec:models}

Every Rev model uses the head of Section~\ref{sec:head} on a \texttt{Qwen3.5} base model. Rev places all questions of a request in one trie of at most 16,384 tokens, a limit that every request of the test split fits within. It applies the trie mask and shared positions in its attention layers and isolates the GDN computation of every root-to-leaf path (Sec.~\ref{sec:method}). We study two Rev models (Table~\ref{tab:models}). \texttt{Rev-gen1-mini} is fine-tuned from \texttt{Qwen3.5-4B}, and \texttt{Rev-gen1-midi} from \texttt{Qwen3.5-27B}. Both were fine-tuned on 600,000 training examples, drawn from the training splits of typed-decisions~\citep{typeddecisions2026} and 18 other public datasets and recast as typed questions.\footnote{ACOS~\citep{cai_aspect_category_opinion_sentiment_2021}, ANLI~\citep{nie_adversarial_2020}, ARC-Challenge and ARC-Easy~\citep{clark_think_2018}, BANKING77~\citep{casanueva_efficient_2020}, ContractNLI~\citep{koreeda_contractnli_2021}, Amazon ESCI~\citep{reddy_shopping_2022}, GSM8K~\citep{cobbe_training_2021}, HellaSwag~\citep{zellers_hellaswag_2019}, Humicroedit~\citep{hossain_president_2019}, iSarcasmEval~\citep{abu_farha_semeval_2022_2022}, MMLU~\citep{hendrycks_measuring_2021}, NLI4CT~\citep{jullien_semeval_2023_2023}, SciFact-Open~\citep{scifactopen}, SGD~\citep{rastogi_towards_2019}, VAST~\citep{allaway_zero_shot_2020}, WinoGrande~\citep{sakaguchi_winogrande_2019} and BEV~\citep{bev2026}.} Two synthetic sets of our own, of 27,039 and 5,469 questions before filtering, were also included. Every training question, those of typed-decisions included, was kept only when Jev's answer agreed with its label. The weights of both models are publicly available.\footnote{\url{https://huggingface.co/delip/Rev-gen1-mini} and \url{https://huggingface.co/delip/Rev-gen1-midi}, part of the collection \url{https://huggingface.co/collections/delip/rev-gen1}. The \texttt{Qwen3.5} checkpoints also contain a vision encoder, which Rev does not use.}

\begin{sidetable}{\captitle{The two Rev models and the joint-input baseline.} The models are compared in two pairs of matched size, which share a block layout but start from different base models. \texttt{Qwen3.8-27B} is a later release than \texttt{Qwen3.5-27B}, and \texttt{Qwen3.5-4B} is the post-trained version of \texttt{Qwen3.5-4B-Base}. A block is one decoder layer, with either Gated DeltaNet or full attention followed by a feed-forward network. The joint-input models keep the listed order for Choice and Score and always render Noul as ``no'' before ``yes''.}{tab:models}
\begin{tabularx}{\linewidth}{@{}lll>{\raggedright\arraybackslash\hsize=1.1\hsize}X>{\raggedright\arraybackslash\hsize=1.05\hsize}X>{\raggedright\arraybackslash\hsize=.85\hsize}X@{}}
\toprule
Model & Base model & \shortstack[l]{Blocks\\(GDN + attention)} & Fine-tuning & Options of a question & Readout \\
\midrule
\texttt{Rev-gen1-mini} & \texttt{Qwen3.5-4B} & 24 + 8 & Every parameter, 600,000 examples & One input each & \texttt{YES}/\texttt{NO} log-odds, softmax \\
\texttt{Rev-gen1-midi} & \texttt{Qwen3.5-27B} & 48 + 16 & Every parameter, 600,000 examples & One input each & \texttt{YES}/\texttt{NO} log-odds, softmax \\
\texttt{Kev-4B} & \texttt{Qwen3.5-4B-Base} & 24 + 8 & Rank-16 LoRA adapter and pointer head & One input, listed order (Noul fixed) & Pointer head, softmax \\
\texttt{Kev-27B} & \texttt{Qwen3.8-27B} & 48 + 16 & Every weight, then averaged with an earlier adapter-trained model (weight 0.85 on the fine-tuned model, 0.15 on the earlier one) & One input, listed order (Noul fixed) & Pointer head, softmax \\
\bottomrule
\end{tabularx}
\end{sidetable}

Rev gives each option its own input. The alternative is \emph{joint input}, which lists all options of a question in one input, as the baseline of \citet{liu_reducing_2026} does. We use Kev~\citep{kev_2026} as the joint-input baseline. It is an openly released family of decision models that accepts the same requests as Jev, a state together with typed questions. Kev includes models at the two sizes we study, 4B and 27B, built on hybrid Qwen base models with the same block layout as Rev's (\texttt{Qwen3.5-4B-Base} and \texttt{Qwen3.8-27B}), so the two designs can be compared at matched size. A Kev input holds the state, then the instructions and the text of each option between delimiter tokens, and it ends with a decision token. The text of a Choice option is its key followed by its description, a Noul option is ``no'' or ``yes'' followed by the description when one is given, and a Score level is its description. A pointer head scores each option by the scaled dot product of learned projections of two hidden states, the one at the decision token and the one at the option's closing delimiter, and a softmax over the options gives the distribution. Each question runs as its own row after the state, so questions do not see each other, but the decision token attends to every option of its question. Kev's implementation can encode each option separately, but not on a hybrid architecture, so both released checkpoints read the options of a question jointly. Kev's training permutes the order of Choice options in every training record. At inference Choice and Score options keep the order the request lists them in, while the Noul options are always rendered with ``no'' before ``yes'', whatever order the request uses. Table~\ref{tab:models} lists how each Kev model was fine-tuned.\footnote{Checkpoints \texttt{jaredpalmer/kev-4b} and \texttt{jaredpalmer/kev-27b} at their tag v1.0 (revisions \texttt{591dcb5b} and \texttt{af0e6d55}), served with the code at revision \texttt{84847f0a} of \url{https://github.com/jaredpalmer/kev}.}

\notetext{The training data of both Rev models include the training split of typed-decisions, so its test split is within their training distribution. \texttt{Kev-4B}'s model card lists its training data, and typed-decisions is not among them. \texttt{Kev-27B}'s full-weight fine-tuning used a private corpus that includes 119 licensed task families whose names are not published, so we cannot rule out that it saw typed-decisions, although nothing in its documentation suggests that it did. The count of changed answers does not use the reference labels, although exposure could still affect it by making a model more confident on those questions.}

%% file: sections/method.tex
\section{Isolating Recurrent State in a Trie}
\label{sec:method}

Section~\ref{sec:hybrid} showed that the mask-only construction lets earlier siblings leak into a branch through the GDN layers. Rev adapts prefix-trie scoring to \texttt{Qwen3.5} by giving each root-to-leaf path its own GDN state. We call the projections and feed-forward networks the \emph{dense layers}. These layers and attention still run once per trie token. Two further changes to the floating-point computation made the outputs bit-identical under every option ordering we ran on the test split, in bf16 on B200 GPUs.

\subsection{The trie}
\label{sec:method-trie}

The complete input of an option holds the chat template, the state, the question's instructions, the option's text $a_{jk}$ and the markers that open the assistant's reply. Rev first renders this input for each option and tokenizes each input on its own. The trie is then built from these token sequences by merging identical token prefixes. Tokenization happens before merging, so every root-to-leaf path is exactly the token sequence of one option's input. Each node holds a maximal run of tokens shared by all paths through it, together with the index of its parent, and a node branches at the first token where its paths differ. This is a compressed trie \citep{morrison_patricia_1968}. The root holds the tokens that every input of the request shares, which include the template and the state. Below the root, the paths of one question share that question's text until they divide into one leaf per option, and an option's score is read at the last token of its leaf. If the packed inputs do not all begin with the same token, the same construction yields several tries side by side, one per root.

Figure~\ref{fig:prefix} shows the trie of a request with three questions. Its 8 options would occupy 625 tokens as separate inputs, and the trie stores them in 184.

\paperfigure[.8]{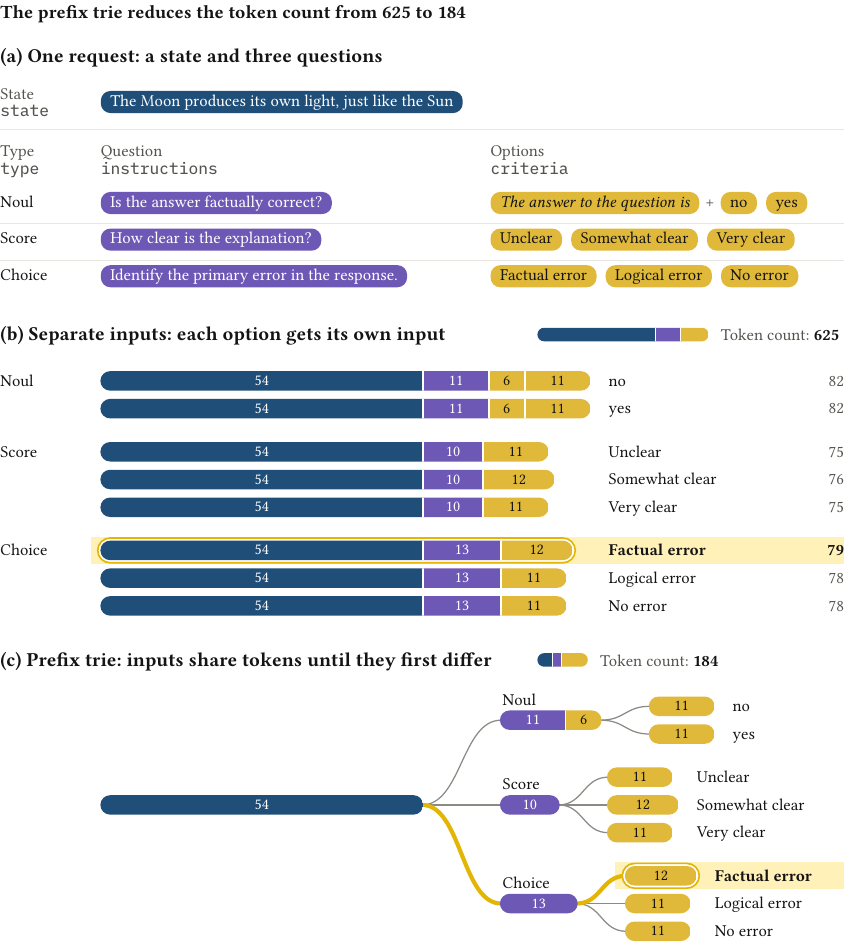}{\captitle{Separate inputs and the prefix trie for one request.} (a) A state with three typed questions. The Noul question gives no descriptions, so its options are scored with the fixed descriptions of Section~\ref{sec:task}. (b) As separate inputs, every option repeats the 54 tokens that open each input (dark blue) and its question's instructions (purple) before its own text (gold), 625 tokens in all. (c) In the trie, each shared run is stored once, 184 tokens in all. Numbers in the bars are token counts. The highlighted path is the complete input of the Choice option \emph{Factual error}, shown as text in Figure~\ref{fig:rendered-input}.}{fig:prefix}

The trie is laid out as one flat sequence of tokens in the depth-first order of Section~\ref{sec:inherited}, with each node's tokens contiguous. Before the trie is built, Rev sorts the questions of a request by the length of their longest input, in 256-token ranges, and then by their number of options, in ranges that double in width (2--3, 4--7, 8--15 and so on). The sort is stable, so the listed order of questions survives only among questions that tie on both. Each token keeps the position it would have in its option's separate input. The root's tokens are numbered from 0, every other node continues from the last position of its parent, and sibling branches therefore reuse the same positions.

Depth-first numbering also gives a constant-time ancestor test. Let $\ell_v$ be the index of node $v$ in depth-first order and $u_v$ one more than the largest index in $v$'s subtree. A node $a$ is an ancestor of $v$, or $v$ itself, exactly when $\ell_a \le \ell_v < u_a$. With $n(i)$ the node that holds token $i$, query token $i$ may attend to key token $j$ when
\begin{equation}
  M_{ij} = \bigl[\, j \le i \,\bigr] \wedge \bigl[\, \ell_{n(j)} \le \ell_{n(i)} < u_{n(j)} \,\bigr].
  \label{eq:trie-mask}
\end{equation}
The first condition is causality in the flat sequence, and the second restricts the keys to the query's own path. We pass Equation~\ref{eq:trie-mask} as a block mask to FlexAttention, PyTorch's attention operator for user-defined masks \citep{dong_flex_2024}. It divides the flat sequence into 128-token blocks and skips every pair of query and key blocks that contains no allowed entry. With the mask and the continued positions, every query in an attention layer sees the same keys at the same rotary positions as in its own input. The projections, normalization and feed-forward networks act on each token separately and need no change. Up to this point the trie is the mask-only construction of Section~\ref{sec:inherited}, which in exact arithmetic isolates every option on an attention-only decoder.

\subsection{Two exact executors for GDN layers}
\label{sec:method-executors}

We call a procedure that runs the GDN layers on the trie an \emph{executor}. An executor is exact if every token receives the convolution window and recurrent state that its own path alone would produce. Running the convolution and the recurrence over the flat sequence is not exact in this sense (Sec.~\ref{sec:hybrid}).

\paragraph{Level-by-level state forking} The first executor forks the GDN state at each branch point (Figure~\ref{fig:mechanism}c), the design that Tree Training uses in training \citep{wang_tree_2026}. It processes the trie one depth at a time. At each depth it groups the nodes by length rounded up to a power of two and runs each group's convolution and recurrence as batched calls. Each root starts with an all-zero convolution window and a zero recurrent state. Every other node starts its convolution from the last 3 tokens on its path, which include grandparent tokens when the parent is shorter than 3 tokens. The GDN kernel works in 64-token chunks, and cutting a chunk at a branch point would change how its matrix products round. A node's recurrence therefore starts from the FP32 state at the last complete chunk boundary on its path, and the executor replays the path's tokens since that boundary, at most 63, in front of the node's own tokens. Chunk boundaries then fall at the same path positions as in a separate input.

\paragraph{Path-GDN} The second executor runs the GDN layers on paths rather than on the trie (Figure~\ref{fig:mechanism}d). For each leaf it gathers the flat indices of the root-to-leaf path. Paths are grouped by length rounded up to a power of two and stacked as the rows of a padded matrix, with at most 65,536 positions per group. Padding sits at the end of each row and is set to zero. Each row starts with an all-zero convolution window and a zero recurrent state, exactly as a separate input would. Each trie token takes its output from the first row that contains it, and the outputs are scattered back to the flat sequence before the layer's gated normalization and output projection. Path-GDN thus recomputes a shared ancestor once for every path through it, while attention and the dense layers still run once per trie token. Inside the GDN layers each path is processed as if it were a separate input, so path-GDN is exact as long as the gather and the scatter put every token in the right place.

Both executors backpropagate through the shared prefixes. An activation $h$ on a shared prefix is used by every path through it, so backpropagation sums the contributions of those paths,
\begin{equation}
  \frac{\partial \mathcal{L}}{\partial h} = \sum_{k \in \mathcal{P}(h)} \left(\frac{\partial z_k}{\partial h}\right)^{\!\mathsf{T}} \frac{\partial \mathcal{L}}{\partial z_k},
  \label{eq:prefix-gradient}
\end{equation}
where $\mathcal{P}(h)$ is the set of options whose paths contain $h$ and $z_k$ is the score of option $k$. Running the options as separate inputs accumulates the same sum. Matching it is the correctness criterion of packing without cross-contamination and of shared-prefix training \citep{krell_efficient_2021,liu_prefix_2025,wang_tree_2026}.

We checked both executors on CPU against separate inputs, using small randomly initialized models, and on GPU against each other (Table~\ref{tab:verification}). On CPU each executor uses a reference implementation, which replaces FlexAttention with a dense mask and the chunked GDN kernel with a token-by-token recurrence. Both reproduced the scores and every parameter gradient of the separate inputs within FP32 tolerances. On GPU, the two executors gave bit-identical probabilities on every output of a \texttt{Rev-gen1-mini} evaluation in bf16. This agreement is consistent with the design of the two executors, which both keep the recurrence's 64-token chunk boundaries at the same path positions. The experiments in Sections~\ref{sec:results-order} and~\ref{sec:results-numerics} use path-GDN.

\begin{sidetable}{\captitle{Checks of the two exact executors.} The first two CPU checks used two small randomly initialized models built from \texttt{Qwen3.5}'s GDN and attention blocks, alternating one to one, with 4 and 32 layers, hidden size 32 and a 96-token vocabulary. Their inputs formed 2 tries with 6 leaves in total. The third tested the replay of partial chunks on its own, running the GDN recurrence alone on random inputs with one branch point. The GPU check ran \texttt{Rev-gen1-mini} on 2,100 requests, which sent every case of the test split once for each cyclic shift of its Choice options and once more unchanged.}{tab:verification}
\begin{tabularx}{\linewidth}{@{}lllYl@{}}
\toprule
Setting & Executor & Compared against & Quantities & Tolerance \\
\midrule
CPU, FP32 & Both & Separate inputs & Scores and every parameter gradient & Abs.\ $2\times10^{-6}$, rel.\ $\le 2\times10^{-4}$ \\
CPU, FP32 & Level-by-level & Separate inputs & Weights after one AdamW step & Abs.\ $2\times10^{-6}$, rel.\ $\le 2\times10^{-4}$ \\
CPU, FP32 & Level-by-level & Unbranched sequences & Outputs and gradients after replaying a partial chunk at a branch point & Abs.\ $10^{-6}$, rel.\ $10^{-5}$ \\
B200, bf16 & Path-GDN & Level-by-level & Probabilities, 10,500 per-question outputs & Bit-identical \\
\bottomrule
\end{tabularx}
\end{sidetable}

\begin{sidetable}{\captitle{Path-GDN issues about 18 times fewer kernel launches than level-by-level forking at the same matrix-multiply time.} One microbatch of \texttt{Rev-gen1-mini}'s training workload, profiled on an H200 after warm-up, with the base \texttt{Qwen3.5-4B} weights and the same packing for both executors. Kernel launches and asynchronous memory copies are host-side CUDA API calls, and GDN forward calls count calls to a GDN layer's forward computation. Matrix-multiply time is the device time the profiler attributes to matrix-multiply operators. Training throughput and peak memory were measured separately on the base weights, over two warm repeats of one fixed 128-question training update with the same limit of 8,192 tokens packed into each microbatch.}{tab:executors}
\begin{tabularx}{\linewidth}{@{}Yrrr@{}}
\toprule
 & Level-by-level & Path-GDN & Path-GDN change \\
\midrule
Kernel launches & 219,143 & 12,269 & 17.9$\times$ fewer \\
Asynchronous memory copies & 218,180 & 1,062 & 205$\times$ fewer \\
GDN forward calls & 1,584 & 96 & 16.5$\times$ fewer \\
Matrix-multiply device time (ms) & 132.56 & 131.92 & 1.00$\times$ \\
Training throughput (questions/s) & 2.30 & 23.88 & 10.4$\times$ higher \\
Peak allocated memory (GiB) & 72.75 & 74.41 & +2.3\% \\
\bottomrule
\end{tabularx}
\end{sidetable}

On one profiled microbatch, path-GDN issued far fewer launches and copies than level-by-level forking at the same matrix-multiply time. Over a whole training update on the base weights, it trained 10.4 times as fast for 2.3\% more peak memory (Table~\ref{tab:executors}). In exchange, it repeats the convolution and recurrence of every shared token once per path through it. Over the last 100,000 of \texttt{Rev-gen1-mini}'s 600,000 training examples, path-GDN's convolution and recurrence processed 143.9M padded positions. That is 5.3 times the 27.3M tokens in the tries and 1.37 times the 105.4M tokens that separate inputs would have held. The level-by-level executor in this comparison is our own implementation, with batched calls per depth and length group. HARTS packs the branches of state forking into fewer calls, one per round rather than one per node (Sec.~\ref{sec:related}).

\subsection{Bit-exact invariance in floating point}
\label{sec:method-numerics}

In exact arithmetic, both executors compute every option's score from its own input alone, so reordering the options only permutes their probabilities (Proposition~\ref{prop:invariance}). Rev runs in bf16 on GPUs, where the rounding of a result can depend on where its tokens sit in memory and on kernels that are not deterministic. We found two such dependences in Rev as we first evaluated it (Secs.~\ref{sec:numerics-layout} and~\ref{sec:numerics-kernel}). That version is called Rev \emph{without the fixes} in what follows. After the two changes below, neither dependence appeared in our runs.

\paragraph{Canonical packing} The depth-first layout lists a node's children in the order of the request, so reordering the options moves each option's tokens to other places in the flat sequence. FlexAttention accumulates attention over the 128-token key blocks of the flat sequence. Moving an option's tokens changes which block each of its keys falls in, and probably with it the order in which the partial sums are added. A moved option's attention output can then differ in its last bits even though its queries, attention keys, values and allowed positions are unchanged. The request assigns each option an identifier, its key (Sec.~\ref{sec:task}). Canonical packing sorts the options of each Choice and Noul question by key before the trie is built and returns each probability under its original key. Score levels form an ordered scale and keep their order. Every option is still scored from the same token path, and only the path's place in the flat sequence becomes independent of the order in the request. The order of the questions within a request can still affect the layout, because questions of similar length and number of options are packed in request order. Our experiments permute only the options and keep the order of the questions.

\paragraph{An FP32 output stage for the gated delta rule} The chunked gated delta rule of the FLA library \citep{yang_fla_2024} computes its output in a final stage, a Triton kernel that forms the output of each chunk from the queries, keys, values, gates and per-chunk states.\sidebox{FLA (flash-linear-attention), \texttt{fla-core} 0.5.2, with Triton 3.6 on B200 GPUs.} On \texttt{Rev-gen1-midi} this kernel gave different outputs for identical inputs in some repeated passes. We replaced the stage with a PyTorch implementation of the same algebra. It applies the same casts and accumulates in FP32 as the kernel does, but computes its products as FP32 cuBLAS matrix multiplications, with bf16 autocast turned off inside the stage. We have not established why the Triton kernel varies. FLA's forward pass uses no atomic operations and a fixed autotuning key, so we suspect the code that Triton 3.6 generates for the B200 or a kernel selection made in each process.

Neither change sufficed alone on \texttt{Rev-gen1-midi}. With canonical packing alone, 1,746 of 2,000 questions still received more than one distribution. With the FP32 stage alone and the listed layout, repeats were bit-identical, but 999 of the 2,000 questions received more than one distribution, so the layout dependence was present on this model as well (Table~\ref{tab:numerics-fixes}). With both changes, \texttt{Rev-gen1-mini} and \texttt{Rev-gen1-midi} each gave exactly one probability distribution per question across every ordering, repeat and GPU process that we ran (Sec.~\ref{sec:numerics-fixes}).

%% file: sections/results-order.tex
\section{Option-Order Dependence in Decision Models}
\label{sec:results-order}

\citet{liu_reducing_2026} measured how often 10 decision models change their answer when only the order of the options changes, and found order dependence in most of them. We compared 9 decision models under one protocol, in which each question is presented in every cyclic shift of its options. Five are deployed models whose architectures differ from Rev's. The other 4 are the 2 Kev models, which read all options of a question in one input, and the 2 Rev models. All 4 are fine-tuned from hybrid Qwen models with the same block layout, at the same two sizes. We also ran the weights of both Rev models, and \texttt{Qwen3.5-4B}, the base model of \texttt{Rev-gen1-mini}, under the mask-only construction.

\subsection{Order dependence across decision models}
\label{sec:order-deployed}

We used the 600 Choice questions of the typed-decisions test split (Table~\ref{tab:split}), each with 4 or 5 options. Let $K$ be the number of options of a question. Each question was presented in each of the $K$ cyclic shifts of its options, so every option appeared once in every list position. A question \emph{changed} if its answer was not the same under all $K$ shifts. Four of the deployed models, the OpenAI Decision API, \texttt{Jev~1.13.0}~\citep{almeida2026jev}, \texttt{pplx-decider-v1.3} and \texttt{gemini-decision-1}, are hosted services. The fifth, \texttt{OpenDecider-small}, is an open release that we ran ourselves. These five were sent the shifts directly, along with identical copies of the original request that separate run-to-run variation from order effects (App.~\ref{sec:app-deployed}). For Kev, Rev and the mask-only runs (Sec.~\ref{sec:inherited}), the shifts are a subset of the runs of Sections~\ref{sec:order-all} and~\ref{sec:leak}, which sent every ordering of every question.

\paperfigure{cyclic-shifts}{\captitle{Most decision models change some answers when their options are cyclically shifted, and Rev almost never does.} Share of the 600 Choice questions of the typed-decisions test split whose answer changed under the $K$ cyclic shifts of their options, with exact (Clopper-Pearson) 95\% intervals and the count in parentheses. The deployed models were sent the shifts directly. For the other models the shifts are taken from runs over all $K!$ orderings. The diamond marks the 28 questions on which \texttt{Jev~1.13.0} changed its answer between identical copies of the original request, and no other model changed any. Under the mask-only construction, a question's count includes changes carried in from questions packed before it in the trie. The two Rev rows are shown without the numerical fixes of Section~\ref{sec:results-numerics}, with which neither model changed any answer. The mask-only runs used the FP32 output stage (Sec.~\ref{sec:leak}). Appendix~\ref{sec:app-deployed} gives the numbers.}{fig:cyclic-shifts}

\paragraph{Order dependence is common among deployed decision models} Four of the five deployed models changed from about 10\% to 41\% of their answers (Figure~\ref{fig:cyclic-shifts}). The OpenAI Decision API changed the most, 247 of 600 (41.2\%, 95\% CI 37.2--45.2\%), and never changed an answer between identical copies of a request, so its changes come from the order alone. On its 4-option questions it also favored the option listed first. It answered 276 of 400 correctly when the correct option came first and 187 when it came last, while on its 200 questions with 5 options it showed no such preference (160 against 161). \texttt{OpenDecider-small} changed 153 answers (25.5\%), \texttt{Jev~1.13.0} 77 (12.8\%) and \texttt{pplx-decider-v1.3} 63 (10.5\%). \texttt{Jev~1.13.0} also changed 28 answers between identical copies of the same request, so part of its count is run-to-run variation rather than order. \texttt{gemini-decision-1} changed none, because its Decisions API sorts the option keys of a choice question before evaluation~\citep{google_decisions_api_2026}, so our reorderings never reached the model. A question with 4 options has 24 orderings and one with 5 options has 120, and the cyclic shifts cover only $K$ of them. Apart from \texttt{Jev~1.13.0}'s run-to-run changes, each count is therefore a lower bound on the number of questions that some ordering would change (Sec.~\ref{sec:order-all}).

\paragraph{On a hybrid architecture, isolating the recurrent state as well as attention makes the answers almost independent of option order} The joint-input models fall inside the range of the deployed models, with 111 changed answers for \texttt{Kev-4B} (18.5\%) and 123 for \texttt{Kev-27B} (20.5\%). With isolated GDN layers, \texttt{Rev-gen1-mini} changed no answer and \texttt{Rev-gen1-midi} changed 2 (0.3\%), both on questions whose two most probable options were nearly tied (Sec.~\ref{sec:order-all}). The same weights run under the mask-only construction changed 148 answers (\texttt{Rev-gen1-mini}, 24.7\%) and 108 (\texttt{Rev-gen1-midi}, 18.0\%), and \texttt{Rev-gen1-mini}'s base model, \texttt{Qwen3.5-4B}, changed 402 (67.0\%) when run the same way. Some of these changes could be carried in from questions packed earlier in the trie (Sec.~\ref{sec:leak}). To exclude them, we counted only the 400 Choice questions with no Choice question packed before them, and we dropped the shift by one, which also swaps the descriptions of the Noul questions packed first. On these questions \texttt{Rev-gen1-mini}'s weights changed 108 answers (27.0\%), \texttt{Rev-gen1-midi}'s 76 (19.0\%) and the base model 265 (66.3\%). Each share is higher than over all 600 questions under the remaining shifts (Table~\ref{tab:cyclic-other}), so changes carried in from other questions account for little of the totals. With one shift left out, these counts are also lower bounds.

The deployed models differ in size, architecture and training data, most of which is not public, so their rates cannot be traced to any one design choice. Sections~\ref{sec:order-all} and~\ref{sec:leak} therefore hold the architecture fixed, with Kev as the reference point for joint input. Rev's scores do not depend on option order in exact arithmetic (Proposition~\ref{prop:invariance}), and Section~\ref{sec:order-all} asks whether its answers stay unchanged in bf16 on a GPU. Section~\ref{sec:leak} uses the mask-only runs to measure how much of the invariance comes from isolating the GDN layers, and whether the order dependence enters through the convolution or the recurrence.

\subsection{Answer changes over every ordering of the options}
\label{sec:order-all}

For the joint-input models and Rev we sent every ordering of every question. This shows how often an answer changes over all orderings, which list position a model prefers, and whether reordering the options of one question changes the answers to other questions in the same request.

\paragraph{Models and hardware} Of the two size-matched pairs of Section~\ref{sec:models}, the 4B pair is the closer match, because the base models of both come from the same \texttt{Qwen3.5} release and share the block layout. Rev was trained on the training split of typed-decisions, so accuracies are comparable within a model family but not across the two families. Rev ran with the path-GDN executor it uses in training and evaluation (Sec.~\ref{sec:method}), under bf16 autocast on B200 GPUs. The joint-input models ran on H100 (4B) and H200 (27B) GPUs through Kev's own server code, with CUDA graphs and fused kernels. Before the first measured request, each of these server processes ran a warm-up pass that captures the CUDA graphs. Each joint-input model's answer to a Choice question is the option its server returns, which is the most probable option under its pointer head.

\paragraph{Requests} We used the full test split (Table~\ref{tab:split}). A case whose Choice questions have $K$ options was sent as $K!$ requests, 24 for 300 cases and 120 for the other 100. We enumerate the $K!$ orderings of each Choice question in a fixed order, with the original order first. Request $i$ lists each Choice question in the case in that question's ordering number $i \bmod K!$, so request 0 carries the original order. No case mixes Choice questions with 4 and 5 options, so every ordering of every Choice question is sent exactly once, which gives 33,600 distinct Choice presentations. Table~\ref{tab:protocol} lists what each comparison varies and what counts as a change. Score levels form an ordered scale, so Score questions were never reordered. Because their own input stays fixed, any change in their output comes from changes to other questions in the same request (reordered options or swapped Noul descriptions) or from run-to-run variation.

\begin{sidetable}{\captitle{What each comparison varies, and what counts as a changed answer.} Requests are numbered within a case, and request 0 carries the original order. Each model received the same 20,000 requests, 19,200 orderings and 800 repeats, and returned 100,000 predictions. The repeats measure how much a model's output varies when nothing changes. A Noul answer is \emph{true} when the model gives it a probability of at least 0.5.}{tab:protocol}
\setlength{\tabcolsep}{4pt}
\begin{tabularx}{\linewidth}{@{}P{19mm}P{24mm}YYP{25mm}@{}}
\toprule
Comparison & Questions & What varies & Requests compared & Counted as a change \\
\midrule
Choice, all orderings & 600 & Its options' order and, under the mask-only construction, the questions packed before it (other Choice questions reordered, Noul descriptions swapped in odd-numbered requests) & All $K!$ requests of the case & Answer not the same in all \\
\addlinespace[3pt]
Choice, own order & 400 with no Choice question packed before them & Its own options' order only & Even-numbered requests, half of each question's orderings & Answer not the same in all \\
\addlinespace[3pt]
Noul swap & 400 with a description of each answer & The order of the two descriptions, swapped in every odd-numbered request & Request 0 and request 1 & Answer differs \\
\addlinespace[3pt]
Score & 800, or in Table~\ref{tab:leak} the 698 packed after a Choice question & Nothing in the question. Other questions in the request change (Choice options reordered, Noul descriptions swapped in odd-numbered requests) & All requests of the case, or in Table~\ref{tab:leak} the even-numbered ones & Most probable level not the same in all \\
\addlinespace[3pt]
Repeats & 2 copies of request 0 in each of the 400 cases & Nothing & Each copy and request 0 & Any Choice or Noul answer differs \\
\bottomrule
\end{tabularx}
\end{sidetable}

\paragraph{Metrics} A Choice question \emph{changed} if its answer was not the same under all $K!$ orderings. We report the count over the 600 questions with an exact (Clopper-Pearson) 95\% interval. For each question we also take the fraction of its orderings whose answer differs from the answer at the original order, and report the mean of this fraction over questions. Accuracy over all orders is the mean over questions of each question's accuracy across its orderings.\footnote{We score accuracy against each question's single reference label. On the 35 questions whose reference labels are tied, this differs from the dataset's own scorer, which changes overall accuracy by at most 0.5 points.} To measure a preference for the first or last position, we computed for each question its accuracy over the orderings that list the correct option first minus its accuracy over those that list it last. We report the mean of this difference and an exact two-sided sign test over the questions where it is not zero.

\paperfigure{order-position}{\captitle{The joint-input models favor later positions, and the mask-only construction favors the first.} Position profiles on the 400 Choice questions with 4 options, over all 24 orderings of each. (a)~Accuracy when the correct option is listed in each position, minus the model's mean accuracy over the four positions. (b)~Share of answers that choose each position, against 25\% for a model with no position preference. \texttt{Rev-gen1-mini}, \texttt{Rev-gen1-midi} and \texttt{Qwen3.5-4B} without fine-tuning are shown with both GDN leaks (Sec.~\ref{sec:leak}), that is, run under the mask-only construction, which Rev does not use and its weights were not trained with. In these runs, position means the order in which the options were listed, which is also the order in which they were laid out. The grey band covers the isolated runs of the same three models in Section~\ref{sec:leak}, drawn at least 4\,pt wide. They stay within 0.1 points of their mean accuracy and between 24.9\% and 25.1\% of answers at every position. The Rev runs of Table~\ref{tab:order-perm}, without the numerical fixes, are nearly as flat. Their accuracy varies across positions by at most 0.5 points, and each position draws between 25.0\% and 25.1\% of answers. Figure~\ref{fig:leak-modes}b summarizes these profiles as accuracy with the correct option first minus last, over all 600 Choice questions.}{fig:order-position}

\begin{sidetable}{\captitle{Answer changes on the 600 Choice questions, over all $K!$ orderings of each question's options.} Rev is evaluated without the two numerical fixes of Section~\ref{sec:results-numerics}. The 95\% interval is exact. \emph{Orderings} is the mean share of a question's orderings whose answer differs from the original order. \emph{First $-$ last} is the mean over questions of accuracy with the correct option listed first minus accuracy with it listed last, in points. The sign test counts the questions on which that difference is positive or negative.}{tab:order-perm}
\setlength{\tabcolsep}{4pt}
\begin{tabularx}{\linewidth}{@{}Yrrrrrrr@{}}
\toprule
 & \multicolumn{3}{c}{Answer changed} & \multicolumn{2}{c}{Accuracy (\%)} & \multicolumn{2}{c}{Correct listed first vs.\ last} \\
\cmidrule(lr){2-4}\cmidrule(lr){5-6}\cmidrule(l){7-8}
Model & Questions & 95\% CI (\%) & Orderings & Original & All orders & First $-$ last & Sign test, $p$ \\
\midrule
\texttt{Kev-4B} & 163 (27.2\%) & 23.6--30.9 & 8.9\% & 64.5 & 65.1 & $-$4.8 & 26 / 79, $2\times10^{-7}$ \\
\texttt{Rev-gen1-mini} & 1 (0.2\%) & 0.004--0.9 & 0.007\% & 77.5 & 77.5 & 0.0 & 0 / 0, --- \\
\midrule
\texttt{Kev-27B} & 166 (27.7\%) & 24.1--31.4 & 11.0\% & 74.3 & 75.8 & $-$7.9 & 34 / 98, $2\times10^{-8}$ \\
\texttt{Rev-gen1-midi} & 3 (0.5\%) & 0.1--1.5 & 0.16\% & 78.0 & 78.0 & $-$0.3 & 0 / 2, 0.5 \\
\bottomrule
\end{tabularx}
\end{sidetable}

\paragraph{Over all orderings, joint input changes the answer on more than a quarter of the questions} \texttt{Kev-4B} changed its answer under some ordering on 163 of the 600 Choice questions (27.2\%), and \texttt{Kev-27B} on 166 (27.7\%), with overlapping intervals (Table~\ref{tab:order-perm}). On average, 8.9\% of a question's orderings gave a different answer from the original order for \texttt{Kev-4B}, and 11.0\% for \texttt{Kev-27B}. The cyclic shifts of Section~\ref{sec:order-deployed} found 111 of \texttt{Kev-4B}'s 163 questions and 123 of \texttt{Kev-27B}'s 166. Cyclic shifts thus found about 70\% of the questions that some ordering changes, and the nonzero rates of the deployed models would probably be higher over all orderings.

\paragraph{The joint-input models favor later positions} \texttt{Kev-4B} did better with the correct option listed last than first on 79 questions and worse on 26 ($p = 2\times10^{-7}$), and \texttt{Kev-27B} did better on 98 and worse on 34 ($p = 2\times10^{-8}$). With 4 options, both models were most accurate with the correct option last and chose the last position most often, \texttt{Kev-27B} more strongly than \texttt{Kev-4B} (Figure~\ref{fig:order-position}). With 5 options, \texttt{Kev-4B}'s accuracy rose from 64.6\% at the first position to 73.5\% at the fifth, while \texttt{Kev-27B}'s stayed between 80.0\% and 81.9\%. The direction is the opposite of the OpenAI Decision API, which favored the first position on its 4-option questions (Sec.~\ref{sec:order-deployed}).\footnote{State-space models have been reported to favor recent input~\citep{wang_understanding_2025}, and Mamba to recall both ends better than the middle~\citep{airlangga_emergence_2025}, although Transformers also favor evidence near the end of the context in \citet{behera_mixing_2026}. The direction we found is consistent with these reports, but two models on one dataset are not enough to attribute it to the hybrid architecture.} Under the mask-only construction, Rev's weights instead favored the option laid out first, the only option whose branch starts without the recurrent state of earlier siblings (Sec.~\ref{sec:leak}).

\paragraph{Rev changes only near-tied answers} \texttt{Rev-gen1-mini} changed 1 answer of 600 and \texttt{Rev-gen1-midi} 3. Each model's accuracy at the original order and over all orders agreed to one decimal place, and its accuracy by position of the correct option varied by at most 0.5 points. In every one of the four changed questions, the two most probable options at the original order were within 0.0054 in probability. Neither model shows a position preference. For every list position, the mean signed change in an option's raw score $z_{jk}$ relative to the original order was at most $3\times10^{-4}$, about 10 times smaller than the mean absolute change (0.002 to 0.004 across the two models). Reordering moves the scores slightly, but not consistently toward any position. Because Rev satisfies the premise of Proposition~\ref{prop:invariance} (Sec.~\ref{sec:method}), its scores would not change at all in exact arithmetic, and the changes come from bf16 rounding that depends on where each option's tokens sit in the flat sequence. For \texttt{Rev-gen1-midi}, a second source is a GPU kernel whose output varies between identical runs. Section~\ref{sec:results-numerics} traces both sources. With both fixed, neither Rev model changed any of the 600 answers (95\% CI 0--0.6\%).

\paragraph{Noul and Score questions} No model changed a Noul answer when the two descriptions were swapped (0 of 400 for each model, 95\% CI 0--0.9\%). For the joint-input models the swap never reaches the model, because their request handling always places the description of \emph{no} first (Sec.~\ref{sec:models}), and their probabilities were identical. This test therefore says nothing about how sensitive they are to the order of the two descriptions. For Rev the swap changes the order in which the two description paths are packed but not their tokens. The probability of \emph{true} moved by a mean of 0.0010 and at most 0.0074 for \texttt{Rev-gen1-mini}, and by a mean of 0.0006 and at most 0.0036 for \texttt{Rev-gen1-midi}.

The Score distributions of both Kev models were bit-identical across all requests of each case, as expected from models that score each question in its own sequence. \texttt{Rev-gen1-mini}'s varied on 2 of the 800 questions, with no change of answer. \texttt{Rev-gen1-midi}'s varied on 682 of 800, by at most 0.0095 in probability, and 2 answers changed, both with a gap of at most 0.0039 between the two most probable levels. This variation remained when the options were packed in a canonical order and disappeared only when the varying kernel was replaced (Sec.~\ref{sec:numerics-fixes}), so we attribute it to that kernel's run-to-run variation rather than to the reordering of other questions.

\paragraph{Repeats} In all four runs, no Choice or Noul answer differed between an identical copy of the original request and the original. The order effects of the joint-input models and of \texttt{Rev-gen1-mini} in Table~\ref{tab:order-perm} therefore do not come from run-to-run variation. \texttt{Rev-gen1-midi}'s probabilities did vary between identical requests, and its few changed answers come partly from that variation (Sec.~\ref{sec:results-numerics}).

\paragraph{Correcting a joint-input model after training} Averaging each option's probability over all $K!$ orderings of its question, computed from the stored probabilities of the runs above, left no answer of either joint-input model dependent on order. It needs $K!$ passes per question, 56 on average and up to 120. Averaging over the $K$ cyclic shifts of a starting ordering, at 4.3 passes, still left the answer dependent on that starting ordering for 67 questions with \texttt{Kev-4B} and 58 with \texttt{Kev-27B}. Dividing out a prior over list positions barely changed the number of order-dependent questions, from 163 to 155 for \texttt{Kev-4B} and from 166 to 171 for \texttt{Kev-27B} (App.~\ref{sec:app-debias}).

\subsection{How much the mask-only construction leaks through recurrent state}
\label{sec:leak}

Under the mask-only construction, the convolution and the recurrence of every GDN layer carry tokens of earlier siblings into a branch (Sec.~\ref{sec:hybrid}). We asked how much this changes the answers of Rev's weights and of their base model, and whether the change comes through the convolution or through the recurrence. To separate the two, we ran the GDN layers of Rev in four modes (the isolated mode and the mask-only construction are drawn in Figure~\ref{fig:mechanism}d and b), with attention, the dense layers and the readout unchanged:
(1) \emph{isolated}, in which the convolution and the recurrence run on each root-to-leaf path from a zero state, as in path-GDN (Sec.~\ref{sec:method-executors}).
(2) \emph{leaky convolution}, in which the convolution runs over the flat depth-first sequence, so the first tokens of a branch mix in the last tokens laid out before it, while the recurrence still runs on each path.
(3) \emph{leaky recurrence}, in which the convolution runs on each path, while the recurrence runs over the flat sequence, so each branch starts from the recurrent state left by everything laid out before it.
(4) \emph{both leaky}, in which both run over the flat sequence. This is the mask-only construction.
We checked the four modes on CPU against a reference assembled from the Hugging Face \texttt{Qwen3.5} modules on two small tries. Each mode matched its own reference to about $6\times10^{-8}$ and differed from the references of the other modes by $3.6\times10^{-4}$ to $1.6\times10^{-2}$.

Besides \texttt{Rev-gen1-mini} and \texttt{Rev-gen1-midi}, the runs included \texttt{Qwen3.5-4B}, the base model of \texttt{Rev-gen1-mini}, with Rev's input format and readout (Eqs.~\ref{eq:path}--\ref{eq:readout}) but no fine-tuning. Each model received the 20,000 requests of Section~\ref{sec:order-all} in every mode, under bf16 autocast on B200 GPUs. The options were laid out in the order each request lists them, because canonical packing would sort them and give every ordering the same layout. All runs used the FP32 output stage (Sec.~\ref{sec:method-numerics}), so an isolated run can vary across orderings only through the layout dependence of FlexAttention (Sec.~\ref{sec:numerics-layout}). The isolated runs of the two Rev models differed from the runs of Section~\ref{sec:order-all} by at most 0.0094 in probability. Appendix~\ref{sec:app-leak} describes the executor and how we checked it. No repeated request differed from its original in any run.\footnote{For \texttt{Qwen3.5-4B} with both leaks we report a rerun in a single process, because in the first run, whose requests were split into shards that ran in parallel processes, identical requests in different shards gave different outputs (App.~\ref{sec:app-leak}).} Rev's weights were trained with isolated GDN layers, so in the leaky modes they run under an execution they never saw in training. \texttt{Qwen3.5-4B} shows the effect of the construction before any decision fine-tuning. Whether a model trained under the mask-only construction would learn to compensate is a separate question (Sec.~\ref{sec:limitations}).

\paragraph{Own-order changes} In the leaky modes a question's scores depend on every question packed before it in the trie. Rev sorts the questions of a request by the length of their longest root-to-leaf path and by their number of options, rather than by their order in the request (Sec.~\ref{sec:method-trie}), so the questions of a case were packed in the same order in every request, with the Noul questions first in 397 of the 400 cases. Of the 600 Choice questions, 200 are packed after another Choice question whose options are also reordered, and their answers can change because of that question. We therefore also count \emph{own-order changes} on the other 400 Choice questions (Table~\ref{tab:protocol}), over the even-numbered requests, which leave the Noul descriptions unswapped. Everything packed before such a question is then identical across these requests, so any change of its answer comes from the order of its own options. The joint-input models were counted on the same questions and requests, and we compared each of the three models with each joint-input model by an exact McNemar test on the per-question indicator of a change.

\begin{sidetable}{\captitle{Answers of the three models under the four GDN modes, with the joint-input models for reference.} \emph{Changed}, \emph{Own order}, \emph{Score} and \emph{Noul} count changed answers as defined in the rows \emph{Choice, all orderings}, \emph{Choice, own order}, \emph{Score} and \emph{Noul swap} of Table~\ref{tab:protocol}. \emph{Changed} includes changes caused by other questions packed before a question. Accuracy is on Choice questions, at the original order and averaged over all orderings. \emph{First $-$ last} and the sign test are defined as in Table~\ref{tab:order-perm}, with first and last referring to the order in which the options were listed and laid out.}{tab:leak}
\setlength{\tabcolsep}{2pt}
\begin{tabular*}{\linewidth}{@{\extracolsep{\fill}}lrrrrrrrr@{}}
\toprule
 & \multicolumn{2}{c}{Choice changed} & \multicolumn{2}{c}{Accuracy (\%)} & \multicolumn{2}{c}{Correct first vs.\ last} & \multicolumn{2}{c}{Other types changed} \\
\cmidrule(lr){2-3}\cmidrule(lr){4-5}\cmidrule(lr){6-7}\cmidrule(l){8-9}
GDN mode & Changed & Own order & Original & All orders & First $-$ last & Sign test & Score & Noul \\
\midrule
\multicolumn{9}{@{}l}{\texttt{Rev-gen1-mini}} \\
\quad Isolated & 2 & 1 & 77.5 & 77.5 & 0.0 & 1 / 1 & 0 & 0 \\
\quad Leaky convolution & 25 & 17 & 76.8 & 76.8 & $-$0.3 & 9 / 13 & 2 & 33 \\
\quad Leaky recurrence & 283 & 186 & 69.3 & 72.2 & 8.8 & 175 / 45 & 15 & 27 \\
\quad Both leaky & 312 & 189 & 68.8 & 71.7 & 9.3 & 201 / 46 & 33 & 60 \\
\midrule
\multicolumn{9}{@{}l}{\texttt{Rev-gen1-midi}} \\
\quad Isolated & 1 & 1 & 78.0 & 78.0 & $-$0.1 & 0 / 1 & 0 & 1 \\
\quad Leaky convolution & 28 & 21 & 76.8 & 76.9 & $-$0.2 & 9 / 15 & 5 & 9 \\
\quad Leaky recurrence & 182 & 113 & 73.2 & 73.2 & 9.3 & 140 / 6 & 26 & 17 \\
\quad Both leaky & 201 & 126 & 71.0 & 72.3 & 11.0 & 166 / 11 & 19 & 27 \\
\midrule
\multicolumn{9}{@{}l}{\texttt{Qwen3.5-4B}, no fine-tuning} \\
\quad Isolated & 12 & 6 & 62.5 & 62.7 & $-$0.1 & 3 / 4 & 0 & 0 \\
\quad Leaky convolution & 159 & 103 & 61.5 & 59.7 & 4.6 & 91 / 44 & 36 & 2 \\
\quad Leaky recurrence & 482 & 337 & 53.5 & 51.2 & 21.8 & 310 / 106 & 127 & 1 \\
\quad Both leaky & 470 & 361 & 50.2 & 50.9 & 21.7 & 322 / 107 & 152 & 0 \\
\midrule
\texttt{Kev-4B} & 163 & 116 & 64.5 & 65.1 & $-$4.8 & 26 / 79 & 0 & 0 \\
\texttt{Kev-27B} & 166 & 129 & 74.3 & 75.8 & $-$7.9 & 34 / 98 & 0 & 0 \\
\bottomrule
\end{tabular*}
\end{sidetable}

\paragraph{Without isolated GDN layers, the trained models depend on option order as much as the joint-input models or more} With both leaks, \texttt{Rev-gen1-mini} changed its answer under some ordering on 312 of the 600 Choice questions and \texttt{Rev-gen1-midi} on 201, against 2 and 1 when isolated (Table~\ref{tab:leak}).\footnote{The isolated runs used the FP32 output stage with the listed layout, so their counts differ from the 1 and 3 changes of Section~\ref{sec:order-all}, which used neither fix.} Counting own-order changes only, \texttt{Rev-gen1-mini} changed 189 of 400 answers and \texttt{Rev-gen1-midi} 126, where \texttt{Kev-4B} changed 116 and \texttt{Kev-27B} 129 (Figure~\ref{fig:leak-modes}a). By exact McNemar tests (Table~\ref{tab:mcnemar}), \texttt{Rev-gen1-mini} changed more answers than either joint-input model, and \texttt{Rev-gen1-midi} did not differ measurably from either. \texttt{Qwen3.5-4B} changed 361 own-order answers with both leaks, against 6 when isolated, far more than either joint-input model. The leak is thus present in the base model of \texttt{Rev-gen1-mini} before any decision fine-tuning. We attribute its 6 isolated changes, like the trained models' 1 each, to the layout dependence of FlexAttention. The joint-input models are not a matched control. They list all options in one input and were trained on permuted option orders (Sec.~\ref{sec:models}), and they favored later positions, where the leaky modes favored the first. With both leaks, accuracy at the original order also fell, by 8.7 points for \texttt{Rev-gen1-mini} (77.5\% to 68.8\%), 7.0 for \texttt{Rev-gen1-midi} (78.0\% to 71.0\%) and 12.3 for \texttt{Qwen3.5-4B} (62.5\% to 50.2\%).

\begin{sidetable}{\captitle{With both leaks, \texttt{Rev-gen1-mini} and \texttt{Qwen3.5-4B} change more own-order answers than either joint-input model, and \texttt{Rev-gen1-midi} does not differ measurably.} Exact McNemar tests on the per-question indicator of an own-order change (Table~\ref{tab:protocol}), over the 400 Choice questions with no Choice question packed before them. \texttt{Kev-4B} changed 116 of these answers and \texttt{Kev-27B} 129. \emph{Only model} and \emph{only Kev} count the questions whose answer changed for one of the two and not the other, and $p$ is two-sided.}{tab:mcnemar}
\setlength{\tabcolsep}{4pt}
\begin{tabularx}{\linewidth}{@{}lYrrrrrrr@{}}
\toprule
 & & & \multicolumn{3}{c}{Against \texttt{Kev-4B}} & \multicolumn{3}{c}{Against \texttt{Kev-27B}} \\
\cmidrule(lr){4-6}\cmidrule(l){7-9}
Model & GDN mode & \shortstack[r]{Own\\order} & \shortstack[r]{Only\\model} & \shortstack[r]{Only\\Kev} & $p$ & \shortstack[r]{Only\\model} & \shortstack[r]{Only\\Kev} & $p$ \\
\midrule
\texttt{Rev-gen1-mini} & Both leaky & 189 & 119 & 46 & $1.2\times10^{-8}$ & 125 & 65 & $1.6\times10^{-5}$ \\
\texttt{Rev-gen1-midi} & Both leaky & 126 & 75 & 65 & $4.5\times10^{-1}$ & 69 & 72 & $8.7\times10^{-1}$ \\
\texttt{Qwen3.5-4B} & Both leaky & 361 & 248 & 3 & $1.5\times10^{-69}$ & 234 & 2 & $5.1\times10^{-67}$ \\
\texttt{Qwen3.5-4B} & Leaky convolution & 103 & 58 & 71 & $2.9\times10^{-1}$ & 68 & 94 & $4.9\times10^{-2}$ \\
\bottomrule
\end{tabularx}
\end{sidetable}

\paperfigure{leak-modes}{\captitle{Most of the order dependence enters through the GDN recurrence, and a leaky recurrence favors the first option.} Results for the four ways of running the GDN layers, on \texttt{Rev-gen1-mini}, \texttt{Rev-gen1-midi} and \texttt{Qwen3.5-4B} without fine-tuning. (a)~Own-order changes, that is, among the 400 Choice questions with no Choice question packed before them, those whose answer changed across the even-numbered requests. (b)~Accuracy with the correct option listed first minus accuracy with it listed last, averaged over the 600 Choice questions. The dashed line gives \texttt{Kev-27B} on the same measures, and the dotted line \texttt{Kev-4B}.}{fig:leak-modes}

\paragraph{The recurrence carries most of the leak} A leaky convolution alone changed 25 Choice answers for \texttt{Rev-gen1-mini} and 28 for \texttt{Rev-gen1-midi}. A leaky recurrence alone changed 283 and 182, about 91\% of the changes with both leaks (Table~\ref{tab:leak}). Counted on own order alone, it changed 186 answers of \texttt{Rev-gen1-mini} against 189 with both leaks, and 113 of \texttt{Rev-gen1-midi} against 126 (Figure~\ref{fig:leak-modes}a).\sidebox{Measured on the raw score $z_{jk}$ of Equation~\ref{eq:readout}, the mean absolute change against the isolated run of the same request was 0.22 for \texttt{Rev-gen1-mini} and 0.21 for \texttt{Rev-gen1-midi} with a leaky convolution, against 0.81 and 0.63 with both leaks.} In \texttt{Qwen3.5-4B} the leaky recurrence alone changed slightly more answers than both leaks together (482 against 470). Its leaky convolution changed 159 answers, against 25 in \texttt{Rev-gen1-mini}, and its 103 own-order changes did not differ measurably from \texttt{Kev-4B}'s, with a borderline difference from \texttt{Kev-27B}'s (Table~\ref{tab:mcnemar}). With one fine-tuned model per base model, these runs cannot tell whether fine-tuning reduced the convolution leak. This division of the leak between convolution and recurrence matches the mechanism of Section~\ref{sec:hybrid}, in which the convolution reads a sibling's tokens only at the start of a branch and the recurrence carries the siblings' state through the whole branch.

\paragraph{A leaky recurrence favors the option laid out first} All three models were more accurate with both leaks when the correct option was listed first than when it was listed last, the opposite of the joint-input models (Figure~\ref{fig:leak-modes}b). \texttt{Rev-gen1-mini} did better with the correct option first on 201 questions and worse on 46 ($p=2.7\times10^{-24}$), \texttt{Rev-gen1-midi} on 166 and 11 ($p=1.1\times10^{-36}$), and \texttt{Qwen3.5-4B} on 322 and 107 ($p=4.3\times10^{-26}$). On the 4-option questions, all three models were most accurate with the correct option first and chose the first position more often than any other, while in the isolated runs each position drew about 25\% of answers (Figure~\ref{fig:order-position}). \texttt{Qwen3.5-4B}'s accuracy was lowest with the correct option second and rose from there toward the last position. A leaky convolution alone gave no measurable preference in the trained models (sign test 9 / 13, $p=0.52$, and 9 / 15, $p=0.31$), but \texttt{Qwen3.5-4B} did prefer the first position with it (91 / 44, $p=6.4\times10^{-5}$).

The first option laid out is the only option of its question whose branch starts without any sibling state (Figure~\ref{fig:mechanism}b). On GPU, the first leaf of each request, which has only its ancestors before it in the flat sequence, received exactly its isolated score in every request of 8 of the 9 leaky runs.\sidebox{In the ninth, \texttt{Rev-gen1-mini} with a leaky convolution, one shard of the run used a different kernel variant, and the first leaf differed in 20 of its requests, by at most 0.0085 in $z$.} Later options start from a state that includes the siblings laid out before them, and their scores were pulled down relative to the first. In \texttt{Rev-gen1-mini} with a leaky recurrence, we regressed an option's leaky score on its isolated score, both centered on the mean of their question. The slope was 0.93 for the option laid out first and 0.80 to 0.83 for the options laid out second to fifth, so the scores of later options were also compressed toward the mean of their question. In \texttt{Rev-gen1-midi} with both leaks the slopes stayed near 1, and the scores of later options were instead shifted down by about 0.2 in $z$ relative to the first. A linear map per position, applied to the isolated scores, reproduced the decline in accuracy with position, while zero-mean noise of the same size gave a flat profile. In the trained models, with the questions packed earlier held fixed, the exact sequence of siblings laid out before an option explained all of the variation of its score across orderings. The set of those siblings, ignoring their order, explained 80--88\%, and their number alone explained 49--60\%.

\paragraph{The leak grows with what is packed before a question and reaches later questions in the request} Mean absolute change in $z$ against the isolated run, with both leaks, rose from 0.34 for the question packed first in a request to 1.13 for the question packed fifth in \texttt{Rev-gen1-mini}, from 0.31 to 0.84 in \texttt{Rev-gen1-midi}, and from 0.41 to 1.95 in \texttt{Qwen3.5-4B}. The rise was not monotonic, and in \texttt{Qwen3.5-4B} the question packed third had the largest mean change (2.03). Score questions are never reordered, yet under every leaky mode their probabilities varied across the requests of their case for 797 of the 800, against none when isolated. With both leaks and over the even-numbered requests, the most probable level changed for 33 of the 698 Score questions packed after a Choice question in \texttt{Rev-gen1-mini}, 19 in \texttt{Rev-gen1-midi} and 152 in \texttt{Qwen3.5-4B}. It changed for none of the 102 Score questions with no Choice question before them, in every mode and model. Under the mask-only construction, reordering the options of one question can therefore change the answers to other questions. No such change occurred for the joint-input models, which run each question in its own sequence, or for Rev with isolated GDN layers.

\paragraph{Noul swap} Swapping the two descriptions of a Noul question changed 60 of 400 answers for \texttt{Rev-gen1-mini} with both leaks and 27 for \texttt{Rev-gen1-midi}, against 0 and 1 when isolated. Noul questions were packed first in 397 of the 400 cases, so the changes come almost entirely from swapped descriptions, either the question's own or those of a Noul question packed before it, rather than from the reordered Choice options. \texttt{Qwen3.5-4B}'s probability of \emph{true} moved by a mean of 0.044, but no answer crossed 0.5.

Isolating only the convolution, as in the leaky-recurrence rows of Table~\ref{tab:leak}, left about 91\% of the changed answers in place. An executor for such a hybrid model therefore has to isolate the recurrent state as well, as both of Rev's executors do.

%% file: sections/results-numerics.tex
\section{Exactness in Floating Point}
\label{sec:results-numerics}

Over all $K!$ orderings, Rev without the numerical fixes changed 1 of 600 Choice answers for \texttt{Rev-gen1-mini} and 3 for \texttt{Rev-gen1-midi} (Sec.~\ref{sec:results-order}). Each changed question had a margin of at most 0.0054 between its two most probable options at the original order. In exact arithmetic, reordering the options only permutes their probabilities, so these changes come from floating-point rounding. We asked which operations made Rev's output depend on the order of the options or vary between identical runs, and whether removing them made the output bit-identical. Here ``bit-identical'' means that the serialized probabilities are equal.

All runs in this section used the path-GDN executor under bf16 autocast on NVIDIA B200 GPUs. Runs without the fixes used neither canonical packing nor the FP32 output stage of Section~\ref{sec:method-numerics}. The full runs sent each model the 20,000 requests of Section~\ref{sec:results-order}, which cover every ordering of the 2,000 questions in the typed-decisions test split and send each case's original request 3 times. Their requests were split into shards, which ran in parallel in several processes, each process with its own B200. The traces in Sections~\ref{sec:numerics-trace}--\ref{sec:numerics-kernel}, which compare two forward passes operation by operation, use single cases from the same split.

\subsection{Locating the first difference}
\label{sec:numerics-trace}

To find where two forward passes first diverge, whether two option orders of one request or two identical passes, we registered a hook on every operation of the pass that records a digest of its output.\footnote{Storing every tensor would take too much memory. The digest is the sum of the tensor's elements, each multiplied by a fixed random 63-bit weight, and we treat two outputs as equal when their digests are equal.} The hooked operations are the norms, the projections, the convolution and recurrence of each GDN layer, the queries, keys and values after rotary embedding, the FlexAttention output, the feed-forward networks and the readout of Equation~\ref{eq:readout}. Before comparison, the rows of each tensor are re-sorted by the token sequence that runs from the trie's root to each token. The same token can then be matched across two flat sequences even when it sits at a different offset in each. The source of a difference is the first operation whose output differs while every earlier output matches.

\subsection{Source 1: where options sit in the flat sequence}
\label{sec:numerics-layout}

In the full run without the fixes, \texttt{Rev-gen1-mini}'s repeats were bit-identical in 399 of 400 cases. In the remaining case, the first copy of the original request differed from its two repeats by up to 0.0023, and we did not establish why. \texttt{Rev-gen1-mini}'s probabilities did move slightly when the options were reordered. Within one process, an option's logit was bit-identical across all requests in which its path occupied the same positions of the flat sequence (3,404 of 3,404 such groups of requests), and it almost always differed when the positions differed. Within a process, then, reordering affected \texttt{Rev-gen1-mini}'s logits through where each option's tokens were placed, and we found no other route.

We traced the case that contains \texttt{Rev-gen1-mini}'s one changed answer, comparing its original order with the ordering that changes the answer and with one other ordering. In both comparisons every operation of layers 1 to 3 gave bit-identical outputs. These are GDN layers, and the comparison covers their projections, convolution, recurrence and feed-forward networks. The first output that differed was the FlexAttention output of layer 4, the first full-attention layer. Its query, key and value inputs were bit-identical. Only its block mask differed, and the block mask depends on the packed layout by construction. Every later operation then differed. The changed tokens were all on the paths of the moved options, 107 tokens for the ordering that changes the answer and 48 for the other, out of 560. The tokens of the shared state and the instructions did not change. The largest difference at the FlexAttention output was 0.0078, and the question's probabilities moved by up to 0.0046, enough to flip its answer from one option to another.

FlexAttention reduces over 128-token blocks of keys in the flat sequence. We think that moving an option changes which blocks its keys fall in, and with it the order in which its attention sums are accumulated. The trace locates the operation but does not measure this mechanism directly.

Canonical packing (Sec.~\ref{sec:method-numerics}) sorts the options of each Choice and Noul question by key before packing, so where an option's tokens sit in the flat sequence no longer depends on the order in which the options are listed. In the test split, the options of every Choice and Noul question are already listed in key order in the original request, so canonical packing leaves the original order unchanged. With canonical packing, all 26 requests of the traced case were bit-identical. Over the full run of 20,000 requests, \texttt{Rev-gen1-mini} changed none of the 600 Choice answers, and 1,995 of 2,000 questions received one probability distribution. The remaining 5 questions all belong to one case. In 13 of that case's 122 requests, all run in the same process, their probabilities differed from those in the other 109 requests by at most 0.004, and no answer changed.

\subsection{Source 2: run-to-run variation in a recurrent kernel}
\label{sec:numerics-kernel}

\texttt{Rev-gen1-midi} also varied between identical requests. In the full run without the fixes, the original request and its first unchanged repeat differed in some probability on 485 of 2,000 questions, and 2 Score answers changed although Score questions are never reordered. We repeated identical forward passes on two original-order requests. With FLA's Triton output stage, the probabilities differed from those of the first pass in 10 of 45 later passes on one request, pooled over three trace runs, and in 3 of 11 on the other. In each of these 13 passes the first operation that differed was the gated-delta-rule recurrence of a single GDN layer. The layer varied from pass to pass.\footnote{In all, 12 distinct layers between layer 7 and layer 62 were the first to differ, and layer 37 was the first in two passes.} The convolution before the recurrence always matched.

One of the three trace runs on the first request, 19 passes long, also recorded the output of each stage of FLA's chunked gated delta rule (Sec.~\ref{sec:method-numerics}). In 7 of them some stage differed, and in each case the first stage to differ was the output stage, while all of its inputs matched. In 6 of these 7 passes nothing downstream changed, so the differing elements were probably padded positions that are later discarded. In the seventh the difference reached real tokens and the probabilities.

We then swapped in the FP32 output stage of Section~\ref{sec:method-numerics}. It applies the kernel's casts and accumulates in FP32, as the kernel does, but sums in a different order. On the request whose passes differed 10 times in 45 with the Triton kernel, none of 29 repeated passes differed with the replacement. A variant of the replacement left autocast on, so its products ran in bf16. With canonical packing this variant also gave bit-identical outputs over all 20,000 requests, for both \texttt{Rev-gen1-mini} and \texttt{Rev-gen1-midi}.

\subsection{Both fixes over all orderings}
\label{sec:numerics-fixes}

\begin{sidetable}{\captitle{Distinct outputs per question without the fixes and with each fix, over all 20,000 requests.} All 2,000 questions of the typed-decisions test split. \emph{More than one distribution} counts questions whose probabilities were not bit-identical across all requests of their case, after mapping answers back to the request's keys. \emph{Choice changed} counts Choice questions whose answer changed under some ordering. \emph{Noul swap} is the largest change in $P(\text{true})$ between the original request and the first request that swaps the two descriptions. \emph{Score varying} counts Score questions, which are never reordered, whose distribution was not bit-identical across the requests of their case. For \texttt{Rev-gen1-mini} without the fixes, both varying Score questions belong to the one case whose original-order copies differed. Canonical packing keeps the Triton output stage, and \emph{both fixes} adds the FP32 output stage. The Choice column is out of 600 questions, the Noul column covers the 400 Noul questions that have two descriptions, and the Score column is out of 800. \texttt{Rev-gen1-mini} ran in 4 processes and \texttt{Rev-gen1-midi} in 8, each process on its own B200. $^\dagger$The FP32 output stage without canonical packing comes from the isolated-mode run of Section~\ref{sec:leak}, a separate run in 3 processes that laid the options out in listed order.}{tab:numerics-fixes}
\begin{tabularx}{\linewidth}{@{}Yrrrr@{}}
\toprule
 & More than one & Choice & Noul swap, & Score \\
Model and fixes & distribution & changed & max $|\Delta P(\text{true})|$ & varying \\
\midrule
\texttt{Rev-gen1-mini}, no fix & 1,000 & 1 & 0.0074 & 2 \\
\texttt{Rev-gen1-mini}, canonical packing & 5 & 0 & 0.0029 & 2 \\
\texttt{Rev-gen1-mini}, both fixes & \good{0} & \good{0} & \good{0} & \good{0} \\
\addlinespace
\texttt{Rev-gen1-midi}, no fix & 1,849 & 3 & 0.0036 & 682 \\
\texttt{Rev-gen1-midi}, canonical packing & 1,746 & 1 & 0.0025 & 698 \\
\texttt{Rev-gen1-midi}, FP32 output stage only$^\dagger$ & 999 & 1 & 0.0056 & 0 \\
\texttt{Rev-gen1-midi}, both fixes & \good{0} & \good{0} & \good{0} & \good{0} \\
\bottomrule
\end{tabularx}
\end{sidetable}

With canonical packing and the FP32 output stage together, \texttt{Rev-gen1-mini} and \texttt{Rev-gen1-midi} each gave exactly one probability distribution per question, for all 2,000 questions across the 20,000 requests, which include every ordering, Noul swap and repeat (Table~\ref{tab:numerics-fixes}). On \texttt{Rev-gen1-mini}, canonical packing alone left only the 5 questions of one case, in 13 requests that ran in one process. On \texttt{Rev-gen1-midi} neither change sufficed alone. Canonical packing alone left 1,746 questions with more than one distribution. With the FP32 output stage alone, in the isolated mode of Section~\ref{sec:leak} with the options laid out in listed order, the repeats were bit-identical, but 999 questions still received more than one distribution, so the layout adds variation on this model as well.

\subsection{Canonical packing alone on \texttt{Rev-gen1-midi}}
\label{sec:numerics-midi-canonical}

Under canonical packing with FLA's Triton output stage, \texttt{Rev-gen1-midi} still gave more than one distribution on 1,746 of 2,000 questions, and we asked whether any of this variation still depended on the order of the options or whether all of it was kernel noise. Only the original order was sent more than once, so the copies of the original measure the kernel's variation alone. If order still mattered, other orderings would deviate from a case's most common output more often than those copies do. For each case we took the most common output and measured how far each request deviated from it. The deviation was nonzero for about 22\% of requests in both groups, and larger deviations were no more common at other orderings (Table~\ref{tab:repeat-reorder}). The rate did not differ measurably between requests that swapped the two Noul descriptions and requests that did not, and it did not vary with the number of options, the index of the ordering or the process. Across the 8 processes it ranged from 20\% to 24\%.

\begin{sidetable}{\captitle{Under canonical packing, reordered requests of \texttt{Rev-gen1-midi} varied about as often as repeated copies of the original.} The upper rows are from the run with canonical packing and the Triton output stage. They give the share of requests whose largest absolute difference from their case's most common output, over all of the request's probabilities, is nonzero or exceeds each threshold. The $p$-value is a two-sided Fisher's exact test of the two nonzero rates. The lower rows give the share of question pairs on which a request's probabilities differ from those of the first copy of the original. For original-order copies the second copy is compared with the first, over the 2,000 questions. Other orderings contribute 94,000 question pairs.}{tab:repeat-reorder}
\begin{tabularx}{\linewidth}{@{}Yrr@{}}
\toprule
 & Original-order copies & Other orderings \\
\midrule
\multicolumn{3}{@{}l}{Deviation from the case's most common output, canonical packing (share of requests)} \\
\quad Nonzero ($p = 0.89$) & 21.8\% (261 / 1,200) & 21.6\% (4,058 / 18,800) \\
\quad Above $10^{-3}$ & 10.6\% & 9.2\% \\
\quad Above $3 \times 10^{-3}$ & 0.6\% & 0.4\% \\
\addlinespace
\multicolumn{3}{@{}l}{Differs from the first copy of the original (share of question pairs)} \\
\quad No fix & 24.3\% (485 / 2,000) & 57.1\% (53,711 / 94,000) \\
\quad Canonical packing & 26.6\% (532 / 2,000) & 27.4\% (25,751 / 94,000) \\
\bottomrule
\end{tabularx}
\end{sidetable}

Comparing each request with the first copy of the original shows the gap between reordered and repeated requests closing under canonical packing. In the run without the fixes, reordered requests differed from that copy on more than twice as many question pairs as the second copy did, and with canonical packing the two rates were about equal (Table~\ref{tab:repeat-reorder}).

One Choice answer changed in the run with canonical packing, on a near-tie. All three original-order copies of the question chose one option over the other by 0.3316 to 0.3311, as did 22 of its 23 other orderings. One ordering chose the other option, which is the gold label, by 0.3320 to 0.3314. This is a shift of about $10^{-3}$, typical of the kernel's variation. The same question was also one of the 3 answers that changed in the run without the fixes. Three Score answers, never reordered, also changed across the requests of their case. The largest deviation from a case's most common output, 0.017, was on a Noul question at one ordering, against at most 0.0076 between identical copies. Original-order copies made up only 1,200 of the 20,000 requests, against 18,800 at other orderings, so their largest deviation is expected to be smaller even if both groups vary in the same way. Only 2 requests at other orderings deviated by more than 0.01. The orderings behind the largest deviation and the changed answer were not repeated, so we cannot say whether they would give the same output again. Since adding the FP32 output stage to the same packing removed all of this variation (Table~\ref{tab:numerics-fixes}), the variation that remained in this run came from the Triton kernel.

\subsection{How far the fixes move Rev's outputs}
\label{sec:numerics-shift}

Rev with both fixes computes a slightly different function from Rev without them. At the original order, which canonical packing leaves unchanged, the probabilities with both fixes differed from those without the fixes by less than 0.01, and the answer changed on 5 of 2,000 questions for \texttt{Rev-gen1-mini} and on 1 for \texttt{Rev-gen1-midi} (Table~\ref{tab:numerics-shift}). No count of correct answers moved by more than 2, and Choice accuracy did not change.

\begin{sidetable}{\captitle{The fixes changed few answers and moved no count of correct answers by more than 2.} Counts of correct answers at the original order, without the fixes and with both. Noul counts all 600 Noul questions here, against the 400 with two descriptions in Table~\ref{tab:numerics-fixes}. \emph{Answers changed} counts the questions, of 2,000, whose answer at the original order differs with both fixes. The last two columns give the largest change of any probability at the original order, with both fixes and with the bf16 variant of the FP32 output stage, which leaves autocast on, in its place.}{tab:numerics-shift}
\setlength{\tabcolsep}{4pt}
\begin{tabularx}{\linewidth}{@{}Yrrrlrr@{}}
\toprule
 & \multicolumn{3}{c}{Correct answers} & & \multicolumn{2}{c}{Largest $|\Delta P|$} \\
\cmidrule(lr){2-4}\cmidrule(l){6-7}
Model & Choice /600 & Noul /600 & Score /800 & Answers changed /2,000 & Both fixes & bf16 variant \\
\midrule
\texttt{Rev-gen1-mini} & 465 $\to$ 465 & 503 $\to$ 504 & 585 $\to$ 583 & 5 (1 Noul, 4 Score) & 0.0089 & 0.0077 \\
\texttt{Rev-gen1-midi} & 468 $\to$ 468 & 527 $\to$ 527 & 603 $\to$ 604 & 1 (Score) & 0.0073 & 0.0063 \\
\bottomrule
\end{tabularx}
\end{sidetable}

The bf16 variant of the replacement stage moved the probabilities by about as much (Table~\ref{tab:numerics-shift}). The shift therefore comes mainly from the change in summation order, as far as these two variants show, and computing the stage's matrix products in FP32 rather than bf16 added little to it. These magnitudes suggest that, in bf16, a one-unit change in the last place of an intermediate result can grow to about 0.008 in the output probabilities. The layout and run-to-run differences that the two fixes remove are of the same size. Canonical packing alone reproduced the \texttt{Rev-gen1-mini} outputs without the fixes bit for bit at the original order. For \texttt{Rev-gen1-midi} it did not, because the Triton kernel varied between the two runs, and 474 of 2,000 questions differed by up to 0.0076 with no change of answer.

\paragraph{Scope}
We have not established why 13 requests of one case, all in one shard, gave different outputs in the \texttt{Rev-gen1-mini} run with canonical packing alone, nor what causes the Triton kernel's variation (Sec.~\ref{sec:method-numerics}). The layout trace covers a single case of \texttt{Rev-gen1-mini}, and the block-accumulation mechanism is an inference from it. Bit-identical outputs under every ordering are an observation on one test split, on B200 GPUs and one software stack (Sec.~\ref{sec:limitations}).

%% file: sections/results-efficiency.tex
\section{Compute Cost of Isolating Options}
\label{sec:efficiency}

Giving every option its own input isolates the options as well as the trie does, so it is natural to ask what the trie saves against that simpler design. We answer the question first in floating-point operations (FLOPs) of the forward pass, counted analytically. That count does not depend on the GPU or on the kernels that run on it, both of which change from year to year. A timing sweep on one GPU with one software stack then shows how much of the arithmetic saving becomes device time today. Both measurements use \texttt{Rev-gen1-mini}.

The trie of Section~\ref{sec:method}, with path-GDN, is compared with two other layouts that also give every option the computation of its own input. With \emph{separate inputs}, each root-to-leaf path runs as its own input, so every option repeats the state and its question's instructions. With \emph{one trie per question}, each question gets its own trie, which shares the state among the options of a question but processes it once for every question. For the level-by-level executor of Section~\ref{sec:method-executors}, which forks the GDN state at branch points, we report only a lower bound on its FLOPs. We did not time it.

\subsection{Forward FLOPs}
\label{sec:efficiency-flops}

We counted FLOPs by layer type from the model's dimensions on the 400 cases of the typed-decisions test split, each sent once in its original order. Their 2,000 questions have 7,100 options. Separate inputs therefore run 7,100 paths, which hold 2,185,188 tokens in all, while the tries of the 400 requests hold 275,646 tokens (\emph{Measurement details} at the end of this section lists what the count includes and how we checked it).

Separate inputs needed 15.84 PFLOP and the trie 2.17 PFLOP, 7.29 times fewer (Table~\ref{tab:flops}). One trie per question needed 2.45 times the trie's FLOPs, because it processes the state of each case once for each of the case's 5 questions. Almost all of the saving comes from the dense layers of all 32 blocks. They account for 98.5\% of the FLOPs of separate inputs, and the trie runs them once per trie token. Path-GDN gives part of the saving back. It runs the GDN convolution and recurrence once per path position, as often as separate inputs do, and this work is 9.0\% of the trie's FLOPs. Path-GDN also pads each path to the longest in its group, with groups formed by length rounded up to a power of two. With one trie per request, as Rev's inference code groups paths, this padding added 3.1\% to the GDN positions on the test split and 0.28\% to the FLOPs.\sidebox{In training, by comparison, there were 37\% more GDN positions than path tokens (Sec.~\ref{sec:method-executors}).} A forking executor would run the convolution and recurrence once per trie token, plus a replay of up to 63 tokens at each branch point. Counted without the replay, forking needs 2.00 PFLOP, a lower bound for any forking executor. On this workload path-GDN as run, with its padding, therefore costs at most 9\% more FLOPs than forking would, or 14\% with the recurrence counted in its chunked form (the form FLA's kernel computes).

\begin{sidetable}{\captitle{Forward FLOPs of \texttt{Rev-gen1-mini} on the 400 cases of the typed-decisions test split, by layout and component.} FLOPs in PFLOP. Dense layers are the projections and feed-forward networks of all 32 blocks. GDN positions are the positions at which the convolution and the recurrence run, without the padding of path-GDN. The forking column runs the GDN layers once per trie token and leaves out the replay at branch points, so it is a lower bound for any executor that forks the GDN state. Totals include the readout, which is the same for every layout.}{tab:flops}
\begin{tabularx}{\linewidth}{@{}Yrrrr@{}}
\toprule
 & \shortstack[r]{Separate\\inputs} & \shortstack[r]{One trie per\\question} & \shortstack[r]{Trie,\\path-GDN} & \shortstack[r]{Trie, forking\\(lower bound)} \\
\midrule
Tokens through dense layers (thousands) & 2,185 & 716 & 276 & 276 \\
GDN positions (thousands) & 2,185 & 2,185 & 2,185 & 276 \\
\midrule
Dense layers & 15.60 & 5.11 & 1.97 & 1.97 \\
Attention scores and values & 0.049 & 0.018 & 0.009 & 0.009 \\
GDN convolution and recurrence & 0.196 & 0.196 & 0.196 & 0.025 \\
Total & 15.84 & 5.33 & 2.17 & 2.00 \\
\midrule
Ratio to the trie with path-GDN & 7.29 & 2.45 & 1.00 & 0.92 \\
\bottomrule
\end{tabularx}
\end{sidetable}

Because the trie and separate inputs do the same GDN work, separate inputs need more FLOPs whenever two paths share a token, which holds for every question with at least two options. Under this count, separate inputs never cost fewer FLOPs than the trie. How large the saving is depends on how much of each path is shared. Figure~\ref{fig:efficiency} shows the FLOP ratio for synthetic requests with $K$ options of 21 tokens, the median length of the real Choice options, under states of $N$ tokens. With a state of 32 tokens the ratio reaches 4.8 at $K=128$. With 4,096 tokens it rises from 1.97 at $K=2$ to 40.3 at $K=128$. The per-path GDN work also bounds the ratio, since a token costs 7.14 GFLOP in the dense layers but 90 MFLOP in the GDN convolution and recurrence. Separate inputs therefore need at most about 81 times the FLOPs of the trie, even when a shared prefix makes up nearly all of every path, as long as attention over that prefix costs little. Because the trie also computes that attention only once, the limit rises slowly with the length of the prefix, by about 0.7 per 1,000 tokens, to about 84 at the sweep's 4,096-token state. Forking has no such bound. In the largest sweep cell it could raise the ratio from 40.3 to at most 76.9.

\paperfigure[.6]{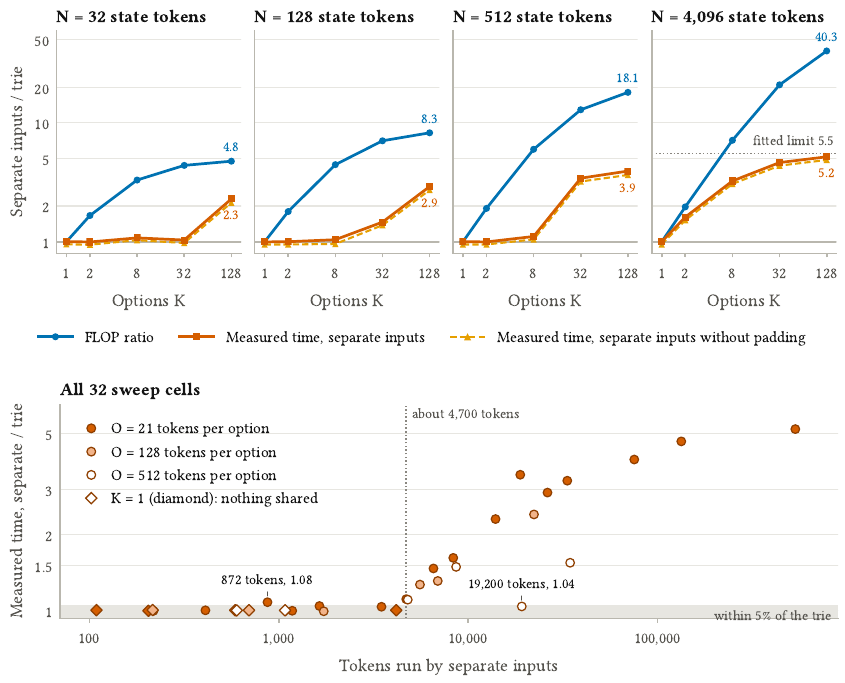}{\captitle{The trie needs far fewer FLOPs than separate inputs, and on one B200 part of that saving becomes device time.} Top row: ratio of separate inputs to the trie with path-GDN, on a log scale, for synthetic requests with a state of $N$ tokens and $K$ options of 21 tokens. Requests with $K=128$ hold two Choice questions of 64 options. The FLOP ratio is counted analytically. The measured ratios are of median device time over 5 passes of \texttt{Rev-gen1-mini}, with separate inputs at the limit on tokens per call that was fastest for them. The trie's calls were the same under every limit. The dashed line gives separate inputs without padding, a speed reference whose outputs are not reproducible. A ratio of 1 means no saving. The dotted line in the rightmost panel is the limit of 5.5 that the fitted cost model predicts when the state dominates every path. Bottom: the measured ratio of all 32 sweep cells, with options of $O=21$, 128 or 512 tokens, against the tokens that separate inputs ran, both on log scales. In the shaded band separate inputs came within 5\% of the trie's device time. Diamonds mark cells with a single option, where nothing is shared. The two cells above about 130,000 tokens ran separate inputs as 3 and 9 calls, and every other cell as one call.}{fig:efficiency}

\subsection{Device time on one B200}
\label{sec:efficiency-time}

We timed the three layouts on one NVIDIA B200 with one software stack.\sidebox{CUDA 12.9, PyTorch 2.11.0, Triton 3.6.0 and \texttt{fla-core} 0.5.2.} The timing adds a fourth layout, \emph{separate inputs without padding}, which places the paths end to end in one array with sequence boundaries instead of padding them, to show how fast separate inputs could run. Its outputs varied between identical runs (see \emph{Measurement details}), so we use it only as a speed reference. Device time was measured with CUDA events and excludes the time the host spends planning a call, which we timed separately. All times are medians of 5 passes after 2 warm-up passes, and we report them mostly as ratios to the trie.

\begin{sidetable}{\captitle{Device time, throughput and memory of \texttt{Rev-gen1-mini} on one B200, by layout.} The 400 cases of the typed-decisions test split. Single-request times are medians over the requests of each request's median over 5 passes, with every request in one call. End-to-end time also includes the host's planning of the call, the copies to and from the device, and the result transfer. The batched rows pack all 400 requests into calls of up to 65,536 tokens, the fastest limit for every layout. Peak memory is from the batched run and includes the 15.7\,GiB the loaded model occupies. Sent one at a time, the layouts peaked between 18.4 and 18.9\,GiB. Separate inputs without padding is a speed reference, whose outputs varied between identical runs.}{tab:timing}
\begin{tabularx}{\linewidth}{@{}Yrrrr@{}}
\toprule
 & \shortstack[r]{Separate\\inputs} & \shortstack[r]{One trie per\\question} & \shortstack[r]{Trie,\\path-GDN} & \shortstack[r]{Separate inputs,\\no padding} \\
\midrule
Single request, device time (ms) & 96.5 & 75.8 & 75.6 & 90.0 \\
Single request, end-to-end time (ms) & 106.3 & 80.7 & 79.0 & 91.3 \\
\midrule
Batched, requests per second of device time & 11.8 & 25.0 & 37.7 & 13.0 \\
Batched, achieved TFLOP/s & 469 & 333 & 205 & 516 \\
Batched, peak memory (GiB) & 30.1 & 30.4 & 30.2 & 28.7 \\
\bottomrule
\end{tabularx}
\end{sidetable}

\paragraph{One request at a time} Sent one at a time, a request took about 76\,ms of device time with the trie and about 97\,ms with separate inputs (Table~\ref{tab:timing}). For a single request, a 7.3-fold saving in FLOPs gave a 1.35-fold saving in end-to-end time. For calls of this size, device time hardly depended on what the call held. In the sweep, a call with a single option took 72 to 80\,ms whether it held 109 or 4,173 tokens. We attribute this floor to the device waiting for the host to launch the kernels of 32 layers, although we did not profile the launches.

\paragraph{Batched requests} We also packed all 400 requests into calls of up to 65,536 tokens, the fastest limit for every layout (Table~\ref{tab:timing}). Against separate inputs, the trie removed 86\% of the FLOPs and 69\% of the device time, a 3.18-fold speedup. Against one trie per question it was 1.51 times as fast, with 2.45 times fewer FLOPs. Host time was 9\% of end-to-end time for both the trie and separate inputs, so the end-to-end ratio was nearly the same, 3.19.

The trie did less arithmetic but ran it at a lower rate, 205\,TFLOP/s in the batched run against 469\,TFLOP/s for separate inputs. To see why, we fitted the device time of the 34 sweep runs that took longer than 150\,ms as a cost per call, per token through the dense layers and per GDN path position. The fit is 7.8\,ms per call plus 13.0\,\textmu s per dense token plus 2.88\,\textmu s per GDN position, with a median error of 1.8\% and a maximum of 16\%. It implies that the dense layers ran at about 550\,TFLOP/s and the GDN convolution and recurrence at about 31\,TFLOP/s, so the convolution and recurrence took 17.6 times more time per FLOP. The trie saves dense work, which runs fast, and keeps all of the GDN work, which runs slowly. When a long state dominates every path, the fit therefore predicts that the device-time ratio approaches $(13.0+2.88)/2.88\approx 5.5$, whatever the FLOP ratio. The largest sweep cell measured 5.19 against a FLOP ratio of 40.3. There the trie reached only 61\,TFLOP/s, and the GDN convolution and recurrence made up 48\% of its FLOPs. The limit of 5.5 is extrapolated from the fit and holds only for the GDN kernels of this software stack. A faster recurrence kernel would raise it, and so would forking, which removes the per-path GDN work.

\paragraph{Crossover} Unlike the FLOP count, device time shows a crossover. On this stack the trie saved little or no device time on small single requests, and the saving appeared once requests were long (Figure~\ref{fig:efficiency}, bottom) or batched (Table~\ref{tab:timing}). Separate inputs came within 5\% of the trie's device time in 15 of the 32 sweep cells. Eight of these have a single option, so nothing is shared, and in 6 others separate inputs ran as one call of at most 3,488 tokens and stayed at the per-call floor. The remaining cell shares little, with 32 options of 512 tokens under a 32-token state (FLOP ratio 1.16, measured 1.04 with separate inputs in one call of 19,200 tokens). Every other cell whose separate inputs held more than about 4,700 tokens measured at least 1.10, and of the smaller cells only the one of 872 tokens (8 options under a 32-token state) exceeded 1.05, measuring 1.08 because the trie ran about 6\,ms below the usual floor there.\footnote{Kernel launches also matter for forking, which in training issued 18 times as many as path-GDN (Table~\ref{tab:executors}).}

\paragraph{Memory} The layouts used about the same memory, with batched peaks of 30.1 to 30.4\,GiB for the three layouts (Table~\ref{tab:timing}). In every sweep cell the trie's peak was at most that of separate inputs, to within 0.001\,GiB.

\paragraph{Measurement details} The FLOP count takes 2 FLOPs per multiply-add. It counts every weight matrix, the attention scores and weighted values over the keys each query may see, the depthwise GDN convolution, the GDN recurrence in its recurrent form (7 $d_k d_v$ per value head and token) and the readout. It leaves out norms, activations, gates, rotary embeddings, the embedding lookup and the softmax. The chunked form that FLA's kernel computes costs more per position and gives a ratio of 6.98 instead of 7.29 on the real workload. The dense count equals the count of PyTorch's FLOP counter on a small model with the same architecture, and the token and key counts of the trie equal a brute-force count over Rev's own trie. The padded count in the text groups paths as Rev's inference code does, one trie per request. In the batched run, where several requests share a call, the trie ran 2,485,536 GDN positions and separate inputs, which pass through the same path-GDN code, 2,511,746. With these counts the FLOP ratio is 7.22.

Each pass ran the layouts in rotated order, with Python's garbage collector off. No graph was compiled during the timed passes. Host time covers building the tries, the GDN plans and the index tensors, and pinning them. Device time runs from the queued host-to-device copies to the readout, so in launch-bound calls it includes the device's wait for kernel launches. Tokenization and model loading were not timed. In the cells where separate inputs tied with the trie, host time was at most 34\,ms. Calls were packed up to 16,384, 65,536 or 131,072 tokens, with whole requests as the unit for the trie, questions for one trie per question and paths for separate inputs, and each layout is reported at its fastest limit. In the batched run the limit changed throughput by at most 4\%. Single requests used 16,384 tokens, and every request fit in one call. In the sweep the trie used the grouping of Rev's inference code at 16,384 trie tokens, a soft limit that two tries, of 16,472 and 16,952 tokens, exceeded. Each sweep request holds a 39-token template head, a state of $N$ random tokens, a 17-token Choice question and $K$ options of $O$ tokens, with questions of at most 64 options. The 32 cells cover $N \in \{32, 128, 512, 4096\}$ and $K \in \{1, 2, 8, 32, 128\}$ at $O=21$, and $K \in \{1, 8, 32\}$ at $O \in \{128, 512\}$ for states of 32 and 512 tokens. Three cells timed again in a second container gave ratios of 1.08, 5.33 and 1.01, against 1.11, 5.19 and 1.00 in the main run.

Rev's inference code builds the FlexAttention block mask by evaluating a grid over all pairs of tokens. The timed layouts used a builder that produces the same block mask without that grid. Its logits were bit-identical to those with Rev's builder on all 400 requests, and Rev's inference code itself matched the timed trie exactly on the 3 requests we checked. Rev's builder adds 11\,ms per single request (86.6\,ms of device time against 75.6\,ms). The timed layouts packed options in the listed order and used FLA's Triton output stage, so they time Rev without the numerical fixes of Section~\ref{sec:results-numerics}, and the cost of the FP32 output stage was not measured. The first and last timed passes gave bit-identical outputs for the trie, separate inputs and one trie per question in every run. Against a reference with both fixes, their logits differed by at most 0.11, and they changed at most 8 of the 2,000 answers in a run over the 400 requests. These are rounding differences of the kind Section~\ref{sec:results-numerics} describes, and all of the changed answers were near-ties.

Separate inputs without padding ran the GDN convolution and recurrence over one unpadded array, with sequence boundaries passed to the convolution and recurrence kernels, and attention under a block-diagonal causal mask. The kernels did use these boundaries. Dropping them on 64 requests changed logits by up to 3.66, about 20 times the 0.19 by which the packed layout differed from running each path alone in its own call. Yet against separate inputs this layout changed 2 answers among the 320 questions of those requests. Its outputs also varied between passes in 37 of its 48 runs, by up to 0.66 in logit at the largest.

%% file: sections/prior-findings.tex
\section{Relation to Prior Work}
\label{sec:prior-findings}

\paragraph{Measuring and reducing order dependence} We re-measured Jev and the OpenAI Decision API, probably the same service that \citet{liu_reducing_2026} tested, and measured 3 decision models they did not test (Sec.~\ref{sec:order-deployed}). Where Liu et al.\ used intent classification, we used the 600 Choice questions of the typed-decisions test split, each of which asks for one of 4 or 5 unordered categories (Sec.~\ref{sec:task}). Their $K$ orderings per question were the rows of a random Latin square, so like our $K$ cyclic shifts they put each option once in each position. Both studies found order dependence in the OpenAI service. In ours it changed 41.2\% of the answers and, on 4-option questions, favored the option listed first (Sec.~\ref{sec:order-deployed} and App.~\ref{sec:app-deployed}). Liu et al.\ reported the worst-case accuracy, which is the share of questions answered correctly under every order, and how far it fell below the average accuracy over orders. Table~\ref{tab:mitigations} gives both this drop and the number of changed answers for the joint-input models and for Rev.\footnote{A question can change its answer without lowering the worst-case accuracy when every answer it moves between is wrong.}

\begin{sidetable}{\captitle{Mitigations of option-order dependence, as reported by \citet{liu_reducing_2026} and as measured in this paper.} The two blocks use different benchmarks and should be compared within a block, not across blocks. \emph{Accuracy} is the mean over orders. \emph{Drop} is that mean minus the worst-case accuracy, the share of questions answered correctly under every order, in points. Liu et al.\ estimated it from $K$ orders per question, which understates it in expectation, and we computed it over all $K!$ orders. Their figures are means over 7 datasets. \emph{Changed} counts the Choice questions, of the 600 in the typed-decisions test split, whose answer changed under some ordering of its options (for cyclic averaging, under some starting ordering; Table~\ref{tab:app-debias}). Passes are means with the maximum in parentheses. \emph{Inv.}\ says whether the answer is independent of option order in exact arithmetic. Rev is run with the two numerical fixes of Section~\ref{sec:numerics-fixes}.}{tab:mitigations}
\setlength{\tabcolsep}{3.5pt}
\begin{tabularx}{\linewidth}{@{}Ylcrrr@{}}
\toprule
Method & Inference cost & Inv. & Accuracy & Drop & Changed \\
\midrule
\multicolumn{6}{@{}l}{\citet{liu_reducing_2026}, 7 datasets, models trained from \texttt{Qwen3-1.7B-Base}} \\
\quad Joint-input baseline & 1 pass & No & 67.9 & 10.4 & \\
\quad PriDe, prior from 5\% of questions & 1 pass\rlap{$^b$} & No & 67.9 & 12.5 & \\
\quad Per-position temperature scaling & 1 pass & No & 68.0 & 10.4 & \\
\quad Order augmentation, 4 epochs & 1 pass & No & 67.7 & 9.5 & \\
\quad Ensemble over 8 random permutations & 8 passes & No & 68.7 & 3.5 & \\
\quad Filtered ensemble & 14--32$\times$ tokens & Yes & 68.5 & 0.0 & \\
\quad Separate option encoding\rlap{$^a$} & 1 pass & Yes & 60.5 & 0.0 & \\
\quad Tree attention & 1 pass & Yes & 67.9 & 0.0 & \\
\midrule
\multicolumn{6}{@{}l}{This paper, typed-decisions test split, \texttt{Kev-4B} / \texttt{Kev-27B} and \texttt{Rev-gen1-mini} / \texttt{Rev-gen1-midi}} \\
\quad Joint input, as released & 1 pass & No & 65.1 / 75.8 & 11.1 / 14.4 & 163 / 166 \\
\quad Joint input, position calibration & 1 pass & No & 65.0 / 75.5 & 10.5 / 14.8 & 155 / 171 \\
\quad Joint input, cyclic averaging & 4.3 (5) passes & No & 65.2 / 76.0 & 4.7 / 4.3 & 67 / 58 \\
\quad Joint input, full averaging & 56 (120) passes & Yes & 65.2 / 75.7 & 0.0 / 0.0 & 0 / 0 \\
\quad Separate inputs (Rev) & 1 pass & Yes & 77.5 / 78.0 & 0.0 / 0.0 & 0 / 0 \\
\bottomrule
\end{tabularx}
\par\smallskip{\footnotesize $^a$\,About 3.14 times the training time per step of the baseline. $^b$\,Plus the passes over permuted options used to estimate the prior, which brought the cost to about 1.15 passes on MMLU \citep{zheng_large_2023}.}
\end{sidetable}

Corrections that reweight list positions changed little in either study. Position calibration divides out a prior over list positions, as contextual calibration and PriDe do with their own estimates of the prior \citep{zhao_calibrate_2021,zheng_large_2023}. It moved the drop of the joint-input models by less than 1 point, and in Liu et al.'s comparison PriDe raised the drop and per-position temperature scaling left it unchanged. The joint-input models' prior over positions was close to uniform, between 0.23 and 0.27 with 4 options (App.~\ref{sec:app-debias}), so there was little average bias to divide out. Their order dependence showed up instead in individual questions whose answer changed with the order. Training on reordered inputs did not make a joint-input model invariant either. Kev was trained with its Choice options permuted in every record (Sec.~\ref{sec:models}) and still changed more than a quarter of its answers, and order augmentation barely reduced the drop in Liu et al.'s setup. Averaging over orders did more. Liu et al.'s ensemble over 8 permutations still left a drop of 3.5 points, and our cyclic averaging left 67 answers of \texttt{Kev-4B} and 58 of \texttt{Kev-27B} still dependent on order. Of our corrections, only full averaging removed the dependence, at 120 passes for a question with 5 options, and the filtered ensemble of Liu et al.\ also brought the drop to 0, at 14 to 32 times the baseline's tokens. Rev, like their tree attention, is invariant after one pass.

\paragraph{Invariance by construction} Rev's result on the typed-decisions test split agrees with what the transformer constructions report (Table~\ref{tab:invariant-models} in Section~\ref{sec:related}). On \texttt{Qwen3.5}, however, isolating attention was not enough (Sec.~\ref{sec:leak}). The evidence for Rev also covers more of the order space than Prism-1's single shuffle. It spans every ordering of every Choice question, and the outputs were bit-identical in bf16. The proofs for SBP and Set-LLM, by contrast, hold in exact arithmetic, as Proposition~\ref{prop:invariance} does. Isolation without training costs accuracy (Sec.~\ref{sec:related}), and Rev, like Set-LLM, Prism-1 and the tree attention of Liu et al., was trained under the isolation it uses at test time. Rev and the joint-input models were trained on different data (Sec.~\ref{sec:models}), so their accuracies cannot be compared at matched data.

\paragraph{Sorting option keys} The Decisions API of \texttt{gemini-decision-1} sorts the option keys of a Choice question before evaluation \citep{google_decisions_api_2026}, and qwen-rlcd lists the options of a question in sorted key order (Table~\ref{tab:invariant-models}). Sorting makes the input independent of the order in the request, but the model still reads the options in some order, now set by their key names, and a joint-input model can answer differently when that order changes. Two studies that reordered the content of \texttt{gemini-decision-1}'s options under fixed keys found such effects. With two responses swapped, it picked the response shown first, whose key also sorts first, in both orders on 26.1\% of pairs \citep{laskar_can_2026}, and across three option orders it kept its prediction on 73\% to 83\% of decisions \citep{beneduce_mobsys1_bench_2026}. Every Choice question in the typed-decisions test split lists its keys in sorted order, so Kev's answers in the original order are the ones an API that sorts keys would return. Yet under some other ordering of the same options, \texttt{Kev-4B} changed its answer on 163 of the 600 questions (27.2\%) and \texttt{Kev-27B} on 166 (27.7\%), and on these questions an API that sorts keys returns the answer for whichever order the key names happen to sort into. Renaming keys can change that order and also the text the joint-input models read, since their input holds each key (Sec.~\ref{sec:models}). Our runs reordered the options without renaming any key, so they do not bound how many answers renaming would change.

\notetext{Rev's canonical packing also sorts options by key (Sec.~\ref{sec:method-numerics}), but only for numerical reasons. Rounding in bf16 can depend on where an option's tokens sit in the flat sequence (Table~\ref{tab:numerics-prior}), and sorting makes that position independent of the order in which a question lists its options. Each option is scored from its own input, which holds its key unless the key is only an identifier or repeats the description (Sec.~\ref{sec:head}). Renaming a key can therefore change that option's input but not the inputs of the other options, and in exact arithmetic the renamed option's place in the sorted order plays no part in its score.}

\paragraph{The leak on hybrid models} The designs of Tree Training and HARTS hand each branch its parent's recurrent state (GDN, or Kimi Delta Attention in HARTS), and the verl issue report proposes the same handoff, so all three presuppose that a branch would otherwise inherit its siblings' state (Table~\ref{tab:hybrid-trees} in Section~\ref{sec:related}). The qwen-rlcd repository states the same premise, that a tree attention mask cannot isolate sibling branches inside recurrent layers. Its negative controls show that a branch depends on the state it starts from, but they remove that state instead of letting earlier siblings write into it, and they do not reorder options. We measured the leak itself, in the answers of trained weights and of their base model, with the options of every question reordered (Sec.~\ref{sec:leak}).

\paragraph{Speed of prefix sharing on hybrid models} On an L4 GPU in bf16, the qwen-rlcd repository reports that forking 50 branches after a 2,048-token state was 19.4 times faster than one forward pass per branch, and HARTS reports 4.77 to 10.45 times the update throughput of trajectory-expanded training. Our closest figures compare the trie with path-GDN against separate inputs for \texttt{Rev-gen1-mini} at inference on one B200, without the numerical fixes. The trie was 3.18 times as fast on batched requests and 5.19 times on the synthetic request with a 4,096-token state and 128 options, held in two Choice questions of 64 (Sec.~\ref{sec:efficiency}). The hardware, the workloads, training against inference, and forking against path-GDN all differ, so the three results show only that sharing the prefix made each system several times faster than running every branch alone on the workloads it reports. For Rev this held on batched requests and long shared states, but a single request of the test split ran only 1.35 times as fast end to end. The results do not rank forking against path-GDN, and we did not time our level-by-level executor.\footnote{Our fit of device time against the work in each call traces the speedup ceiling of about 5.5, on our hardware and software, to the per-path GDN work that forking would remove (Sec.~\ref{sec:efficiency-time}).}

\begin{sidetable}{\captitle{Rev's two numerical fixes against the closest prior findings on floating-point determinism.} All of Rev's runs used bf16 autocast on B200 GPUs (Sec.~\ref{sec:results-numerics}).}{tab:numerics-prior}
\setlength{\tabcolsep}{4pt}
\begin{tabularx}{\linewidth}{@{}YY@{}}
\toprule
Prior finding & In Rev \\
\midrule
Batch-invariant kernels keep their reduction order fixed as the batch size changes \citep{he_defeating_2025} & Canonical packing sorts the options of each Choice and Noul question by key before the trie is built, which makes where each option's tokens sit in the flat sequence independent of the order of its options and leaves the attention kernel unchanged \\
Atomic operations in parallel reductions cause run-to-run variability \citep{shanmugavelu_impacts_2024} & FLA's Triton output stage gave different outputs for identical inputs on \texttt{Rev-gen1-midi}, and we replaced it with a PyTorch stage that accumulates in FP32 \\
Computing in FP32 while storing 16-bit weights is proposed as a remedy \citep{yuan_understanding_2025} & A variant of the replacement stage that computed its products in bf16 was also bit-identical together with canonical packing \\
Accuracy differed by up to 9\% when the batch size, the number of GPUs or the GPU type changed in greedy generation \citep{yuan_understanding_2025} & Without the fixes, 4 of the 1,200 Choice questions across the two Rev models changed their answer, each a near-tie. With both fixes, the outputs were bit-identical under every option ordering we ran \\
\bottomrule
\end{tabularx}
\end{sidetable}

\paragraph{Numerical determinism} Rev's two fixes (Sec.~\ref{sec:method-numerics}) act on the layout of the input and on one kernel, not on the precision of the whole computation (Table~\ref{tab:numerics-prior}). Because the bf16 variant of the replacement stage was also bit-identical, we think the second fix works by replacing the kernel, not through the higher precision that \citet{yuan_understanding_2025} proposed. \citet{shanmugavelu_impacts_2024} traced the run-to-run variability they measured to atomic operations, but FLA's forward pass uses none, so their explanation does not account for the Triton kernel's variation. The 4 changed answers and Yuan et al.'s 9\% also measure different things. Yuan et al.\ measured accuracy in greedy generation, where a rounding difference can change a token that later tokens condition on. A decision model returns one distribution per question and does not read its own output back.

%% file: sections/discussion.tex
\section{Discussion}
\label{sec:discussion}

\subsection{Implications}
\label{sec:implications}

\paragraph{Order dependence has to be measured for each model} Cyclic shifts are the cheapest set of reorderings that puts every option once in every list position. Under them, most of the deployed decision models we tested changed some answers (Sec.~\ref{sec:order-deployed}). The test costs $K$ requests per question and still understates the dependence. On the joint-input models it found about 70\% of the questions that some ordering changes (Sec.~\ref{sec:order-all}). An accuracy reported at one fixed order of the options therefore describes that order only, and the shifts are cheap enough to run before a reported accuracy is relied on. Identical copies of the original request belong in the same test. \texttt{Jev~1.13.0} changed 28 answers between such copies, which a test of reorderings alone would have counted as order effects.\footnote{Sorting option keys on the server, as the Decisions API of \texttt{gemini-decision-1} does, hides a reordering from the model, but the key names then decide the order in which it reads the options (Sec.~\ref{sec:prior-findings}).}

\paragraph{The corrections we applied after training removed the dependence only at $K!$ passes} Position calibration, like PriDe, divides out an average preference for some list positions. The joint-input models had little such preference, and their order dependence lay in individual answers, so position calibration barely changed how many of their answers depended on order, and in Liu et al.'s comparison PriDe did not reduce the drop (Table~\ref{tab:mitigations}). Training on permuted option orders had not removed the dependence in the first place. Of the corrections we ran, only averaging over every ordering removed it, at 56 passes per question on average and 120 for a question with 5 options. Rev instead isolates the options in the architecture, as the transformer constructions of Table~\ref{tab:invariant-models} do, and with its two numerical fixes it changed no answer after one pass.

\paragraph{On a hybrid architecture, isolation has to reach the recurrent layers} On an attention-only decoder, the attention mask with shared positions keeps options apart (Sec.~\ref{sec:inherited}). On \texttt{Qwen3.5} the same construction let Rev's weights change answers about as often as a joint-input model or more, and \texttt{Qwen3.5-4B} far more often, because the GDN convolution and recurrence read the flat sequence in order and do not consult the mask. The leak acted as a systematic bias rather than as noise. It favored the option laid out first, the opposite of the joint-input models' preference for later positions. A linear map per position, applied to the isolated scores, reproduced the decline in accuracy with position, while zero-mean noise of the same size gave a flat profile (Sec.~\ref{sec:leak}). It also crossed question boundaries, so reordering one question's options changed answers to other questions in the same trie. In the two Rev models, a leaky recurrence alone changed about 91\% as many answers as both leaks together. Tree Training, HARTS and the tree-verification methods of speculative decoding give each branch the state its own path would produce, many by handing it the parent's state. Our measurement puts a size on the error that this handoff avoids, counted as the answers of a decision model that the leak changes. The leak was measured on \texttt{Qwen3.5} only. We expect methods that keep sequences apart with an attention mask, whether for decision scoring or for trees of trajectories in training, to need the same check on other hybrid models whose recurrent layers run along the flat sequence, but we have not tested one.

\paragraph{Rounding can undo an invariance that holds in exact arithmetic} Every answer Rev changed in bf16 without its numerical fixes was a near-tie, with its two most probable options within 0.0054 in probability. One source of these changes was where an option's tokens sat in the flat sequence, which changed how FlexAttention rounded its sums. The other was a GPU kernel whose output varied between identical runs (Sec.~\ref{sec:results-numerics}). Neither source appears in a proof about the model.\footnote{The variation these two sources caused was of the same size, up to about 0.008 in probability, as the shift the fixes themselves made to the outputs (Sec.~\ref{sec:numerics-shift}).} In floating point, exact invariance is a property of the implementation as well as of the model. It has to be checked with reordered and with repeated requests on the hardware and software stack that serves the model, since only the repeats separate run-to-run variation from order effects.

\paragraph{How much of the saving becomes time depends on the GDN kernels} The trie needed 7.29 times fewer forward FLOPs than separate inputs for \texttt{Rev-gen1-mini} on the test split, a figure that does not depend on the hardware. How much of it becomes device time does. A fit of device time on one B200 put the GDN convolution and recurrence at about 31\,TFLOP/s against about 550\,TFLOP/s for the dense layers. The trie saves dense work, which runs fast, and keeps all of the slow per-path GDN work, so on that stack the fit predicts that the device-time ratio approaches about 5.5 when a long state dominates every path, a limit extrapolated from the fit. A faster recurrence kernel would raise that limit. The largest synthetic request we timed reached 5.19 (Sec.~\ref{sec:efficiency-time}). In timings made without the numerical fixes, a single request of the test split ran only 1.35 times as fast end to end, apparently because its calls waited on kernel launches, while on batched requests the trie was 3.18 times as fast in device time.

\subsection{Limitations}
\label{sec:limitations}

\paragraph{No model was trained under the mask-only construction} We measured the leak of Section~\ref{sec:leak} with Rev's trained weights run mask-only at test time, an execution they never saw in training, and with \texttt{Rev-gen1-mini}'s base model, \texttt{Qwen3.5-4B}, run without fine-tuning. Both settings show that the attention mask alone does not keep an option's computation independent of its siblings on \texttt{Qwen3.5} hybrid models, and the base model shows that the leak does not come from Rev's training. Neither setting shows how often a model trained mask-only would change its answers, since such a model could learn to discount the sibling state it inherits. Our claim is limited to what the mask-only construction computes.

\paragraph{Question order and the serving stack} The bit-identical results hold for the order of options. Proposition~\ref{prop:invariance} also covers the order of questions in exact arithmetic, but no request in our experiments permuted its questions. Rev's packing keeps the request's order among questions that fall in the same 256-token length range and the same range of option counts (Sec.~\ref{sec:method-trie}), so reordering such questions moves their paths in the flat sequence. Before canonical packing, moving paths in this way changed the rounding of FlexAttention (Sec.~\ref{sec:numerics-layout}), and question order may do the same until questions are also packed in a canonical order. The mask-only measurements likewise used one packed order of questions per case, so the leak across questions was measured for that order alone. All bit-identical outputs were obtained on B200 GPUs with Triton 3.6 and \texttt{fla-core} 0.5.2. Other GPUs, kernel versions or batch shapes may round differently, and on them bit-identical outputs have to be checked again with repeated and reordered requests, as in Section~\ref{sec:numerics-fixes}. The invariance in exact arithmetic does not depend on the hardware.

\paragraph{One benchmark} All order measurements used a single benchmark, the test split of typed-decisions, whose Choice questions have 4 or 5 options. Rev was trained on the training split of the same dataset, so its accuracies on the test split are in-distribution, and \texttt{Kev-27B} may have seen typed-decisions (Sec.~\ref{sec:models}). The number of changed answers does not use the reference labels, although exposure could still affect it by making a model more confident on these questions. We compare accuracies only within a model family. We did not measure order dependence in other domains, on longer states, or on questions with more options. Under the mask-only construction, the change in an option's score tended to grow with the number of questions packed before it (Sec.~\ref{sec:leak}), so a mask-only trie may leak more in requests with more questions than we tested.

\paragraph{Deployed models} The deployed models of Section~\ref{sec:order-deployed} were measured under the $K$ cyclic shifts of each question rather than all $K!$ orderings, so their rates are lower bounds (Sec.~\ref{sec:order-all}). Our shifts do not measure \texttt{gemini-decision-1}'s position bias. Its API sorts option keys before evaluation~\citep{google_decisions_api_2026}, so the shifts never changed what the model saw. Two studies that reordered the content of its options under fixed keys did find order effects~\citep{laskar_can_2026,beneduce_mobsys1_bench_2026}.

\paragraph{Cost at inference} Our evidence on cost is an analytic count of forward FLOPs and timing runs of \texttt{Rev-gen1-mini} at inference (single requests, batched requests and a synthetic sweep) on one B200 with one software stack (Sec.~\ref{sec:efficiency}). The FLOP count does not depend on the hardware, but it leaves out norms, activations, gates, rotary embeddings, the embedding lookup and the softmax, and it does not model memory copies or kernel launches. The timings describe only that GPU and stack. With other GPUs or kernels, in particular a faster GDN recurrence, the 3.18-fold speedup we measured on batched requests could be larger or smaller. So could the small saving on single requests, whose device time appeared to be set by kernel launches rather than by FLOPs. The timed layouts ran without Rev's numerical fixes, so the cost of the FP32 output stage was not measured. They also built the attention mask with a faster builder than the one in Rev's inference code. Rev's builder takes 11\,ms more for a single request with the trie (Sec.~\ref{sec:efficiency-time}).

\paragraph{Cost in training and the cost of forking} Neither measurement covers training, where path-GDN padded its paths to 37\% more GDN positions than path tokens, against 3.1\% at inference on the test split with one trie per request. That count covers the last 100,000 training examples of \texttt{Rev-gen1-mini}, and our training timings are one profiled microbatch and one fixed 128-question update, both on an H200 with the base weights (Table~\ref{tab:executors}). Path-GDN recomputes the convolution and recurrence of a shared ancestor once for every path through it, as separate inputs do. On the typed-decisions test split its FLOP count, padding included, exceeded the lower bound for any executor that forks the GDN state by 9\% to 14\%, depending on whether the recurrence is counted token by token or in its chunked form, and the gap can be larger on requests whose paths share a long state. Forking has its own overhead. In training, our level-by-level executor issued 18 times as many kernel launches and 205 times as many memory copies as path-GDN. HARTS~\citep{meng_harts_2026} packs branches into a few calls per round and replays at most one partial chunk at each branch point, a design meant to reduce both costs. We did not time our level-by-level executor at inference or build one like HARTS's for Rev, so whether forking would also save device time on our workload is open.

\paragraph{Order of evidence in the state} This paper concerns the order of options, not the order of evidence inside the state, such as the turns of an agent trace or the line items of an invoice. Every option of a request reads the state in the same order, so Rev's construction leaves this order unchanged. State-space models have been reported to favor recent input, and in one study the start of the input as well~\citep{wang_understanding_2025,airlangga_emergence_2025}, so in a hybrid model a decision may depend on where in the state a piece of evidence appears. We did not test this.

%% file: sections/conclusion.tex
\section{Conclusion}
\label{sec:conclusion}

We measured how option order changes the answers of decision models, built Rev to isolate every option in both the attention and the recurrent layers of a hybrid architecture, and used its weights and its base model to measure how far options leak into each other through the recurrent layers when only the attention mask separates them. A decision model on a \texttt{Qwen3.5} hybrid architecture can be made independent of option order in one pass and, on the B200 GPUs and software stack we used, bit for bit in bf16. In our measurements this required isolating the recurrent state as well as attention, and it also required an implementation whose rounding did not depend on where options were packed and whose kernels did not vary between runs. Training on permuted orders did not remove the dependence. Of the corrections we applied after training, only averaging over every ordering removed it, and that takes 120 passes instead of 1 for a question with 5 options. For applications that need answers independent of option order, invariance by construction is the alternative, provided the model is trained under the isolation it uses.

The next experiment we would run trains a model under the mask-only construction, to measure how far training compensates for the state each branch inherits from its siblings. We would also permute the order of questions, which Rev's packing still partly follows, to test whether a canonical order for questions extends the bit-identical result to question order. A state-forking executor with few kernel launches, which would remove path-GDN's per-path recomputation, remains to be built and timed for decision scoring.

%% file: sections/appendix.tex
\section{Deployed Decision Models}
\label{sec:app-deployed}

This appendix gives the numbers behind Figure~\ref{fig:cyclic-shifts} (Sec.~\ref{sec:order-deployed}). We measured the five deployed decision models in November 2026. The four hosted services were queried through their APIs, and we ran \texttt{OpenDecider-small} (release 0.9.0) ourselves on one rented L40S GPU. Every question was sent once for each of the $K$ cyclic shifts of its options. To separate run-to-run variation from order effects, the hosted models received the original request $K-1$ more times, for $K$ copies in all, and \texttt{OpenDecider-small} received it once more. A deployed model's answer is the label it declares when it gives one, and otherwise its most probable option. For Kev it is the option its server returns (Sec.~\ref{sec:order-all}), and for Rev and the mask-only runs the most probable option. The OpenAI Decision API is probably the service that \citet{liu_reducing_2026} measured, so its row re-measures that service at a later date, possibly at a different version.

\begin{sidetable}{\captitle{Order dependence of deployed decision models on the 600 Choice questions of the typed-decisions test split, under the $K$ cyclic shifts of each question's options.} \emph{Reordered} counts the questions whose answer changed under at least one shift, with an exact (Clopper-Pearson) 95\% interval. \emph{Repeated} is the share of questions whose answer changed between identical copies of the original request. Accuracy over all orders is the mean over questions of each question's accuracy across its shifts. The last two columns give accuracy over the shifts that list the correct option first or last.}{tab:order-deployed}
\begin{tabularx}{\linewidth}{@{}Yrrrrrr@{}}
\toprule
 & \multicolumn{3}{c}{Answer changed} & \multicolumn{3}{c}{Accuracy (\%)} \\
\cmidrule(lr){2-4}\cmidrule(l){5-7}
Model & \multicolumn{2}{c}{Reordered (95\% CI)} & Repeated & All orders & First & Last \\
\midrule
OpenAI Decision API & 247 & 41.2\% (37.2--45.2) & 0.0\% & 64.4 & 72.7 & 58.0 \\
\texttt{OpenDecider-small} & 153 & 25.5\% (22.1--29.2) & 0.0\%\rlap{$^a$} & 67.1 & 61.3 & 64.7 \\
\texttt{Jev 1.13.0} & 77 & 12.8\% (10.3--15.8) & 4.7\% & 72.4 & 72.3 & 73.7 \\
\texttt{pplx-decider-v1.3} & 63 & 10.5\% (8.2--13.2) & 0.0\% & 70.2 & 70.0 & 71.2 \\
\texttt{gemini-decision-1}\rlap{$^b$} & 0 & 0.0\% (0.0--0.6) & 0.0\% & 66.7 & 66.7 & 66.7 \\
\bottomrule
\end{tabularx}
\par\smallskip{\footnotesize $^a$\,Sent 2 identical copies of the original request, against $K$ for the hosted models. $^b$\,The service sorts option keys before evaluation, so reordering the keys does not change what the model sees.}
\end{sidetable}

Table~\ref{tab:order-deployed} adds accuracies to the counts of Figure~\ref{fig:cyclic-shifts}. The preference of the OpenAI Decision API for the first position came from its 4-option questions. With 4 options it chose the first listed option 34.4\% of the time and the fourth 18.5\%, where a model with no position preference would choose each 25\% of the time. With 5 options it showed no such preference, choosing the first option 19.2\% of the time, close to a uniform 20\%. Its accuracy over all orders, 64.4\%, is 8.3 points below its accuracy with the correct option listed first, so an evaluation that always listed the correct option first would overstate this service's accuracy by that much.

\texttt{OpenDecider-small} returned an exact tie for the most probable option on 55 questions, and we broke each tie toward the option listed first. Without those questions it changed 119 of the remaining 545 answers (21.8\%). \texttt{pplx-decider-v1.3} changed 63 answers, but its accuracy with the correct option listed first (70.0\%) and last (71.2\%) differed by only about 1 point. \texttt{gemini-decision-1} returned bit-identical probabilities under every shift, because its API sorts the option keys before evaluation. The shifts therefore do not measure its position bias. Two studies that kept the keys fixed did find order effects in this model, and Section~\ref{sec:prior-findings} discusses them.

\paragraph{Cyclic shifts of the models run over all orderings} For the joint-input models, Rev and the mask-only runs, the cyclic shifts of Figure~\ref{fig:cyclic-shifts} are taken from the runs of Sections~\ref{sec:order-all} and~\ref{sec:leak} (Table~\ref{tab:cyclic-other}). Because no case mixes Choice questions with 4 and 5 options, each shift of a case is carried by exactly one request, which lists every Choice question of the case in that shift. The original request carries shift 0. The shift by one position is the only shift that falls on an odd-numbered request, and odd-numbered requests also swap the two descriptions of the case's Noul questions (Sec.~\ref{sec:order-all}). The swap does not reach the joint-input models, which always render \emph{no} first, and it cannot change the input of a Choice question in Rev's isolated trie. Under the mask-only construction it can, because the Noul questions are packed before the Choice questions in 397 of the 400 cases.

Leaving out the shift by one removes the swap, but the remaining shifts no longer form a complete set, so counts without it are lower bounds. Table~\ref{tab:cyclic-other} therefore gives the own-order count as Section~\ref{sec:leak} defines it. The count covers the 400 Choice questions with no Choice question packed before them, over the even-numbered requests, which carry every shift except the shift by one. Under the mask-only construction and over all $K$ shifts, these 400 questions changed 111 answers under the \texttt{Rev-gen1-mini} weights, 84 under the \texttt{Rev-gen1-midi} weights and 327 for \texttt{Qwen3.5-4B} without fine-tuning, but those counts still include changes carried in from a swapped Noul question. Requiring in addition that no Noul question with descriptions is packed before a question leaves only 2 questions.

\begin{sidetable}{\captitle{Answer changes under the $K$ cyclic shifts for the models run over all orderings.} \emph{Cyclic shifts} counts, among the 600 Choice questions, those whose answer was not the same under all $K$ shifts, with an exact 95\% interval. \emph{All orderings} gives the count over all $K!$ orderings from Tables~\ref{tab:order-perm} and~\ref{tab:leak}. \emph{No shift by one} repeats the cyclic count over the even-numbered requests, which carry every shift except the shift by one. \emph{Own order} counts, over the same shifts, the 400 Choice questions with no Choice question packed before them whose answer changed. The isolated Rev rows are evaluated without the numerical fixes of Section~\ref{sec:results-numerics}. The mask-only runs used the FP32 output stage (Sec.~\ref{sec:leak}).}{tab:cyclic-other}
\begin{tabularx}{\linewidth}{@{}Yrrrrr@{}}
\toprule
 & \multicolumn{2}{c}{Cyclic shifts} & & & \\
\cmidrule(lr){2-3}
Model & Changed & 95\% CI (\%) & All orderings & No shift by one & Own order \\
\midrule
\texttt{Kev-4B} & 111 (18.5\%) & 15.5--21.8 & 163 & --- & --- \\
\texttt{Kev-27B} & 123 (20.5\%) & 17.3--24.0 & 166 & --- & --- \\
\texttt{Rev-gen1-mini} & 0 (0.0\%) & 0.0--0.6 & 1 & --- & --- \\
\texttt{Rev-gen1-midi} & 2 (0.3\%) & 0.04--1.2 & 3 & --- & --- \\
\midrule
\multicolumn{6}{@{}l}{Mask-only construction} \\
\quad \texttt{Rev-gen1-mini} weights & 148 (24.7\%) & 21.3--28.3 & 312 & 145 & 108 (27.0\%) \\
\quad \texttt{Rev-gen1-midi} weights & 108 (18.0\%) & 15.0--21.3 & 201 & 100 & 76 (19.0\%) \\
\quad \texttt{Qwen3.5-4B}, no fine-tuning & 402 (67.0\%) & 63.1--70.8 & 470 & 336 & 265 (66.3\%) \\
\bottomrule
\end{tabularx}
\end{sidetable}

No answer of these models changed between identical copies of the original request. With both numerical fixes (Sec.~\ref{sec:numerics-fixes}), neither Rev model changed any answer under the shifts. The isolated runs that accompany the mask-only runs (Sec.~\ref{sec:leak}) changed no answer for either Rev model and 7 for \texttt{Qwen3.5-4B}. Of those 7, 2 were own-order changes over all $K$ shifts and 1 without the shift by one, as Table~\ref{tab:cyclic-other} counts them. Earlier runs that sent the shifts directly to the joint-input models and Rev gave the same counts, except 112 instead of 111 for \texttt{Kev-4B}, from a run without a warm-up pass in which one answer changed between identical requests.

\section{Correcting a Joint-Input Model after Training}
\label{sec:app-debias}

We applied three post-hoc corrections, of the kinds reviewed in Section~\ref{sec:related}, to the probabilities that \texttt{Kev-4B} and \texttt{Kev-27B} returned in the runs of Section~\ref{sec:order-all}. None of them changes the model or needs new model calls. \emph{Full averaging} averages each option's probability over all $K!$ orderings of its question and picks the most probable option. \emph{Cyclic averaging} averages over the $K$ cyclic shifts of a starting ordering. \emph{Position calibration} divides each probability by a prior over list positions, estimated on the other cases of the split, and renormalizes. Contextual calibration~\citep{zhao_calibrate_2021} and PriDe~\citep{zheng_large_2023} apply the same division with priors estimated in other ways.

\begin{sidetable}{\captitle{Choice answers of the joint-input models after three post-hoc corrections for option order, with Rev for reference.} All 600 Choice questions, from the stored per-ordering probabilities of the runs in Table~\ref{tab:order-perm}. \emph{Passes} is the mean number of orderings each question is run in, with the maximum in parentheses. \emph{Every ordering} is the share of questions answered correctly under every ordering, or under every starting ordering for cyclic averaging. \emph{Changed} counts questions whose answer depends on the ordering, or on the starting ordering for cyclic averaging. Rev is evaluated with both numerical fixes (Sec.~\ref{sec:numerics-fixes}) and runs each request once, as one trie.}{tab:app-debias}
\begin{tabularx}{\linewidth}{@{}lYrrrr@{}}
\toprule
 & & & \multicolumn{2}{c}{Accuracy (\%)} & \\
\cmidrule(lr){4-5}
Model & Method & Passes & Original & Every ordering & Changed \\
\midrule
\texttt{Kev-4B} & As released & 1 & 64.5 & 54.0 & 163 \\
 & Full averaging & 56 (120) & 65.2 & 65.2 & 0 \\
 & Cyclic averaging & 4.3 (5) & 65.5 & 60.5 & 67 \\
 & Position calibration & 1 & 64.2 & 54.5 & 155 \\
\texttt{Rev-gen1-mini} & & 1 & 77.5 & 77.5 & 0 \\
\midrule
\texttt{Kev-27B} & As released & 1 & 74.3 & 61.3 & 166 \\
 & Full averaging & 56 (120) & 75.7 & 75.7 & 0 \\
 & Cyclic averaging & 4.3 (5) & 75.8 & 71.7 & 58 \\
 & Position calibration & 1 & 74.7 & 60.7 & 171 \\
\texttt{Rev-gen1-midi} & & 1 & 78.0 & 78.0 & 0 \\
\bottomrule
\end{tabularx}
\end{sidetable}

The full results behind the summary in Section~\ref{sec:order-all} are in Table~\ref{tab:app-debias}. Estimated on all cases with 4 options, the prior over list positions was close to uniform, so position calibration had little to divide out. It lay between 0.243 and 0.255 for \texttt{Kev-4B} and between 0.229 and 0.271 for \texttt{Kev-27B}, largest at the last position, which fits how little the correction changed the number of order-dependent questions. Within each model, averaging raised accuracy at the original order by 0.7 to 1.5 points, while position calibration moved it by less than half a point.

\section{Executor for the Mask-Only Leak Measurement}
\label{sec:app-leak}

The executor behind Section~\ref{sec:leak} changes only how the GDN layers run. The attention layers run as in Rev, with the trie mask and shared positions, and so do the dense layers and the readout. Each half of a GDN layer, the convolution or the recurrence, runs either along every root-to-leaf path from a zero state or over the flat depth-first sequence of the request's trie, and the four combinations are the four modes of Section~\ref{sec:leak}. For \texttt{Qwen3.5-4B} without fine-tuning, the readout of Equation~\ref{eq:readout} takes the checkpoint's own embedding rows. Each request was packed as one trie, so its flat sequence was never split, and the leaves of each question were laid out in the order the request lists the options. In the leaky modes a question's computation therefore depends on the questions packed before it, through the recurrent state or, with a leaky convolution, through the convolution at the first tokens of its branches.

\paragraph{Checks on CPU} Four tests checked the executor on a small randomly initialized model with the \texttt{Qwen3.5} architecture, two of them against independent computations. In the isolated mode, the scores agreed with those of running each path on its own through the Hugging Face Transformers implementation of \texttt{Qwen3.5}. With both halves over the flat sequence, the executor's GDN layer agreed with that library's GDN layer applied to the flat sequence. The other two tests checked what each mode should leave unchanged. A trie with a single path gave the same scores in every mode, and changing a sibling left the score of the option laid out before it unchanged. The option laid out after it changed only in the leaky modes. Every agreement in these tests held within an absolute tolerance of $2\times10^{-5}$ and a relative tolerance of $10^{-4}$. A second, separately written reference assembled the full model from the library's modules, with the trie mask and shared positions in attention and each half of the GDN layer run either flat or per path. On two tries, the largest difference between a mode and its own reference was about $6\times10^{-8}$, while its differences from the references of the other three modes ranged from $3.6\times10^{-4}$ to $1.6\times10^{-2}$. The packing was also rebuilt independently for all 20,000 requests and matched the layout described above.

\paragraph{Checks on GPU} The first leaf laid out in a request has no tokens of another path before it, so every mode should give it its isolated score. It received exactly that score in all 20,000 requests of 8 of the 9 leaky runs. In the ninth, \texttt{Rev-gen1-mini} with a leaky convolution, it differed in the 20 requests of the one shard that ran with a different kernel variant (see \emph{Variation across processes}), by at most 0.0085 in $z$. The runs of Section~\ref{sec:order-all} also laid the options out in request order, but used neither fix of Section~\ref{sec:method-numerics}. The isolated runs of both Rev models differed from those runs by at most 0.0094 in probability. On the 1,200 copies of the original order, whose request order is already canonical (Sec.~\ref{sec:numerics-layout}), the isolated runs were bit-identical to the runs with both fixes (Sec.~\ref{sec:results-numerics}).

\paragraph{Variation across processes} Each run except the rerun described below was split into shards that ran in 3 parallel processes. Identical copies of the original request gave identical outputs in 11 of the 12 runs. The exception was the first run of \texttt{Qwen3.5-4B} with both leaks. Over the 2,000 questions of the original request, each compared on its 2 repeated copies with the first copy, the outputs differed in 1,960 of the 4,000 comparisons, by up to 0.029 in probability, and the answer changed in 26 of the comparisons, on 13 questions. Every such pair of copies ran in different shards. Four Score questions also changed their answers, although Score options are never reordered and no Choice question was packed before them, and these changes followed the boundaries between shards rather than the orderings. We think each process selected or compiled its own kernel variants and the leaky recurrence amplified the small differences between them. A rerun of this mode in a single process had no differing copies. The two runs differed on 40,800 of the 100,000 predictions, by up to 0.039, yet the counts of changed answers were almost the same. Under some ordering the rerun changed the answer on 470 Choice questions and the first run on 471, and both runs had own-order changes on 361 of the 400 questions. Section~\ref{sec:leak} reports the rerun. In one other run, one shard of \texttt{Rev-gen1-mini} with a leaky convolution ran with a kernel variant that shifted raw scores by about 0.008, while the leaky convolution itself changed them by 0.22 on average in that model (Sec.~\ref{sec:leak}).

%% file: main.bbl
\begin{thebibliography}{92}
\providecommand{\natexlab}[1]{#1}
\providecommand{\url}[1]{\texttt{#1}}
\expandafter\ifx\csname urlstyle\endcsname\relax
  \providecommand{\doi}[1]{doi: #1}\else
  \providecommand{\doi}{doi: \begingroup \urlstyle{rm}\Url}\fi

\bibitem[Abu~Farha et~al.(2022)Abu~Farha, Oprea, Wilson, and
  Magdy]{abu_farha_semeval_2022_2022}
Ibrahim Abu~Farha, Silviu~Vlad Oprea, Steven Wilson, and Walid Magdy.
\newblock {SemEval}-2022 {Task} 6: {iSarcasmEval}, {Intended} {Sarcasm}
  {Detection} in {English} and {Arabic}.
\newblock In Guy Emerson, Natalie Schluter, Gabriel Stanovsky, Ritesh Kumar,
  Alexis Palmer, Nathan Schneider, Siddharth Singh, and Shyam Ratan, editors,
  \emph{Proceedings of the 16th {International} {Workshop} on {Semantic}
  {Evaluation} ({SemEval}-2022)}, pages 802--814, Seattle, United States, July
  2022. Association for Computational Linguistics.
\newblock \doi{10.18653/v1/2022.semeval-1.111}.
\newblock URL \url{https://aclanthology.org/2022.semeval-1.111/}.

\bibitem[Airlangga et~al.(2025)Airlangga, AlQuabeh, Nwadike, and
  Inui]{airlangga_emergence_2025}
Muhammad~Cendekia Airlangga, Hilal AlQuabeh, Munachiso~S Nwadike, and Kentaro
  Inui.
\newblock Emergence of primacy and recency effect in {Mamba}: A mechanistic
  point of view.
\newblock arXiv:2506.15156, 2025.
\newblock URL \url{https://arxiv.org/abs/2506.15156}.

\bibitem[Allaway and McKeown(2020)]{allaway_zero_shot_2020}
Emily Allaway and Kathleen McKeown.
\newblock Zero-{Shot} {Stance} {Detection}: {A} {Dataset} and {Model} using
  {Generalized} {Topic} {Representations}.
\newblock In Bonnie Webber, Trevor Cohn, Yulan He, and Yang Liu, editors,
  \emph{Proceedings of the 2020 {Conference} on {Empirical} {Methods} in
  {Natural} {Language} {Processing} ({EMNLP})}, pages 8913--8931, Online,
  November 2020. Association for Computational Linguistics.
\newblock \doi{10.18653/v1/2020.emnlp-main.717}.
\newblock URL \url{https://aclanthology.org/2020.emnlp-main.717/}.

\bibitem[Almeida(2026)]{almeida2026jev}
Diogo Almeida.
\newblock Introducing {System One Models} and {{\texttt{Jev}}}.
\newblock
  \href{https://typesafe.ai/blog/introducing-system-one-models-and-jev}{TypeSafe
  AI Blog}, September 2026.
\newblock Published 15 September 2026. Accessed 1 November 2026.

\bibitem[Amit(2026)]{amit_permutation_2026}
Guy Amit.
\newblock Permutation-robust decision modeling with candidate-independent
  block-causal attention.
\newblock arXiv:2610.01601, 2026.
\newblock URL \url{https://arxiv.org/abs/2610.01601}.

\bibitem[Antunes et~al.(2026)Antunes, Albuquerque, de~Melo~Schmith, Batista,
  da~Silva, Rossi, da~Silva, da~Costa, Bertotto, and
  Fausto]{antunes_narrow_2026}
Carlos~André Antunes, Aldry Albuquerque, Gabriel de~Melo~Schmith, Natã
  Batista, Pedro Oziel~Escobar da~Silva, Stefano~Benko Rossi, Lingrid
  Dietrich~Lorenz da~Silva, Flávia~Cristina da~Costa, Thiago Bertotto, and
  Luis~Fernando Fausto.
\newblock Narrow decision models: A system-1 architecture for calibrated, typed
  decisions.
\newblock arXiv:2610.25553, 2026.
\newblock URL \url{https://arxiv.org/abs/2610.25553}.

\bibitem[Atil et~al.(2024)Atil, Aykent, Chittams, Fu, Passonneau, Radcliffe,
  Rajagopal, Sloan, Tudrej, Ture, Wu, Xu, and Baldwin]{atil_non_2024}
Berk Atil, Sarp Aykent, Alexa Chittams, Lisheng Fu, Rebecca~J. Passonneau, Evan
  Radcliffe, Guru~Rajan Rajagopal, Adam Sloan, Tomasz Tudrej, Ferhan Ture, Zhe
  Wu, Lixinyu Xu, and Breck Baldwin.
\newblock Non-determinism of ``deterministic'' {LLM} settings.
\newblock arXiv:2408.04667, 2024.
\newblock URL \url{https://arxiv.org/abs/2408.04667}.

\bibitem[Behera et~al.(2026)Behera, Solanki, and Anand]{behera_mixing_2026}
Aman Behera, Namit Solanki, and Mehul Anand.
\newblock Mixing matters: Evidence position bias across sequence mixers in
  long-context question answering.
\newblock arXiv:2610.31135, 2026.
\newblock URL \url{https://arxiv.org/abs/2610.31135}.

\bibitem[Beneduce et~al.(2026)Beneduce, Lepri, and
  Luca]{beneduce_mobsys1_bench_2026}
Ciro Beneduce, Bruno Lepri, and Massimiliano Luca.
\newblock {MobSys1}-{Bench}: {Benchmarking} {Decision} {Models} for
  {Next}-{Location} {Prediction}, December 2026.
\newblock URL \url{http://arxiv.org/abs/2612.01275}.
\newblock arXiv:2612.01275 [cs.AI].

\bibitem[Biswas(2026)]{bev2026}
Avishek Biswas.
\newblock {BEV} decision {150K}.
\newblock
  \href{https://huggingface.co/datasets/avbiswas/bev-decision-150K}{Hugging
  Face dataset}, 2026.

\bibitem[Bito et~al.(2026)Bito, Ren, and He]{bito_one_2026}
Ethan Bito, Yongli Ren, and Estrid He.
\newblock One pass, any order: Position-invariant listwise reranking for
  {LLM}-based recommendation.
\newblock In \emph{Proceedings of the 49th International {ACM} {SIGIR}
  Conference on Research and Development in Information Retrieval}, pages
  3625--3629, 2026.
\newblock \doi{10.1145/3805712.3809952}.
\newblock URL \url{https://arxiv.org/abs/2604.27599}.

\bibitem[Brown and McIlroy-Young(2025)]{brown_order_2025}
Katrina Brown and Reid McIlroy-Young.
\newblock Order independence with finetuning.
\newblock arXiv:2503.23483, 2025.
\newblock URL \url{https://arxiv.org/abs/2503.23483}.

\bibitem[Cai et~al.(2021)Cai, Xia, and
  Yu]{cai_aspect_category_opinion_sentiment_2021}
Hongjie Cai, Rui Xia, and Jianfei Yu.
\newblock Aspect-{Category}-{Opinion}-{Sentiment} {Quadruple} {Extraction} with
  {Implicit} {Aspects} and {Opinions}.
\newblock In Chengqing Zong, Fei Xia, Wenjie Li, and Roberto Navigli, editors,
  \emph{Proceedings of the 59th {Annual} {Meeting} of the {Association} for
  {Computational} {Linguistics} and the 11th {International} {Joint}
  {Conference} on {Natural} {Language} {Processing} ({Volume} 1: {Long}
  {Papers})}, pages 340--350, Online, August 2021. Association for
  Computational Linguistics.
\newblock \doi{10.18653/v1/2021.acl-long.29}.
\newblock URL \url{https://aclanthology.org/2021.acl-long.29/}.

\bibitem[Casanueva et~al.(2020)Casanueva, Temčinas, Gerz, Henderson, and
  Vulić]{casanueva_efficient_2020}
Iñigo Casanueva, Tadas Temčinas, Daniela Gerz, Matthew Henderson, and Ivan
  Vulić.
\newblock Efficient {Intent} {Detection} with {Dual} {Sentence} {Encoders}.
\newblock In Tsung-Hsien Wen, Asli Celikyilmaz, Zhou Yu, Alexandros Papangelis,
  Mihail Eric, Anuj Kumar, Iñigo Casanueva, and Rushin Shah, editors,
  \emph{Proceedings of the 2nd {Workshop} on {Natural} {Language} {Processing}
  for {Conversational} {AI}}, pages 38--45, Online, July 2020. Association for
  Computational Linguistics.
\newblock \doi{10.18653/v1/2020.nlp4convai-1.5}.
\newblock URL \url{https://aclanthology.org/2020.nlp4convai-1.5/}.

\bibitem[Chen et~al.(2025)Chen, Shen, Deng, Zhao, Liang, and
  Wong]{chen_pearl_2025}
Liang Chen, Li~Shen, Yang Deng, Xiaoyan Zhao, Bin Liang, and Kam-Fai Wong.
\newblock {PEARL}: Towards permutation-resilient {LLMs}.
\newblock arXiv:2502.14628, 2025.
\newblock URL \url{https://arxiv.org/abs/2502.14628}.

\bibitem[Clark et~al.(2018)Clark, Cowhey, Etzioni, Khot, Sabharwal, Schoenick,
  and Tafjord]{clark_think_2018}
Peter Clark, Isaac Cowhey, Oren Etzioni, Tushar Khot, Ashish Sabharwal, Carissa
  Schoenick, and Oyvind Tafjord.
\newblock Think you have {Solved} {Question} {Answering}? {Try} {ARC}, the
  {AI2} {Reasoning} {Challenge}, March 2018.
\newblock URL \url{http://arxiv.org/abs/1803.05457}.

\bibitem[Cobbe et~al.(2021)Cobbe, Kosaraju, Bavarian, Chen, Jun, Kaiser,
  Plappert, Tworek, Hilton, Nakano, Hesse, and Schulman]{cobbe_training_2021}
Karl Cobbe, Vineet Kosaraju, Mohammad Bavarian, Mark Chen, Heewoo Jun, Lukasz
  Kaiser, Matthias Plappert, Jerry Tworek, Jacob Hilton, Reiichiro Nakano,
  Christopher Hesse, and John Schulman.
\newblock Training {Verifiers} to {Solve} {Math} {Word} {Problems}, November
  2021.
\newblock URL \url{http://arxiv.org/abs/2110.14168}.

\bibitem[{DeeproChoudhury}(2026)]{verl_8299}
{DeeproChoudhury}.
\newblock [{RFC}] shared-prefix packing for the {FSDP} engine (trunk +
  branches), with a path to hybrid linear-attention models.
\newblock verl GitHub issue \#8299, opened 20 October 2026, 2026.
\newblock URL \url{https://github.com/verl-project/verl/issues/8299}.

\bibitem[Devlin et~al.(2019)Devlin, Chang, Lee, and
  Toutanova]{devlin_bert_2018}
Jacob Devlin, Ming-Wei Chang, Kenton Lee, and Kristina Toutanova.
\newblock {BERT}: Pre-training of deep bidirectional transformers for language
  understanding.
\newblock In \emph{Proceedings of the 2019 Conference of the North {A}merican
  Chapter of the Association for Computational Linguistics: Human Language
  Technologies, Volume 1 (Long and Short Papers)}, pages 4171--4186.
  Association for Computational Linguistics, 2019.
\newblock \doi{10.18653/v1/N19-1423}.
\newblock URL \url{https://aclanthology.org/N19-1423}.

\bibitem[Dong et~al.(2024)Dong, Feng, Guessous, Liang, and He]{dong_flex_2024}
Juechu Dong, Boyuan Feng, Driss Guessous, Yanbo Liang, and Horace He.
\newblock Flex {Attention}: {A} {Programming} {Model} for {Generating}
  {Optimized} {Attention} {Kernels}, December 2024.
\newblock URL \url{http://arxiv.org/abs/2412.05496}.
\newblock arXiv:2412.05496.

\bibitem[Egressy and Stühmer(2025)]{egressy_set_2025}
Beni Egressy and Jan Stühmer.
\newblock Set-{LLM}: A permutation-invariant {LLM}.
\newblock arXiv:2505.15433, 2025.
\newblock URL \url{https://arxiv.org/abs/2505.15433}.

\bibitem[Gao et~al.(2021)Gao, Dai, and Callan]{gao_rethink_2021}
Luyu Gao, Zhuyun Dai, and Jamie Callan.
\newblock Rethink training of {BERT} rerankers in multi-stage retrieval
  pipeline.
\newblock In \emph{Advances in Information Retrieval ({ECIR} 2021)}, volume
  12657 of \emph{Lecture Notes in Computer Science}, pages 280--286. Springer,
  2021.
\newblock \doi{10.1007/978-3-030-72240-1_26}.

\bibitem[Ghantasala(2026)]{ghantasala_treewy_2026}
Sneha~Murthy Ghantasala.
\newblock {TreeWY}: Speculative verification for gated {DeltaNet} hybrids.
\newblock arXiv:2608.20961, 2026.
\newblock URL \url{https://arxiv.org/abs/2608.20961}.

\bibitem[{Google}(2026)]{google_decisions_api_2026}
{Google}.
\newblock Decisions {API} guide.
\newblock Google AI Studio documentation, 2026.
\newblock URL \url{https://aistudio.google.com/docs/decisions-api}.
\newblock Accessed December 10, 2026.

\bibitem[Guda et~al.(2025)Guda, Francis, Ashungafac, Joe-Wong, and
  Busogi]{guda_quantifying_2025}
Blessed Guda, Lawrence Francis, Gabrial~Zencha Ashungafac, Carlee Joe-Wong, and
  Moise Busogi.
\newblock Quantifying and mitigating selection bias in {LLMs}: A transferable
  {LoRA} fine-tuning and efficient majority voting approach.
\newblock arXiv:2511.21709, 2025.
\newblock URL \url{https://arxiv.org/abs/2511.21709}.

\bibitem[He and {Thinking Machines Lab}(2025)]{he_defeating_2025}
Horace He and {Thinking Machines Lab}.
\newblock Defeating nondeterminism in {LLM} inference.
\newblock \emph{Thinking Machines Lab: Connectionism}, September 2025.
\newblock \doi{10.64434/tml.20250910}.
\newblock URL
  \url{https://thinkingmachines.ai/blog/defeating-nondeterminism-in-llm-inference/}.

\bibitem[Hendrycks et~al.(2021)Hendrycks, Burns, Basart, Zou, Mazeika, Song,
  and Steinhardt]{hendrycks_measuring_2021}
Dan Hendrycks, Collin Burns, Steven Basart, Andy Zou, Mantas Mazeika, Dawn
  Song, and Jacob Steinhardt.
\newblock Measuring {Massive} {Multitask} {Language} {Understanding}, January
  2021.
\newblock URL \url{http://arxiv.org/abs/2009.03300}.

\bibitem[HM(2026)]{hm_nullspan_2026}
Hemanth HM.
\newblock Nullspan: Single-pass grounded extraction, calibrated abstention, and
  tree-isolated 8k typed decisions with zero output tokens.
\newblock arXiv:2612.12539, 2026.
\newblock URL \url{https://arxiv.org/abs/2612.12539}.

\bibitem[Hossain et~al.(2019)Hossain, Krumm, and Gamon]{hossain_president_2019}
Nabil Hossain, John Krumm, and Michael Gamon.
\newblock ``{President} {Vows} to {Cut} $<${Taxes}$>$ {Hair}'': {Dataset} and
  {Analysis} of {Creative} {Text} {Editing} for {Humorous} {Headlines}.
\newblock In Jill Burstein, Christy Doran, and Thamar Solorio, editors,
  \emph{Proceedings of the 2019 {Conference} of the {North} {American}
  {Chapter} of the {Association} for {Computational} {Linguistics}: {Human}
  {Language} {Technologies}, {Volume} 1 ({Long} and {Short} {Papers})}, pages
  133--142, Minneapolis, Minnesota, June 2019. Association for Computational
  Linguistics.
\newblock \doi{10.18653/v1/N19-1012}.
\newblock URL \url{https://aclanthology.org/N19-1012/}.

\bibitem[{Hugging Face}(2026)]{hf_multiple_choice}
{Hugging Face}.
\newblock Multiple choice task guide ({AutoModelForMultipleChoice}).
\newblock Hugging Face Transformers documentation, accessed December 2026,
  2026.
\newblock URL
  \url{https://huggingface.co/docs/transformers/tasks/multiple_choice}.

\bibitem[Jullien et~al.(2023)Jullien, Valentino, Frost, {O'Regan}, Landers, and
  Freitas]{jullien_semeval_2023_2023}
Maël Jullien, Marco Valentino, Hannah Frost, Paul {O'Regan}, Donal Landers,
  and André Freitas.
\newblock {SemEval}-2023 {Task} 7: {Multi}-{Evidence} {Natural} {Language}
  {Inference} for {Clinical} {Trial} {Data}.
\newblock In Atul~Kr. Ojha, A.~Seza Doğruöz, Giovanni Da~San~Martino, Harish
  Tayyar~Madabushi, Ritesh Kumar, and Elisa Sartori, editors, \emph{Proceedings
  of the 17th {International} {Workshop} on {Semantic} {Evaluation}
  ({SemEval}-2023)}, pages 2216--2226, Toronto, Canada, July 2023. Association
  for Computational Linguistics.
\newblock \doi{10.18653/v1/2023.semeval-1.307}.
\newblock URL \url{https://aclanthology.org/2023.semeval-1.307/}.

\bibitem[Juravsky et~al.(2024)Juravsky, Brown, Ehrlich, Fu, R{\'e}, and
  Mirhoseini]{juravsky_hydragen_2024}
Jordan Juravsky, Bradley Brown, Ryan Ehrlich, Daniel~Y. Fu, Christopher R{\'e},
  and Azalia Mirhoseini.
\newblock {Hydragen}: {High}-{Throughput} {LLM} {Inference} with {Shared}
  {Prefixes}, May 2024.
\newblock URL \url{http://arxiv.org/abs/2402.05099}.
\newblock arXiv:2402.05099v2 [cs.LG].

\bibitem[Koreeda and Manning(2021)]{koreeda_contractnli_2021}
Yuta Koreeda and Christopher Manning.
\newblock {ContractNLI}: {A} {Dataset} for {Document}-level {Natural}
  {Language} {Inference} for {Contracts}.
\newblock In Marie-Francine Moens, Xuanjing Huang, Lucia Specia, and Scott
  Wen-tau Yih, editors, \emph{Findings of the {Association} for {Computational}
  {Linguistics}: {EMNLP} 2021}, pages 1907--1919, Punta Cana, Dominican
  Republic, November 2021. Association for Computational Linguistics.
\newblock \doi{10.18653/v1/2021.findings-emnlp.164}.
\newblock URL \url{https://aclanthology.org/2021.findings-emnlp.164/}.

\bibitem[Krell et~al.(2021)Krell, Kosec, Perez, and
  Fitzgibbon]{krell_efficient_2021}
Mario~Michael Krell, Matej Kosec, Sergio~P. Perez, and Andrew Fitzgibbon.
\newblock Efficient sequence packing without cross-contamination: Accelerating
  large language models without impacting performance.
\newblock arXiv:2107.02027, 2021.
\newblock URL \url{https://arxiv.org/abs/2107.02027}.

\bibitem[Laskar et~al.(2026)Laskar, Fu, and TN]{laskar_can_2026}
Md~Tahmid~Rahman Laskar, Xue-Yong Fu, and Shashi~Bhushan TN.
\newblock Can {Decision} {Models} {Replace} {LLMs} in {Real}-{World} {Contact}
  {Center} {Classification} and {Judging} {Tasks}?, November 2026.
\newblock URL \url{http://arxiv.org/abs/2611.22949}.
\newblock arXiv:2611.22949 [cs.CL].

\bibitem[Li and Wang(2026)]{li_jeva_2026}
Qi~Li and Xinchao Wang.
\newblock Jeva: System one models from first principles.
\newblock arXiv:2610.18773, 2026.
\newblock URL \url{https://arxiv.org/abs/2610.18773}.

\bibitem[Liu et~al.(2026{\natexlab{a}})Liu, Go, Zalouk, and
  Weinberger]{liu_reducing_2026}
Bodong Liu, Dongyoung Go, Sofian Zalouk, and Kilian~Q. Weinberger.
\newblock Reducing order sensitivity in decision models.
\newblock arXiv:2611.31174, 2026{\natexlab{a}}.
\newblock URL \url{https://arxiv.org/abs/2611.31174}.

\bibitem[Liu et~al.(2026{\natexlab{b}})Liu, Liao, Wu, Zhang, Wang, and
  He]{liu_decision_2026}
Daoxuan Liu, Jiayi Liao, Jiancan Wu, An~Zhang, Xiang Wang, and Xiangnan He.
\newblock Decision-native recommendation with large language models.
\newblock arXiv:2610.34124, 2026{\natexlab{b}}.
\newblock URL \url{https://arxiv.org/abs/2610.34124}.

\bibitem[Liu et~al.(2023)Liu, Lin, Hewitt, Paranjape, Bevilacqua, Petroni, and
  Liang]{liu_lost_2023}
Nelson~F. Liu, Kevin Lin, John Hewitt, Ashwin Paranjape, Michele Bevilacqua,
  Fabio Petroni, and Percy Liang.
\newblock Lost in the middle: How language models use long contexts.
\newblock arXiv:2307.03172, 2023.
\newblock URL \url{https://arxiv.org/abs/2307.03172}.

\bibitem[Liu et~al.(2026{\natexlab{c}})Liu, Qi, Wu, Jin, Chen, Liu, Huang,
  Shao, and Li]{liu_just_2026}
Yirui Liu, Ruoling Qi, Xuaner Wu, Yuxin Jin, Jian Chen, Penghang Liu, Yafei
  Huang, Jiawei Shao, and Xuelong Li.
\newblock Just let linear states forget the distant past: Prefix caching via
  suffix replay for hybrid {LLMs}.
\newblock arXiv:2609.33477, 2026{\natexlab{c}}.
\newblock URL \url{https://arxiv.org/abs/2609.33477}.

\bibitem[Liu et~al.(2025)Liu, Yue, Tang, Guo, Cai, Liu, Chen, and
  Liu]{liu_prefix_2025}
Zikang Liu, Tongtian Yue, Yepeng Tang, Longteng Guo, Junxian Cai, Qingbin Liu,
  Xi~Chen, and Jing Liu.
\newblock Prefix {Grouper}: {Efficient} {GRPO} {Training} through
  {Shared}-{Prefix} {Forward}, June 2025.
\newblock URL \url{http://arxiv.org/abs/2506.05433}.
\newblock arXiv:2506.05433 [cs.LG].

\bibitem[{LocalLLaMA}(2026)]{typeddecisions2026}
{LocalLLaMA}.
\newblock typed-decisions.
\newblock
  \href{https://huggingface.co/datasets/LocalLLaMA/typed-decisions}{Hugging
  Face dataset}, 2026.

\bibitem[Ma(2026)]{ma_lumotree_2026}
Zhiyuan Ma.
\newblock {LumoTree}: Path-parallel speculative verification for hybrid
  language models.
\newblock arXiv:2609.23900, 2026.
\newblock URL \url{https://arxiv.org/abs/2609.23900}.

\bibitem[McIlroy-Young et~al.(2024)McIlroy-Young, Brown, Olson, Zhang, and
  Dwork]{mcilroyyoung_order_2024}
Reid McIlroy-Young, Katrina Brown, Conlan Olson, Linjun Zhang, and Cynthia
  Dwork.
\newblock Order-independence without fine tuning.
\newblock arXiv:2406.06581, 2024.
\newblock URL \url{https://arxiv.org/abs/2406.06581}.

\bibitem[Meng et~al.(2026)Meng, Bao, Liu, Zhu, Wang, Li, and
  Pan]{meng_harts_2026}
Boyuan Meng, Peihua Bao, Hong Liu, Xiaowei Zhu, Chao Wang, Gen Li, and Zhenxuan
  Pan.
\newblock {HARTS}: {A} {Prefix}-{Sharing} {Training} {System} for {Agentic}
  {RL} with {Hybrid}-{Attention} {Models}, August 2026.
\newblock URL \url{http://arxiv.org/abs/2608.28158}.
\newblock arXiv:2608.28158 [cs.LG].

\bibitem[Morrison(1968)]{morrison_patricia_1968}
Donald~R. Morrison.
\newblock {PATRICIA}---practical algorithm to retrieve information coded in
  alphanumeric.
\newblock \emph{Journal of the ACM}, 15\penalty0 (4):\penalty0 514--534, 1968.
\newblock \doi{10.1145/321479.321481}.
\newblock \href{https://doi.org/10.1145/321479.321481}{Published paper}.

\bibitem[Nie et~al.(2020)Nie, Williams, Dinan, Bansal, Weston, and
  Kiela]{nie_adversarial_2020}
Yixin Nie, Adina Williams, Emily Dinan, Mohit Bansal, Jason Weston, and Douwe
  Kiela.
\newblock Adversarial {NLI}: {A} {New} {Benchmark} for {Natural} {Language}
  {Understanding}.
\newblock In Dan Jurafsky, Joyce Chai, Natalie Schluter, and Joel Tetreault,
  editors, \emph{Proceedings of the 58th {Annual} {Meeting} of the
  {Association} for {Computational} {Linguistics}}, pages 4885--4901, Online,
  July 2020. Association for Computational Linguistics.
\newblock \doi{10.18653/v1/2020.acl-main.441}.
\newblock URL \url{https://aclanthology.org/2020.acl-main.441/}.

\bibitem[Nogueira et~al.(2020)Nogueira, Jiang, Pradeep, and
  Lin]{nogueira_document_2020}
Rodrigo Nogueira, Zhiying Jiang, Ronak Pradeep, and Jimmy Lin.
\newblock Document ranking with a pretrained sequence-to-sequence model.
\newblock In \emph{Findings of the Association for Computational Linguistics:
  {EMNLP} 2020}, pages 708--718, Online, 2020. Association for Computational
  Linguistics.
\newblock \doi{10.18653/v1/2020.findings-emnlp.63}.
\newblock \href{https://aclanthology.org/2020.findings-emnlp.63/}{Published
  paper}.

\bibitem[Oda et~al.(2026)Oda, Mathieu, Knyazhitskiy, and
  Chakhvadze]{oda_trees_2026}
Yuma Oda, Ryan Mathieu, Roman Knyazhitskiy, and Artur Chakhvadze.
\newblock Trees from marginals: Autoregressive drafting with factorized priors.
\newblock arXiv:2607.06763, 2026.
\newblock URL \url{https://arxiv.org/abs/2607.06763}.

\bibitem[Palmer(2026{\natexlab{a}})]{kev_2026}
Jared Palmer.
\newblock Kev: {Jev}-like decision models built on {Qwen3.5}.
\newblock GitHub repository, code revision 84847f0a, 2026{\natexlab{a}}.
\newblock URL \url{https://github.com/jaredpalmer/kev}.

\bibitem[Palmer(2026{\natexlab{b}})]{kev_27b_2026}
Jared Palmer.
\newblock kev-27b.
\newblock Hugging Face model card, revision af0e6d55, 2026{\natexlab{b}}.
\newblock URL \url{https://huggingface.co/jaredpalmer/kev-27b}.

\bibitem[Palmer(2026{\natexlab{c}})]{kev_4b_2026}
Jared Palmer.
\newblock kev-4b.
\newblock Hugging Face model card, tag v1.0, revision 591dcb5b,
  2026{\natexlab{c}}.
\newblock URL \url{https://huggingface.co/jaredpalmer/kev-4b}.

\bibitem[Pan et~al.(2024)Pan, Wang, Jia, Karakus, Zancato, Dao, Wang, and
  Netravali]{pan_marconi_2024}
Rui Pan, Zhuang Wang, Zhen Jia, Can Karakus, Luca Zancato, Tri Dao, Yida Wang,
  and Ravi Netravali.
\newblock Marconi: Prefix caching for the era of hybrid {LLMs}.
\newblock arXiv:2411.19379, 2024.
\newblock URL \url{https://arxiv.org/abs/2411.19379}.

\bibitem[Pezeshkpour and Hruschka(2024)]{pezeshkpour_large_2024}
Pouya Pezeshkpour and Estevam Hruschka.
\newblock Large language models sensitivity to the order of options in
  multiple-choice questions.
\newblock In \emph{Findings of the Association for Computational Linguistics:
  NAACL 2024}, pages 2006--2017, 2024.
\newblock \doi{10.18653/v1/2024.findings-naacl.130}.
\newblock \href{https://aclanthology.org/2024.findings-naacl.130/}{Published
  paper}.

\bibitem[Pradeep et~al.(2023)Pradeep, Sharifymoghaddam, and
  Lin]{pradeep_rankvicuna_2023}
Ronak Pradeep, Sahel Sharifymoghaddam, and Jimmy Lin.
\newblock {RankVicuna}: Zero-shot listwise document reranking with open-source
  large language models.
\newblock arXiv:2309.15088, 2023.
\newblock URL \url{https://arxiv.org/abs/2309.15088}.

\bibitem[{Qwen Team}(2026)]{qwen35}
{Qwen Team}.
\newblock {\texttt{Qwen3.5}}: Towards native multimodal agents.
\newblock \href{https://qwen.ai/blog?id=qwen3.5}{Official Qwen release
  article}, February 2026.

\bibitem[Rao and Callison-Burch(2026)]{rao_decision_2026}
Delip Rao and Chris Callison-Burch.
\newblock Decision {Models} vs. {LLMs} as {Rubric} {Judges}: {Cheaper},
  {Faster}, and {Wrong} in the {Same} {Places}, October 2026.
\newblock URL \url{http://arxiv.org/abs/2609.29769}.
\newblock arXiv:2609.29769 [cs.CL].

\bibitem[Rastogi et~al.(2019)Rastogi, Zang, Sunkara, Gupta, and
  Khaitan]{rastogi_towards_2019}
Abhinav Rastogi, Xiaoxue Zang, Srinivas Sunkara, Raghav Gupta, and Pranav
  Khaitan.
\newblock Towards {Scalable} {Multi}-domain {Conversational} {Agents}: {The}
  {Schema}-{Guided} {Dialogue} {Dataset}, September 2019.
\newblock URL \url{https://arxiv.org/abs/1909.05855v2}.

\bibitem[Ratner et~al.(2022)Ratner, Levine, Belinkov, Ram, Magar, Abend,
  Karpas, Shashua, Leyton-Brown, and Shoham]{ratner_parallel_2022}
Nir Ratner, Yoav Levine, Yonatan Belinkov, Ori Ram, Inbal Magar, Omri Abend,
  Ehud Karpas, Amnon Shashua, Kevin Leyton-Brown, and Yoav Shoham.
\newblock Parallel context windows for large language models.
\newblock arXiv:2212.10947, 2022.
\newblock URL \url{https://arxiv.org/abs/2212.10947}.

\bibitem[Reddy et~al.(2022)Reddy, Màrquez, Valero, Rao, Zaragoza,
  Bandyopadhyay, Biswas, Xing, and Subbian]{reddy_shopping_2022}
Chandan~K. Reddy, Lluís Màrquez, Fran Valero, Nikhil Rao, Hugo Zaragoza,
  Sambaran Bandyopadhyay, Arnab Biswas, Anlu Xing, and Karthik Subbian.
\newblock Shopping {Queries} {Dataset}: {A} {Large}-{Scale} {ESCI} {Benchmark}
  for {Improving} {Product} {Search}, June 2022.
\newblock URL \url{https://arxiv.org/abs/2206.06588v1}.

\bibitem[Robinson et~al.(2023)Robinson, Rytting, and
  Wingate]{robinson_leveraging_2023}
Joshua Robinson, Christopher~Michael Rytting, and David Wingate.
\newblock Leveraging {Large} {Language} {Models} for {Multiple} {Choice}
  {Question} {Answering}.
\newblock In \emph{The {Eleventh} {International} {Conference} on {Learning}
  {Representations} ({ICLR})}, 2023.
\newblock \doi{10.48550/arXiv.2210.12353}.
\newblock arXiv:2210.12353 [cs.CL].

\bibitem[Sakaguchi et~al.(2019)Sakaguchi, Bras, Bhagavatula, and
  Choi]{sakaguchi_winogrande_2019}
Keisuke Sakaguchi, Ronan~Le Bras, Chandra Bhagavatula, and Yejin Choi.
\newblock {WinoGrande}: {An} {Adversarial} {Winograd} {Schema} {Challenge} at
  {Scale}, July 2019.
\newblock URL \url{https://arxiv.org/abs/1907.10641v2}.

\bibitem[Schlatt et~al.(2025)Schlatt, Fr{\"o}be, Scells, Zhuang, Koopman,
  Zuccon, Stein, Potthast, and Hagen]{schlatt_set_2024}
Ferdinand Schlatt, Maik Fr{\"o}be, Harrisen Scells, Shengyao Zhuang, Bevan
  Koopman, Guido Zuccon, Benno Stein, Martin Potthast, and Matthias Hagen.
\newblock Set-encoder: Permutation-invariant inter-passage attention for
  listwise passage re-ranking with cross-encoders.
\newblock In \emph{Advances in Information Retrieval ({ECIR} 2025)}, volume
  15573 of \emph{Lecture Notes in Computer Science}, pages 1--19. Springer,
  2025.
\newblock \doi{10.1007/978-3-031-88711-6_1}.

\bibitem[Shaikh(2026)]{qwen_rlcd}
Mazhar Shaikh.
\newblock qwen-rlcd.
\newblock GitHub repository, created 16 September 2026, September 2026.
\newblock URL \url{https://github.com/shamazharikh/qwen-rlcd}.

\bibitem[Shanmugavelu et~al.(2024)Shanmugavelu, Taillefumier, Culver,
  Hernandez, Coletti, and Sedova]{shanmugavelu_impacts_2024}
Sanjif Shanmugavelu, Mathieu Taillefumier, Christopher Culver, Oscar Hernandez,
  Mark Coletti, and Ada Sedova.
\newblock Impacts of floating-point non-associativity on reproducibility for
  {HPC} and deep learning applications.
\newblock arXiv:2408.05148, 2024.
\newblock URL \url{https://arxiv.org/abs/2408.05148}.

\bibitem[Shi et~al.(2024)Shi, Ma, Liang, Diao, Ma, and
  Vosoughi]{shi_judging_2024}
Lin Shi, Chiyu Ma, Wenhua Liang, Xingjian Diao, Weicheng Ma, and Soroush
  Vosoughi.
\newblock Judging the judges: A systematic study of position bias in
  {LLM-as-a-Judge}.
\newblock arXiv:2406.07791, 2024.
\newblock URL \url{https://arxiv.org/abs/2406.07791}.

\bibitem[Tang et~al.(2023)Tang, Zhang, Ma, Lin, and Ture]{tang_found_2023}
Raphael Tang, Xinyu Zhang, Xueguang Ma, Jimmy Lin, and Ferhan Ture.
\newblock Found in the middle: Permutation self-consistency improves listwise
  ranking in large language models.
\newblock arXiv:2310.07712, 2023.
\newblock URL \url{https://arxiv.org/abs/2310.07712}.

\bibitem[Teng et~al.(2026)Teng, Huang, Cai, Deng, and An]{teng_prism_2026}
Yao~Long Teng, Jianguo Huang, Jiayi Cai, Yanchen Deng, and Bo~An.
\newblock Prism-1: Position- and rival-independent scoring for system one
  models.
\newblock arXiv:2610.22066, 2026.
\newblock URL \url{https://arxiv.org/abs/2610.22066}.

\bibitem[Wadden et~al.(2022)Wadden, Lo, Kuehl, Cohan, Beltagy, Wang, and
  Hajishirzi]{scifactopen}
David Wadden, Kyle Lo, Bailey Kuehl, Arman Cohan, Iz~Beltagy, Lucy~Lu Wang, and
  Hannaneh Hajishirzi.
\newblock {SciFact}-{Open}: {Towards} open-domain scientific claim
  verification.
\newblock In \emph{Findings of the {Association} for {Computational}
  {Linguistics}: {EMNLP} 2022}, pages 4719--4734. Association for Computational
  Linguistics, December 2022.
\newblock \doi{10.18653/v1/2022.findings-emnlp.347}.
\newblock URL \url{https://aclanthology.org/2022.findings-emnlp.347/}.

\bibitem[Wang et~al.(2025{\natexlab{a}})Wang, Wang, Cui, Chen, Wang, Huang,
  Tang, Zhang, Peng, Wan, Zhang, and Chen]{wang_tree_2026}
Jinghui Wang, Shaojie Wang, Yinghan Cui, Xuxing Chen, Chao Wang, Liang Huang,
  Can Tang, Xiaojiang Zhang, Junyi Peng, Li~Wan, Haotian Zhang, and Bin Chen.
\newblock Tree {Training}: {Accelerating} {Agentic} {LLMs} {Training} via
  {Shared} {Prefix} {Reuse}, November 2025{\natexlab{a}}.
\newblock URL \url{http://arxiv.org/abs/2511.00413}.
\newblock arXiv:2511.00413 [cs.LG], first version November 2025.

\bibitem[Wang et~al.(2026{\natexlab{a}})Wang, Su, Wu, You, Liu, Qiu, Zhang,
  Zheng, Liu, Zhang, Tian, and Huan]{wang_twig_2026}
Li~Wang, Yi~Su, Xiabao Wu, Chiran You, Yongchao Liu, Zhan Qiu, Juelu Zhang,
  Jiajun Zheng, Fangxin Liu, Jie Zhang, Chen Tian, and Chengying Huan.
\newblock Twig: Parallel and memory-efficient tree speculative decoding for
  hybrid-attention {LLMs}.
\newblock arXiv:2608.01651, 2026{\natexlab{a}}.
\newblock URL \url{https://arxiv.org/abs/2608.01651}.

\bibitem[Wang et~al.(2025{\natexlab{b}})Wang, Cai, Wang, Zhu, Srivastava, Wang,
  and Li]{wang_understanding_2025}
Peihao Wang, Ruisi Cai, Yuehao Wang, Jiajun Zhu, Pragya Srivastava, Zhangyang
  Wang, and Pan Li.
\newblock Understanding and mitigating bottlenecks of state space models
  through the lens of recency and over-smoothing.
\newblock arXiv:2501.00658, 2025{\natexlab{b}}.
\newblock URL \url{https://arxiv.org/abs/2501.00658}.

\bibitem[Wang et~al.(2024{\natexlab{a}})Wang, Li, Chen, Cai, Zhu, Lin, Cao,
  Kong, Liu, Liu, and Sui]{wang_large_2024}
Peiyi Wang, Lei Li, Liang Chen, Zefan Cai, Dawei Zhu, Binghuai Lin, Yunbo Cao,
  Lingpeng Kong, Qi~Liu, Tianyu Liu, and Zhifang Sui.
\newblock Large language models are not fair evaluators.
\newblock In \emph{Proceedings of the 62nd Annual Meeting of the Association
  for Computational Linguistics (Volume 1: Long Papers)}, pages 9440--9450,
  2024{\natexlab{a}}.
\newblock \doi{10.18653/v1/2024.acl-long.511}.
\newblock \href{https://aclanthology.org/2024.acl-long.511/}{Published paper}.

\bibitem[Wang et~al.(2026{\natexlab{b}})Wang, Zhou, Liu, and
  Shi]{wang_llms_2026}
Yu~Wang, Zhe Zhou, Menglin Liu, and Ge~Shi.
\newblock Are {LLMs} positionally consistent ordinal classifiers? a systematic
  evaluation.
\newblock arXiv:2608.08869, 2026{\natexlab{b}}.
\newblock URL \url{https://arxiv.org/abs/2608.08869}.

\bibitem[Wang et~al.(2024{\natexlab{b}})Wang, Zhang, Li, Huang, Han, Ji,
  Kakade, Peng, and Ji]{wang_eliminating_2024}
Ziqi Wang, Hanlin Zhang, Xiner Li, Kuan-Hao Huang, Chi Han, Shuiwang Ji,
  Sham~M. Kakade, Hao Peng, and Heng Ji.
\newblock Eliminating position bias of language models: A mechanistic approach.
\newblock arXiv:2407.01100, 2024{\natexlab{b}}.
\newblock URL \url{https://arxiv.org/abs/2407.01100}.

\bibitem[Wei et~al.(2024)Wei, Wu, Huang, and Chen]{wei_unveiling_2024}
Sheng-Lun Wei, Cheng-Kuang Wu, Hen-Hsen Huang, and Hsin-Hsi Chen.
\newblock Unveiling selection biases: Exploring order and token sensitivity in
  large language models.
\newblock arXiv:2406.03009, 2024.
\newblock URL \url{https://arxiv.org/abs/2406.03009}.

\bibitem[Wu et~al.(2025)Wu, Qin, Wong, and Soatto]{wu_stree_2025}
Yangchao Wu, Zongyue Qin, Alex Wong, and Stefano Soatto.
\newblock {STree}: Speculative tree decoding for hybrid state-space models.
\newblock arXiv:2505.14969, 2025.
\newblock URL \url{https://arxiv.org/abs/2505.14969}.

\bibitem[Yang and Zhang(2024)]{yang_fla_2024}
Songlin Yang and Yu~Zhang.
\newblock {FLA}: {A} {Triton}-{Based} {Library} for {Hardware}-{Efficient}
  {Implementations} of {Linear} {Attention} {Mechanism}, January 2024.
\newblock URL \url{https://github.com/fla-org/flash-linear-attention}.
\newblock Software.

\bibitem[Yang et~al.(2025)Yang, Kautz, and Hatamizadeh]{gateddeltanet}
Songlin Yang, Jan Kautz, and Ali Hatamizadeh.
\newblock Gated {Delta} {Networks}: {Improving} {Mamba2} with {Delta} {Rule}.
\newblock \emph{International Conference on Learning Representations},
  2025:\penalty0 29687--29707, May 2025.
\newblock URL
  \url{https://proceedings.iclr.cc/paper_files/paper/2025/hash/4904fad153f6434a7bcf04465d4be2cc-Abstract-Conference.html}.

\bibitem[Ye et~al.(2024)Ye, Tao, Huang, and Li]{ye_chunkattention_2024}
Lu~Ye, Ze~Tao, Yong Huang, and Yang Li.
\newblock {ChunkAttention}: Efficient self-attention with prefix-aware {KV}
  cache and two-phase partition.
\newblock In \emph{Proceedings of the 62nd Annual Meeting of the Association
  for Computational Linguistics (Volume 1: Long Papers)}, pages 11608--11620,
  Bangkok, Thailand, 2024. Association for Computational Linguistics.
\newblock \doi{10.18653/v1/2024.acl-long.623}.
\newblock \href{https://aclanthology.org/2024.acl-long.623/}{Published paper}.

\bibitem[Yoon et~al.(2025)Yoon, Ahn, Lee, Jung, Jang, and won
  Hwang]{yoon_rotor_2025}
Soyoung Yoon, Dongha Ahn, Youngwon Lee, Minkyu Jung, HyungJoo Jang, and Seung
  won Hwang.
\newblock {RoToR}: Towards more reliable responses for order-invariant inputs.
\newblock arXiv:2502.08662, 2025.
\newblock URL \url{https://arxiv.org/abs/2502.08662}.

\bibitem[Yuan et~al.(2025)Yuan, Li, Ding, Xie, Li, Zhao, Wan, Shi, Hu, and
  Liu]{yuan_understanding_2025}
Jiayi Yuan, Hao Li, Xinheng Ding, Wenya Xie, Yu-Jhe Li, Wentian Zhao, Kun Wan,
  Jing Shi, Xia Hu, and Zirui Liu.
\newblock Understanding and mitigating numerical sources of nondeterminism in
  {LLM} inference.
\newblock In \emph{Advances in Neural Information Processing Systems 38
  ({NeurIPS} 2025)}, 2025.
\newblock \doi{10.52202/085713-5653}.
\newblock URL \url{https://arxiv.org/abs/2506.09501}.

\bibitem[Zellers et~al.(2019)Zellers, Holtzman, Bisk, Farhadi, and
  Choi]{zellers_hellaswag_2019}
Rowan Zellers, Ari Holtzman, Yonatan Bisk, Ali Farhadi, and Yejin Choi.
\newblock {HellaSwag}: {Can} a {Machine} {Really} {Finish} {Your} {Sentence}?
\newblock In Anna Korhonen, David Traum, and Lluís Màrquez, editors,
  \emph{Proceedings of the 57th {Annual} {Meeting} of the {Association} for
  {Computational} {Linguistics}}, pages 4791--4800, Florence, Italy, July 2019.
  Association for Computational Linguistics.
\newblock \doi{10.18653/v1/P19-1472}.
\newblock URL \url{https://aclanthology.org/P19-1472/}.

\bibitem[Zhang et~al.(2025)Zhang, Li, Long, Zhang, Lin, Yang, Xie, Yang, Liu,
  Lin, Huang, and Zhou]{li_qwen_2025}
Yanzhao Zhang, Mingxin Li, Dingkun Long, Xin Zhang, Huan Lin, Baosong Yang,
  Pengjun Xie, An~Yang, Dayiheng Liu, Junyang Lin, Fei Huang, and Jingren Zhou.
\newblock {Qwen3} embedding: Advancing text embedding and reranking through
  foundation models.
\newblock arXiv:2506.05176, 2025.
\newblock URL \url{https://arxiv.org/abs/2506.05176}.

\bibitem[Zhang et~al.(2024)Zhang, Yang, Jiang, Chen, Zhao, Ma, Zhao, and
  Liu]{zhang_position_2024}
Zheng Zhang, Fan Yang, Ziyan Jiang, Zheng Chen, Zhengyang Zhao, Chengyuan Ma,
  Liang Zhao, and Yang Liu.
\newblock Position-aware parameter efficient fine-tuning approach for reducing
  positional bias in {LLMs}.
\newblock arXiv:2404.01430, 2024.
\newblock URL \url{https://arxiv.org/abs/2404.01430}.

\bibitem[Zhao et~al.(2021)Zhao, Wallace, Feng, Klein, and
  Singh]{zhao_calibrate_2021}
Tony~Z. Zhao, Eric Wallace, Shi Feng, Dan Klein, and Sameer Singh.
\newblock Calibrate before use: Improving few-shot performance of language
  models.
\newblock arXiv:2102.09690, 2021.
\newblock URL \url{https://arxiv.org/abs/2102.09690}.

\bibitem[Zheng et~al.(2023{\natexlab{a}})Zheng, Zhou, Meng, Zhou, and
  Huang]{zheng_large_2023}
Chujie Zheng, Hao Zhou, Fandong Meng, Jie Zhou, and Minlie Huang.
\newblock Large language models are not robust multiple choice selectors.
\newblock arXiv:2309.03882, 2023{\natexlab{a}}.
\newblock URL \url{https://arxiv.org/abs/2309.03882}.

\bibitem[Zheng et~al.(2023{\natexlab{b}})Zheng, Chiang, Sheng, Zhuang, Wu,
  Zhuang, Lin, Li, Li, Xing, Zhang, Gonzalez, and Stoica]{zheng_judging_2023}
Lianmin Zheng, Wei-Lin Chiang, Ying Sheng, Siyuan Zhuang, Zhanghao Wu, Yonghao
  Zhuang, Zi~Lin, Zhuohan Li, Dacheng Li, Eric~P. Xing, Hao Zhang, Joseph~E.
  Gonzalez, and Ion Stoica.
\newblock Judging {LLM}-as-a-judge with {MT-Bench} and {Chatbot Arena}.
\newblock In \emph{Advances in Neural Information Processing Systems},
  volume~36, pages 46595--46623, 2023{\natexlab{b}}.
\newblock
  \href{https://proceedings.neurips.cc/paper_files/paper/2023/hash/91f18a1287b398d378ef22505bf41832-Abstract-Datasets_and_Benchmarks.html}{Published
  paper}.

\bibitem[Zheng et~al.(2024)Zheng, Yin, Xie, Sun, Huang, Yu, Cao, Kozyrakis,
  Stoica, Gonzalez, Barrett, and Sheng]{zheng_sglang_2024}
Lianmin Zheng, Liangsheng Yin, Zhiqiang Xie, Chuyue Sun, Jeff Huang, Cody~Hao
  Yu, Shiyi Cao, Christos Kozyrakis, Ion Stoica, Joseph~E. Gonzalez, Clark
  Barrett, and Ying Sheng.
\newblock {SGLang}: Efficient execution of structured language model programs.
\newblock In \emph{Advances in Neural Information Processing Systems},
  volume~37, pages 62557--62583, 2024.
\newblock \doi{10.52202/079017-2000}.
\newblock
  \href{https://proceedings.neurips.cc/paper_files/paper/2024/hash/724be4472168f31ba1c9ac630f15dec8-Abstract-Conference.html}{Published
  paper}.

\bibitem[Zhou et~al.(2023)Zhou, Wan, Proleev, Mincu, Chen, Heller, and
  Roy]{zhou_batch_2023}
Han Zhou, Xingchen Wan, Lev Proleev, Diana Mincu, Jilin Chen, Katherine Heller,
  and Subhrajit Roy.
\newblock Batch calibration: Rethinking calibration for in-context learning and
  prompt engineering.
\newblock arXiv:2309.17249, 2023.
\newblock URL \url{https://arxiv.org/abs/2309.17249}.

\bibitem[Zhu et~al.(2025)Zhu, Wang, and Wang]{zhu_judgelm_2023}
Lianghui Zhu, Xinggang Wang, and Xinlong Wang.
\newblock {JudgeLM}: Fine-tuned large language models are scalable judges.
\newblock In \emph{The Thirteenth International Conference on Learning
  Representations ({ICLR})}, 2025.
\newblock URL \url{https://openreview.net/forum?id=xsELpEPn4A}.

\bibitem[Zhuang et~al.(2023)Zhuang, Qin, Jagerman, Hui, Ma, Lu, Ni, Wang, and
  Bendersky]{zhuang_rankt_2022}
Honglei Zhuang, Zhen Qin, Rolf Jagerman, Kai Hui, Ji~Ma, Jing Lu, Jianmo Ni,
  Xuanhui Wang, and Michael Bendersky.
\newblock {RankT5}: Fine-tuning {T5} for text ranking with ranking losses.
\newblock In \emph{Proceedings of the 46th International {ACM} {SIGIR}
  Conference on Research and Development in Information Retrieval}, pages
  2308--2313. ACM, 2023.
\newblock \doi{10.1145/3539618.3592047}.

\end{thebibliography}
